\documentclass[10pt,twocolumn,a4paper]{article}
\usepackage[a4paper,
  top=19mm,
  bottom=43mm,
  left=14.32mm,
  right=14.32mm,
  columnsep=6.3mm
]{geometry}

\usepackage{amsmath,amsfonts}
\usepackage{algorithm}
\usepackage{algpseudocode}
\usepackage{array}
\usepackage[caption=false,font=normalsize,labelfont=sf,textfont=sf]{subfig}
\usepackage{textcomp}
\usepackage{stfloats}
\usepackage{url}
\usepackage{verbatim}
\usepackage{graphicx}

\usepackage[inline]{enumitem}
\usepackage[colorlinks]{hyperref}
\hypersetup{
    allcolors=blue
}
\usepackage{cleveref}
\usepackage{booktabs}
\usepackage{tabularx}
\usepackage{array}
\usepackage{multirow}
\usepackage{longtable}
\usepackage{threeparttable}
\usepackage{makecell}

\usepackage{orcidlink}
\usepackage[]{authblk}
\usepackage{natbib}
\setcitestyle{authoryear,open={(},close={)}} %

\usepackage{xspace}

\usepackage{xcolor}

\begin{document}

\title{Voxel Entropy for Efficient Individual Tree Stem Detection}

\author[1]{
Kasparas Karlauskas \orcidlink{0009-0007-1483-307X} \thanks{Corresponding author:  \href{mailto:kasparas.karlauskas@mif.stud.vu.lt}{kasparas.karlauskas@mif.stud.vu.lt}}
}
\author[1]{
Povilas Treigys \orcidlink{0000-0002-6608-5508}
}

\affil[1]{
Institute of Data Science and Digital Technologies, Vilnius University, LT-0841 Vilnius, Lithuania
}

\date{}

\maketitle

\begin{abstract}

Voxel Entropy measures how evenly points are distributed within discrete cubic volumes of 3D point clouds and, when applied to forest scans, provides a coarse-scale feature for distinguishing stem and crown regions. Its linear time complexity supports efficient processing of large point clouds. This study evaluates three applications of Voxel Entropy in Individual Tree Detection (ITD): pre-filtering crown points to reduce the computational load of neighbourhood-based methods; automatically identifying regions of interest for methods using narrow height bands; and stand-alone ITD using Voxel Entropy as the sole filtering feature before clustering. The proposed algorithm, \texttt{VEstems-det}, achieved F1-scores of 0.95--0.98 in the two \textit{ForestSemantic} plots with moderate understorey vegetation (Plots 1 and 3) and on the benchmark dataset of Wan et al. (2021), decreasing to 0.81 in the more challenging \textit{ForestSemantic} Plot 5. It remains competitive on dense, noisy Personal Laser Scanning (PLS) data from \textit{LAUTx} and shows potential for applications in the sparse UAV-borne Laser Scanning (ULS) domain, based on a subset of \textit{FOR-instance} with well-exposed stems. Performance is substantially lower in leaf-off conditions and where stems are obscured by branches or have multiple thick offshoots. \texttt{VEstems-det} also supports raw point clouds without ground classification or height normalization. Across 10 TLS plots, the median F1-score difference (normalized minus raw) was 0.02, ranging from -0.04 to 0.24. Experiment code and a ready-to-use software package will be made available at \url{https://github.com/kasparas-k/VEstems}.

\vspace{0.5em}
\noindent \textbf{Keywords}: Individual Tree Detection, 3D point cloud, LiDAR, forestry, entropy
\end{abstract}

\section{Introduction}

Light Detection and Ranging (LiDAR) is a method for capturing three-dimensional (3D) point clouds using laser measurements. Depending on the sensor's altitude and movement, LiDAR data acquisition is commonly divided into several modalities. Terrestrial Laser Scanning (TLS) uses ground-based sensors at fixed locations, whereas Mobile Laser Scanning (MLS) uses sensors mounted on moving platforms. When carried by a human operator, typically in a backpack or as a handheld device, MLS is also referred to as Personal Laser Scanning (PLS). Similarly, Airborne Laser Scanning (ALS) uses sensors mounted on flying platforms, including Unmanned Aerial Vehicles (UAVs), in which case it is also referred to as UAV-borne Laser Scanning (ULS). In forestry, data from all these LiDAR modalities are used for individual-tree-level analyses, including forest inventories \citep{xiang_automated_2024,holvoet_terrestrial_2025}, stem volume estimation \citep{bornand_individual_2023,shao_three-stage_2026}, and tree-related hazard detection \citep{chen_early_2022,merlin_predicting_2026}. Individual Tree Detection (ITD) is a prerequisite for these applications.

ITD algorithms target different parts of the tree depending on the acquisition modality. ALS-based methods commonly rely on detecting tree crowns due to the sparsity of stem points. However, under closed-canopy conditions, distinguishing individual trees becomes challenging, as an irregular crown may belong to a single tree or comprise several smaller neighbouring trees \citep{crowns_det_ambiguity}. In contrast, TLS- and MLS-based methods commonly rely on stem segmentation \citep{liang_international_2018}, taking advantage of the high point density and minimal occlusions in stem regions. These characteristics make ground-based scanning particularly suitable for accurate ITD.

While machine-learning-based (ML) methods have dominated 2D computer vision in recent years, in the 3D domain, particularly in forestry, both ML \citep{dataset-treelearn,wielgosz_segmentanytree_2024} and classical \citep{compare-laino_3dfin_2024,lit-sun_individual_2025} methods continue to be applied successfully. Classical methods often rely on pointwise neighbourhood features to discriminate between stem and non-stem points. These include point count within a neighbourhood \citep{lit-trochta_3dforest_2017}, ratio of point densities evaluated at two radii around each point \citep{lit-sun_individual_2025}, local surface curvature derived from the neighbourhood covariance matrix \citep{compare-zhang_novel_2019,compare-montoya_treetool_2021}, $z$ component of the surface normal \citep{compare-inspire-liang_automatic_treetoolinsp_2012,compare-laino_3dfin_2024}, point density and occupancy continuity in vertical regions \citep{lit-feature-kuzelka_spi_2020}. With the exception of \citet{lit-feature-kuzelka_spi_2020}, these features require kd-tree radius or nearest-neighbour queries across the entire point cloud, which becomes computationally expensive given the high point counts typical of TLS data. Voxelization, i.e. point cloud downsampling using a discretized 3D grid, is often employed to reduce this computational burden. However, voxel downsampling introduces information loss and can reduce the signal-to-noise ratio by disproportionately reducing point counts in target regions, where stem points in ground-based scans typically form thin, densely sampled surfaces. Conversely, the vertical-continuity-based Stem Presence Indicator feature \citep{lit-feature-kuzelka_spi_2020} is computationally efficient to evaluate, but its associated ITD algorithm relies on a 2D raster derived from the original point cloud.

Voxel Entropy \citep{voxelentropy_sstd25} is a measure of point distribution homogeneity within discrete cubic volumes, and has shown potential for ITD applications. Exposed stems form dense and compact regions (low entropy), while crown regions tend to be spread out over a large volume (high entropy). The contrast between stem and crown region entropies could help distinguish individual stems in high-density TLS and MLS data. Voxel Entropy can be computed in linear time and, being a coarse-scale statistical feature, may be robust to changes in point density or positional accuracy, making it a possible alternative to the above-mentioned neighbourhood-based features.

Entropy-based features have been used to characterize both local neighbourhoods and entire point clouds. \citet{lit-entropy-eigenentropy_weinmann_semantic_2014,lit-entropy-eigenentropy_neighborhood} used the entropy of covariance matrix eigenvalues across a range of neighbourhood radii to determine an optimal radius for each point when evaluating geometric features derived from the eigenvalues \citep{lit-entropy-linearityplanarity_demantke_2012}. Their method has since been implemented in the widely used \texttt{PDAL} software package \citep{pdal_contributors_2025_2616780,pdal_paper}. \citet{lit-entropy-yuan_local_2024} used a local information entropy metric to retain more points in information-dense regions during point cloud downsampling. For point cloud registration, \citet{lit-entropy-chen_entropy-based_2017} used a global entropy measure based on voxel point counts, reducing the dimensionality of the point cloud through projection onto a 2D plane. Global entropy measures have also been used to characterize forest structures. \citet{lit-entropy-complexity_index_height_layers_2008} proposed \textit{Foliage Height Diversity}, which applies Shannon entropy \citep{shannon_mathematical_1948} to the distribution of points across height layers, using the proportion of the total point count in each layer as its probability mass. \citet{lit-entropy-liu_novel_2022} proposed \textit{Canopy Entropy}, a global differential entropy feature for forest canopy structural complexity. It is based on kernel density estimation and combines the entropy values of projections onto the $xy$-, $xz$-, and $yz$-planes using their Euclidean norm.

Among the above-mentioned approaches, the global voxel point-count entropy used by \citet{lit-entropy-chen_entropy-based_2017} is most closely related to Voxel Entropy. The two measures have mathematically equivalent formulations, although they were developed independently. The main difference is that \citet{lit-entropy-chen_entropy-based_2017} calculate point-count-based probability masses normalized by the total point count, whereas Voxel Entropy applies the same calculation independently within numerous equal-size regions. This local formulation gives Voxel Entropy a known upper bound, making it suitable for threshold-based point filtering, as commonly done in ITD algorithms.

\textbf{Main contributions:} this study extends \citet{voxelentropy_sstd25} by using Voxel Entropy as a stand-alone feature for individual stem detection, locating clusters of points in low-entropy regions. Additionally, the use of Voxel Entropy in pre-processing for existing point cloud algorithms is demonstrated and evaluated through:
\begin{enumerate*}[label=(\roman*)]
    \item Entropy-based pre-filtering as a means of reducing the computational cost of existing methods that use neighbourhood features;
    \item Using height profiles of mean Voxel Entropy to automatically select height bands suitable for stem detection.
\end{enumerate*}

\section{Materials}
\label{sec:2material}

\subsection{Forest LiDAR datasets}

A total of four TLS (Terrestrial Laser Scanning) \citep{dataset-wang_lewos_2020,dataset-wan_novel_2021,dataset-liang_forestsemantic_2025,dataset-cherlet}, two PLS (Personal Laser Scanning) \citep{dataset-tockner_lautx_2022,dataset-treelearn} super-high-density datasets and a low-density ULS (UAV-borne Laser Scanning) dataset \citep{dataset-puliti_for-instance_2023} were used. General details about every forest plot used in this study are given in \cref{tab:datasets}. For each dataset's detailed description, see the cited original publications.

\begin{table*}[!ht]
    \caption{The forest point cloud data used in this study.}
    \label{tab:datasets}
    \centering
    \small
    \begin{tabularx}{\linewidth}{
    p{0.1\linewidth}
    p{0.07\linewidth}
    p{0.08\linewidth}
    p{0.1\linewidth}
    p{0.1\linewidth}
    p{0.05\linewidth}
    p{0.08\linewidth}
    p{0.08\linewidth}
    rr
}
\toprule
Dataset & Citation & Modality & Plot & Forest type & Leaf & Instrument & Location & Trees & $\geq 10$ m \\
\midrule
\multirow{3}{\linewidth}{ForestSemantic} & \multirow{3}{\linewidth}{\cite{dataset-liang_forestsemantic_2025}} & \multirow{3}{\linewidth}{TLS} & Plot\_1 & \multirow{3}{\linewidth}{mixed} & \multirow{3}{\linewidth}{on} & \multirow{3}{\linewidth}{Leica HDS6100} & \multirow{3}{\linewidth}{Evo, Finland} & 51 & 46 \\
 &  &  & Plot\_3 &  &  &  &  & 139 & 91 \\
 &  &  & Plot\_5 &  &  &  &  & 117 & 41 \\
\midrule
LeWoS & \cite{dataset-wang_lewos_2020} & TLS & LeWoS & tropical & on & Leica C10 Scanstation & Eastern Cameroon & 61 & 60 \\
\midrule
\multirow{3}{\linewidth}{Wan21} & \multirow{3}{\linewidth}{\cite{dataset-wan_novel_2021}} & \multirow{3}{\linewidth}{TLS} & WB & broadleaf & \multirow{3}{\linewidth}{on} & \multirow{3}{\linewidth}{Riegl VZ-1000} & \multirow{3}{\linewidth}{Northern China} & 21 & 20 \\
 &  &  & DL & coniferous &  &  &  & 15 & 15 \\
 &  &  & Cst & broadleaf &  &  &  & 38 & 23 \\
\midrule
\multirow{4}{\linewidth}{Cherlet26} & \multirow{4}{\linewidth}{\cite{dataset-cherlet}} & \multirow{4}{\linewidth}{TLS} & litchfield-val & broadleaf & \multirow{4}{\linewidth}{on} & RIEGL VZ-2000i & Northern Australia & 125 & 42 \\
 &  &  & wytham-val & broadleaf &  & RIEGL VZ-400 & Oxford, UK & 127 & 92 \\
 &  &  & ofental-val & coniferous &  & RIEGL VZ-400i & Ofental, Germany & 92 & 69 \\
 &  &  & robsoncreek-val & mixed &  & RIEGL VZ-400 & Queensland, Australia & 151 & 70 \\
\midrule
TreeLearn & \cite{dataset-treelearn} & PLS & L1W & broadleaf & off & ZEB Horizon & Lübeck, Germany & 200 & 200 \\
\midrule
\multirow{6}{\linewidth}{LAUTx} & \multirow{6}{\linewidth}{\cite{dataset-tockner_lautx_2022}} & \multirow{6}{\linewidth}{PLS} & p10 & \multirow{6}{\linewidth}{mixed} & \multirow{6}{\linewidth}{on} & \multirow{6}{\linewidth}{ZEB Horizon} & \multirow{6}{\linewidth}{Rosalia mountains, Austria} & 80 & 47 \\
 &  &  & p12 &  &  &  &  & 61 & 54 \\
 &  &  & p14 &  &  &  &  & 76 & 65 \\
 &  &  & p1 &  &  &  &  & 121 & 79 \\
 &  &  & p2 &  &  &  &  & 79 & 58 \\
 &  &  & p4 &  &  &  &  & 97 & 53 \\
\midrule
\multirow{3}{\linewidth}{FOR-instance} & \multirow{3}{\linewidth}{\cite{dataset-puliti_for-instance_2023}} & \multirow{3}{\linewidth}{ULS} & CULS & coniferous & on & RIEGL VUX-1UAV & Czech Republic & 20 & 20 \\
 &  &  & RMIT & broadleaf & on & RIEGL miniVUX-1UAV & Australia & 64 & 1 \\
 &  &  & TU\_WIEN & broadleaf & off & RIEGL VUX-1UAV & Austria & 35 & 24 \\
\bottomrule
\end{tabularx}

\end{table*}

\subsection{Data pre-processing}
\label{sec:data_preprocessing}

For all plots, height normalization and ground removal were performed using the \texttt{PDAL} \citep{pdal_contributors_2025_2616780,pdal_paper} software package. For datasets without labelled ground points, ground points were classified via the Simple Morphological Filter \citep{pingel_smrf_2013}. Height normalization was performed using a $0.5\,\mathrm{m}$ resolution digital terrain model (DTM) derived from ground-classified points, by subtracting the ground elevation of each pixel from the heights of points within it.

Regardless of field measurement data availability, tree locations were estimated directly from the labelled point cloud data. Where a stem class was available, locations were calculated as the mean $x$ and $y$ coordinates of stem points within the $1.2\,\mathrm{m}$ to $1.4\,\mathrm{m}$ height interval above ground level, corresponding to the usual DBH measurement range \citep{h_for_dbh}. For datasets without a stem class, points within the lowest $1.5\,\mathrm{m}$ of each cluster were grouped into $10\,\mathrm{cm}$ raster cells, retaining only points in cells with counts above the 95th percentile to minimize the effect of branches and foliage. The mean $xy$-plane position of the retained points within the above-mentioned DBH interval was then calculated. Tree heights were derived from the $z$-extent of either the entire tree point cloud or the stem points and used solely to exclude short understorey trees when benchmarking algorithms.

Some plots had incomplete or misleading labels: \textit{ForestSemantic} \citep{dataset-liang_forestsemantic_2025} had unmarked understorey trees that could be detected; \citet{dataset-cherlet} had instance labels for incomplete trees at the plots' edges as well as unmarked understorey trees assigned to the ground class. Locations of the above-mentioned trees should be excluded from the valid detection targets, but their points must remain in the point cloud for data integrity. Therefore, their locations or instance labels were recorded and used as auxiliary data (see \cref{sec:eval}).

\section{Tree stem detection algorithms}
\label{sec:3method}

\subsection{Preliminaries}

A \textbf{point cloud} $P := \{p_m\}_{m=1}^{n}$ is a finite, unordered collection of points in three-dimensional Euclidean space, where $p_m := (x_m, y_m, z_m)$ denotes a point and $n$ is the number of points. Points can also be treated as three-dimensional vectors, in which case they are denoted as $\mathbf{p}_m$. \textbf{Voxels} are axis-aligned cuboid volumes of dimensions $v_x \times v_y \times v_z$, where $v_x, v_y$, and $v_z$ are the cuboid's extent in the $x$-, $y$-, and $z$-axes, respectively. \textbf{Voxelizing} a point cloud means partitioning the space occupied by $P$ into a regular grid of voxels and aggregating points within the same voxel. Each voxel is indexed by a triplet $(i, j, k) \in \mathbb{Z}^3$ such that the voxel's corner with the minimum coordinates is at $(iv_x, jv_y, kv_z)$. The set of points within the voxel indexed by $(i,j,k)$ is denoted by $V_{ijk}$ and is a subset of $P$.

\subsection{Tree stem detection algorithm design}
\label{sec:algorithm_design}

Point-based methods for locating tree stems can often be described in three steps:
\begin{enumerate*}[label=(\roman*)]
    \item \textbf{Point filtering (classification)} -- to increase separation between individual tree instances, the initial point cloud is filtered to remove points that are less likely to belong to tree stems. Point filtering can be done by simply selecting a narrow height band under the canopy, by calculating local geometric features for each point, or by a combination of both methods;
    \item \textbf{Clustering} -- the filtered point cloud is clustered to obtain the initial predictions for individual tree stem extents;
    \item \textbf{Post-processing} -- depending on the filtering and clustering methods used, errors such as detecting non-stem clusters (false positives), grouping several stems into one cluster (under-segmentation) or splitting a single stem into multiple clusters (over-segmentation) may be present. The initial set of candidate clusters is processed to remedy these errors by rejecting and/or merging clusters based on specific rules, producing the final set of predictions.
\end{enumerate*}

Treating tree stem detection algorithms as modular pipelines consisting of combinations of the three above-mentioned steps allows for mixing and matching different approaches described in the literature. The contributions of this study lie in the filtering step and the post-processing steps, described in \cref{sec:method_vestemsdet}. 

\subsection{Baseline algorithms}

    In this section, some Individual Tree Stem Detection algorithms are briefly described, using the framework outlined in \cref{sec:algorithm_design}. \texttt{3DFin} \citep{compare-laino_3dfin_2024} and \texttt{TreeTool} \citep{compare-montoya_treetool_2021} were used as baselines for the speed and accuracy of existing approaches, and to demonstrate how Voxel-Entropy-based components can be integrated into established workflows. While not benchmarked in this study, the algorithm by \citet{compare-zhang_novel_2019} is also described, as several of its components are adapted for use in the novel Individual Tree Stem Detection algorithm presented in \cref{sec:method_vestemsdet}. While the two benchmark algorithms presented below perform \textbf{filtering}, \textbf{clustering}, and \textbf{post-processing} akin to a full Individual Tree Stem Segmentation pipeline, the detected stem segments are used as intermediate data for producing numeric outputs such as individual tree coordinates or heights. These algorithms were evaluated only for tree-location detection, not on the correctness or completeness of individual stem segmentation. Functionality beyond individual tree stem detection such as diameter at breast height (DBH) estimation or full Individual Tree Segmentation including branches and foliage, if present, was disabled, as such analysis is beyond the scope of this article.

\subsubsection{Normal Change Rate-based filtering}
\label{sec:zhangncr}

\citet{compare-zhang_novel_2019} present an algorithm where \textbf{point filtering} is based on the Normal Change Rate (NCR) feature, also known as \textit{local curvature} or \textit{surface variation} in its original study \citep{compare-common_pauly_ncroriginal_2002}. For every point, NCR is computed as follows:

\begin{equation}
    \label{eq:ncr}
    \mathrm{NCR}_m := \frac{\lambda_{m,0}}{\lambda_{m,0} + \lambda_{m,1} + \lambda_{m,2}}
\end{equation}

\noindent where $\lambda_{m,0} \leq \lambda_{m,1} \leq \lambda_{m,2}$ are the eigenvalues of the covariance matrix of the $(x, y, z)$ coordinates in the $m$-th point's local neighbourhood, i.e. all points within a sphere of radius $r_{\mathrm{NCR}}$ centred on $p_m$, with $r_{\mathrm{NCR}} = 5\,\mathrm{cm}$ in the study. NCR values range from 0 when all points in the neighbourhood lie on the same plane, to $1/3$ when all points in the neighbourhood are distributed isotropically. Points with $\mathrm{NCR}_m>0.1$ are removed. \textbf{Clustering} is implemented as connected component segmentation in a voxel grid \citep{compare-common_voxel_connectedcomponent} by using a fine voxel size of $d_{\mathrm{CC}}=1\,\mathrm{cm}$. \textbf{Post-processing} of extracted clusters (connected components) is carried out in a series of steps:
\begin{enumerate}[label=(\roman*)]
    \item Clusters are removed if they have too few points, or if their height-to-width standard deviation ratio is 
    \begin{equation}
        \label{eq:wh_std}
        \sigma_z / \sqrt{\sigma_x^2+\sigma^2_y}~<\theta_{\mathrm{aspect}}
    \end{equation}
    with $\theta_{\mathrm{aspect}}=1.5$;
    \item Every cluster is projected onto the $xy$-plane and divided into a $d_{\mathrm{limbing}} =3\,\mathrm{cm}$ raster grid. Points belonging to cells with fewer points than the mean of the cell occupancy distribution's Gaussian fit are removed. Assuming that the tree stem is approximately vertical, this step aims to reduce branch points;
    \item Connected component segmentation is repeated with a coarse $0.1\,\mathrm{m}$ voxel size;
    \item For every cluster, its DBH is estimated by fitting a circle onto its $xy$-plane projection at $1.3\,\mathrm{m}$, or if there are no points in that range, as a mean of all circle diameters at different $z$-axis slices. Clusters with $\mathrm{DBH}~<~0.05\,\mathrm{m}$ are rejected. 
\end{enumerate}
Note that if a stem is over-segmented, and two segments belonging to the same stem are farther apart than the voxel size used in the final segmentation (step iii), several segments representing the same individual tree stem remain. In the implementation presented in \citet{voxelentropy_sstd25}, length-based non-maximum suppression was used to reduce the number of false positive detections due to over-segmentation.

\subsubsection{TreeTool}
\label{sec:treetool}

An open-source tool\footnote{\url{https://github.com/porteratzo/TreeTool}} by \citet{compare-montoya_treetool_2021} implements a modified version of the algorithm by \citet{compare-inspire-liang_automatic_treetoolinsp_2012}. For \textbf{point filtering}, \texttt{TreeTool} also employs NCR from \cref{eq:ncr}. Unlike \citet{compare-zhang_novel_2019} where every point in the original dataset is used for expensive radius queries, or \citet{compare-inspire-liang_automatic_treetoolinsp_2012} where cheaper $k$-nearest-neighbour queries are used, the authors use voxel downsampling on the entire point cloud and compute NCR using an increased radius $r_{\mathrm{NCR}} = 10\,\mathrm{cm}$ and an NCR threshold $0.12$ to compensate for the increase in curvature of larger and sparser point neighbourhoods. In line with the original approach, a second filtering step is carried out based on a verticality feature \citep{verticality}:

\begin{equation}
    \label{eq:verticality}
    \mathrm{verticality}_m:= 1 -\left|\mathbf{n}_m\cdot(0, 0, 1)^{\mathrm{T}}\right|
\end{equation}

\noindent where $\mathbf{n}_m = \mathbf{v}_{m,0} / \left|\mathbf{v}_{m,0}\right|$ is the $m$-th point's estimated normal and $\mathbf{v}_{m,0}$ is the eigenvector corresponding to the smallest eigenvalue $\lambda_{m,0}$ of the $m$-th point's neighbourhood's covariance matrix. Note that some studies, including \texttt{TreeTool}, define verticality as $\left|\mathbf{n}_m\cdot(0, 0, 1)^{\mathrm{T}}\right|$, measuring the alignment of the surface normal with the $z$-axis. The convention in \cref{eq:verticality}, adopted in \texttt{3DFin} \citep{compare-laino_3dfin_2024} and \texttt{PDAL} \citep{pdal_contributors_2025_2616780,pdal_paper}, instead measures the verticality of the local surface itself, with a value of $1.0$ indicating a surface parallel to the $z$-axis. \texttt{DBSCAN} \citep{DBSCAN} \textbf{clustering} with a minimum point count per cluster condition (corresponding to a dataset-agnostic measure of cluster volume due to the point cloud being voxelized) is followed by \textbf{post-processing} to merge over-segmented stem point clusters. Two segments $S_a$ and $S_b$ are merged if the centroid of $S_a$ is close enough to the estimated stem axis line of $S_b$, parametrized by:

\begin{equation}
\label{eq:axis}
\mathbf{p}_{\mathrm{axis,b}}(t) =\mathbf{c}_b + t\mathbf{v}_{b,2}
\end{equation}

\noindent where $\mathbf{c}_b$ is the centroid of $S_b$ and $\mathbf{v}_{b,2}$ is the eigenvector corresponding to the largest eigenvalue $\lambda_{b,2}$ of the covariance matrix of points in $S_b$. While the number of comparisons done is quadratic in the number of segment candidates, computations for centroids and principal components need to be done only once for each point cluster, making the total runtime reasonably fast. Clusters without points below a height threshold (floating clusters) are removed, followed by a final \texttt{RANSAC} cylinder fit \citep{alg-fischler_ransac_1981,algo-schnabel_cylinder_2007} to check for conformity to a cylindrical shape and overall verticality.

\subsubsection{3DFin}
\label{sec:3dfin}

Another open-source tool\footnote{\url{https://github.com/3DFin/3DFin}} was developed by \citet{compare-laino_3dfin_2024} and has since been integrated into \texttt{CloudCompare}\footnote{\url{https://www.cloudcompare.org/}}, a widely used point cloud processing software package. Among the algorithms discussed in this section, \texttt{3DFin} does the most aggressive reduction in point count before calculating any pointwise features: the height-normalized point cloud is cropped to a pre-determined height band, followed by fine-grained ($2\,\mathrm{cm}$ to $6\,\mathrm{cm}$) voxelization. Individual \textbf{point filtering} is done based on the verticality feature in \cref{eq:verticality} (default neighbourhood radius is $10\,\mathrm{cm}$), followed by \texttt{DBSCAN} \citep{DBSCAN} \textbf{clustering} to get initial seeds for individual stem locations. \textbf{Post-processing} involves extending the truncated stem segments, i.e. reclaiming points filtered away in the first step. Principal component analysis is performed for each cluster segment to estimate the axis of each individual stem (see \cref{eq:axis}). Each stem axis is sampled at uniform intervals to produce a temporary point cloud of axis points $P_{\mathrm{axis}}$. The full original point cloud is voxelized, and each voxel is assigned the individual stem label of its nearest axis point, identified using a kd-tree query on $P_{\mathrm{axis}}$. Since the nearest-neighbour queries are performed on $P_{\mathrm{axis}}$, which contains far fewer points than the original forest point cloud, the method remains reasonably fast. Points are reclaimed in a wide radius around each stem's axis (default setting of $2\,\mathrm{m}$), causing branches and foliage to be assigned to the stem point cluster. Therefore, verticality-based filtering is repeated on the extended stem clusters to reduce the number of non-stem points.

\subsection{Detection evaluation}
\label{sec:eval}

Ground truth tree locations are split into two groups: \textit{target} and \textit{ignored}. \textit{Ignored} trees are those with heights under $10\,\mathrm{m}$ and the trees from supplementary data described in \cref{sec:data_preprocessing} -- detecting these understorey or incomplete trees is not an error, but they are not the target of evaluation either. The remaining trees are defined as the detection \textit{target}. Predicted tree locations are first matched with \textit{target} tree locations using the \texttt{SciPy} \citep{scipy} implementation of Hungarian matching \citep{kuhn_hungarian_1955}, the maximum distance between accepted matches being $0.5\,\mathrm{m}$ (enforced using the Big M penalty modification of the Hungarian matching weight matrix), same as the distance used for greedy matching in \citet{liang_international_2018} and \citet{compare-zhang_novel_2019}. Then, for the unmatched predictions, Hungarian matching is repeated against the \textit{ignored} trees. Detections successfully matched to \textit{ignored} trees are removed from the evaluation. True positives (TP) are the matched prediction and \textit{target} pairs, false positives (FP) are the unmatched predictions, and false negatives (FN) are the unmatched \textit{target} tree locations. The precision, recall, and F1-score metrics used to evaluate detection performance are calculated as follows:

\begin{align}
    \mathrm{prec} = \frac{|\mathrm{TP}|}{|\mathrm{TP}|+|\mathrm{FP}|} \\
    \mathrm{rec} = \frac{|\mathrm{TP}|}{|\mathrm{TP}|+|\mathrm{FN}|} \\
    \mathrm{F1} = \frac{2\cdot\mathrm{prec}\cdot\mathrm{rec}}{\mathrm{prec}+\mathrm{rec}} 
\end{align}
\noindent When $\mathrm{TP}=0$, the F1-score is undefined and is assigned a value of $0.0$ for ranking purposes.

Because all plots differ in difficulty, for comparisons of overall performance between different algorithm configurations, F1-score rank is used instead of its absolute value. For each plot, configurations are ranked by F1-score in descending order, with rank 1 assigned to the highest score. Configurations tied in F1-score are assigned the mean of the ranks they would otherwise occupy. Trends in overall performance can then be observed from the mean, standard deviation, and median F1-score rank of each configuration. Given the small sample size (11 TLS plots), no claims regarding the statistical significance of the observed performance trends are made. Instead, the selected algorithm configurations may serve as practical starting points for users applying these methods to similar datasets.

\section{Voxel Entropy and its applications}
\label{sec:method_ve}

In this section, the definition of Voxel Entropy, originally presented in the authors' conference paper \citep{voxelentropy_sstd25}, is restated (\cref{sec:method_ve_def}), followed by a description of its novel applications in a stand-alone individual stem detection algorithm (\cref{sec:method_vestemsdet}), and as a plug-and-play component in existing precision forestry workflows (\cref{sec:method_integrate}).  

\subsection{Definition of Voxel Entropy}
\label{sec:method_ve_def}
In information theory, Shannon entropy \citep{shannon_mathematical_1948} is defined as:

\begin{equation}
    \label{eq:shannon}
    H_{\mathrm{S}}(X) := -\sum_{x\in\mathcal{X}} p(x) \log p(x)
\end{equation}

\noindent where $X$ is a discrete random variable, $\mathcal{X}$ is its support (set of possible values), $x \in \mathcal{X}$ denotes a possible realisation of $X$, and $p(x) = P(X=x)$ is its probability mass function. To calculate entropy inside a voxel, the information about the layout of inlier points needs to be expressed as a discrete probability distribution. By voxelizing the inside of each voxel, i.e. creating subvoxels of dimensions $\frac{v_x}{s_x}$, $\frac{v_y}{s_y}$ and $\frac{v_z}{s_z}$ where $s_x, s_y$, and $s_z$ are integer numbers of equal-size splits along the $x$-, $y$-, and $z$-axes, respectively, the probability mass associated with each subvoxel is then defined to be:

\begin{equation}
    \label{eq:subvoxelprob}
    p(S_{i'j'k'}^{ijk}) := \frac{|S_{i'j'k'}^{ijk}|}{|V_{ijk}|}
\end{equation}

\noindent where $S_{i'j'k'}^{ijk}$ is the set of points inside the subvoxel of $V_{ijk}$ with the local subvoxel indices $i'j'k'$ and $|\cdot|$ denotes the number of elements in a set. This is the probability that a random point sampled from $V_{ijk}$ lies inside the subvoxel $S_{i'j'k'}^{ijk}$. Substituting \cref{eq:subvoxelprob} into \cref{eq:shannon} yields the expression for Voxel Entropy:

\begin{equation}
    \label{eq:voxelentropy}
    H_{\mathrm{S}}(V_{ijk}) = -\sum_{S\in \mathbb{S}_{ijk}} \frac{|S|}{|V_{ijk}|} \log{\frac{|S|}{|V_{ijk}|}}
\end{equation}

\noindent where $\mathbb{S}_{ijk}$ is the set of subvoxels inside $V_{ijk}$. Voxel Entropy can be computed in a single pass over the entire point cloud, i.e. in linear time, by accumulating point counts associated with each voxel and subvoxel index. For more intuitive thresholds, this feature can be normalized to have a maximum value of $1.0$. The maximum Voxel Entropy for a specific subvoxel splitting scheme can be achieved in the case where all subvoxels contain an equal number of points, which simplifies to $H_{\mathrm{max}} = \log{(s_xs_ys_z)}$. The expression for normalized Voxel Entropy is:

\begin{equation}
    \label{eq:normvoxelentropy}
    \ensuremath{H}(V_{ijk}) := - \frac{1}{\log{(s_xs_ys_z)}} \sum_{S\in \mathbb{S}_{ijk}} \frac{|S|}{|V_{ijk}|} \log{\frac{|S|}{|V_{ijk}|}}
\end{equation}

\noindent In the rest of this study, Voxel Entropy refers to normalized Voxel Entropy \ensuremath{H}. 

\begin{figure}[!ht]
    \centering
    \includegraphics[width=\linewidth]{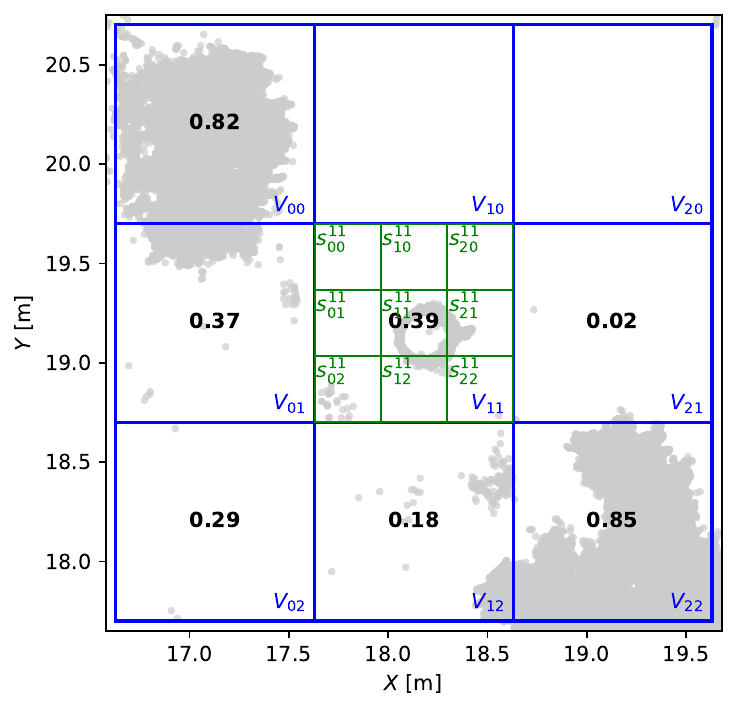}
    \caption{Top-down view of the voxel (blue) and subvoxel (green) grids used to calculate Voxel Entropy (\ensuremath{H}), as defined in \cref{eq:normvoxelentropy}, and the resulting \ensuremath{H} values for crown and stem regions. The main voxel grid has a size of $d_{\ensuremath{H}}=1\,\mathrm{m}$, with $s_x=s_y=3$ horizontal and $s_z=1$ vertical subvoxel splits.}
    \label{fig:ve_computation}
\end{figure}

\Cref{fig:ve_computation} shows an example of Voxel Entropy computation in a top-down view of a horizontal slice of a real forest point cloud (\textit{Plot\_1} of the \textit{ForestSemantic} dataset; \citealp{dataset-liang_forestsemantic_2025}). Voxels filled with crown points have high \ensuremath{H} values, whereas the voxel at the centre, containing the tree stem, has a low \ensuremath{H} value. Note that voxels containing truncated crown edges are also assigned low entropy comparable to that of tree stems.

\subsection{Voxel Entropy for individual stem detection}
\label{sec:method_vestemsdet}

\begin{figure}
    \centering
    \includegraphics[width=0.77\linewidth]{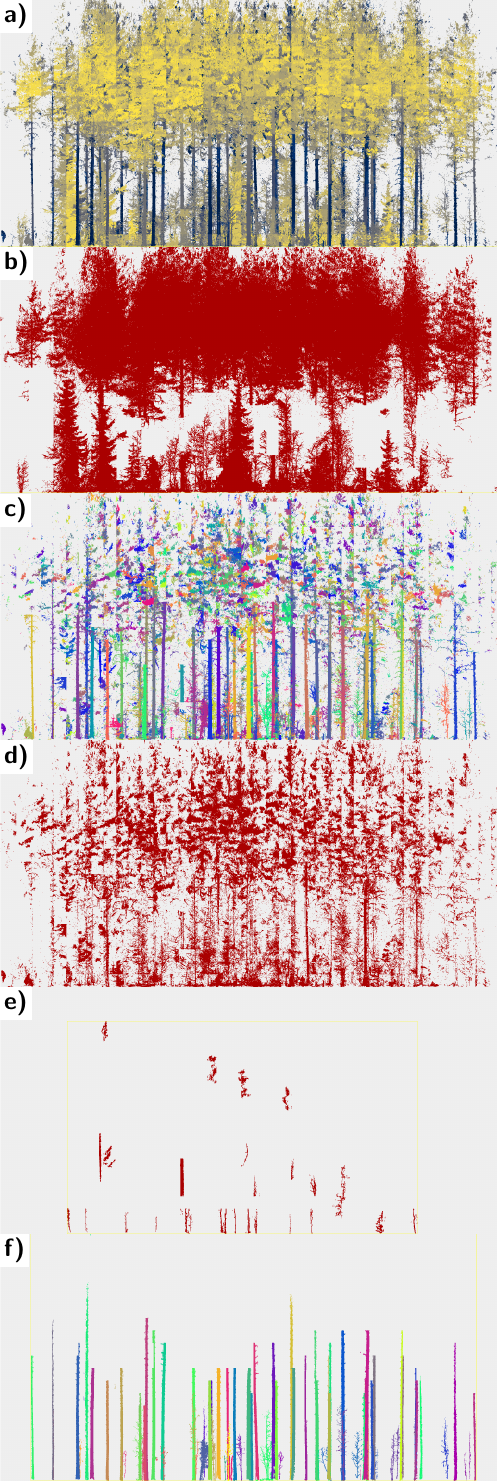}
    \caption{Individual stem detection using \texttt{VEstems-det}: a) Voxel Entropy (\ensuremath{H}) calculation result. Darker colours represent lower \ensuremath{H}; b) Rejected high-\ensuremath{H} points; c) Initial clustering result with each cluster drawn in a random colour; d) Clusters removed before merging using $z$-extent and aspect ratio; e) Clusters removed after merging using $z$-extent and cluster bottom coordinate; f) Final result.}
    \label{fig:vestems_det_pipeline}
\end{figure}

This section describes the novel Voxel-Entropy-based Individual Tree Stem Detection algorithm (hereafter \texttt{VEstems-det}). In line with the framework discussed in \cref{sec:algorithm_design}, \texttt{VEstems-det} performs \textbf{point filtering} based on Voxel Entropy thresholding (\cref{sec:vestemsdet_filtering}), efficient \textbf{clustering} via connected component segmentation (\cref{sec:vestemsdet_clust}), and \textbf{post-processing} by filtering and merging point clusters (\cref{sec:vestemsdet_postp1,sec:vestemsdet_merge,sec:vestemsdet_postp2}). In this study, unless stated otherwise, all algorithm parameters except for the Voxel Entropy threshold $\theta_{\ensuremath{H}}$ were fixed, their values and brief explanations given in \cref{tab:vestems_pred_params}. Voxel resolution and subvoxel counts were reused based on the analysis in the initial Voxel Entropy study \citep{voxelentropy_sstd25}. For post-processing steps adapted from \citet{compare-zhang_novel_2019} (steps i and ii from \cref{sec:zhangncr}), the values of the parameters $\theta_{\mathrm{aspect}}$ and $d_{\mathrm{limbing}}$ were taken from the original paper. The remaining parameter values were set during algorithm development. A visual overview of the full detection pipeline, using \textit{Plot\_1} from the \textit{ForestSemantic} dataset \citep{dataset-liang_forestsemantic_2025} as input and the Voxel Entropy threshold $\theta_{\ensuremath{H}}=0.5$, is given in \cref{fig:vestems_det_pipeline}.

\begin{table}[!ht]
    \centering
    \small
    \caption{Default parameter values used for all runs of \texttt{VEstems-det} on TLS and PLS data.}
    \label{tab:vestems_pred_params}
    \begin{tabular}{@{}p{0.14\linewidth} r p{0.45\linewidth} p{0.12\linewidth}@{}}
         \toprule
         Parameter & Value & Explanation & Details \\
         \midrule
         \multicolumn{4}{@{}l}{\textit{Point filtering}} \\
         \addlinespace[2pt]
         $d_{\ensuremath{H}}$ & $1\,\mathrm{m}$ & Voxel resolution for Voxel Entropy computation & \multirow{3}{*}{\ref{sec:method_ve_def}}  \\
         $s_x, s_y$ & 3 & Number of horizontal subvoxel splits & \\
         $s_z$ & 1  & Number of vertical subvoxel splits & \\
         
         \midrule
         \multicolumn{4}{@{}l}{\textit{Point clustering}} \\
         \addlinespace[2pt]
         $d_{\mathrm{CC}}$ & \ensuremath{0.05\,\mathrm{m}} & Voxel resolution for connected component segmentation & \ref{sec:vestemsdet_clust} \\
         
         \midrule
         \multicolumn{4}{@{}l}{\textit{Cluster post-processing: filter before merging}} \\
         \addlinespace[2pt]
         $\theta_{\Delta z,0}$ & \ensuremath{1.5\,\mathrm{m}} & Minimum cluster $z$-extent before merging & \ref{sec:vestemsdet_postp1} \\
         $\theta_{\mathrm{aspect}}$ & 1.5 & Minimum ratio of vertical standard deviation to horizontal standard deviation. & \cref{eq:wh_std} \\
         $d_{\mathrm{limbing}}$& $0.03\,\mathrm{m}$ & Raster resolution for column density-based tree stem limbing & \ref{sec:vestemsdet_postp1} \\
         $k_{\mathrm{limbing}}$& \ensuremath{0.05} & Factor for stem limbing bin point count threshold & \cref{eq:limbing_count} \\ 
         
         \midrule
         \multicolumn{4}{@{}l}{\textit{Cluster post-processing: merge clusters}} \\
         \addlinespace[2pt]
         $q_{\hat{r}}$ & \ensuremath{0.95} & Quantile for computing pseudo-radius & \ref{sec:vestemsdet_merge} \\
         $d_{\hat{r}}$& \ensuremath{0.1\,\mathrm{m}} & Bin size for computing pseudo-radius & \ref{sec:vestemsdet_merge} \\
         $\theta_{\hat{r}}$ & \ensuremath{0.05\,\mathrm{m}} & Minimum pseudo-radius & \ref{sec:vestemsdet_merge}\\
         $k_R$ & \ensuremath{1.5} & Merge radius factor when segments have no $z$-axis overlap& \cref{eq:merge_rbig} \\
         $k_r$ & \ensuremath{1.1} & Merge radius factor when segments overlap in the $z$-axis & \cref{eq:merge_rsmall} \\
         $R_{\mathrm{merge}}$ & \ensuremath{1.5\,\mathrm{m}} & Maximum merge radius & \cref{eq:merge_rbig,eq:merge_rsmall}\\
         $\theta_{\mathrm{top}}$ & \ensuremath{2.0} & Maximum ratio of top to bottom segments' pseudo-radii with no $z$-overlap& \cref{eq:pseudor_ratio} \\
         
         \midrule
         \multicolumn{4}{@{}l}{\textit{Cluster post-processing: filter final clusters}} \\
         \addlinespace[2pt]
         $\theta_{\Delta z,1}$ & \ensuremath{2\,\mathrm{m}} & Minimum final cluster $z$-extent & \ref{sec:vestemsdet_postp2} \\
         $k_{\sigma}$ & 1.0 & Multiplier for weighted standard deviation of cluster bottom heights & \cref{eq:h_thr} \\
         \bottomrule
    \end{tabular}
\end{table}

\subsubsection{Point filtering}
\label{sec:vestemsdet_filtering}

Throughout this study, Voxel Entropy was computed using cubic voxels with a side length of $d_{\ensuremath{H}}=1\,\mathrm{m}$ and subvoxel split counts $s_x=s_y=3$ and $s_z=1$ following \citet{voxelentropy_sstd25}. This parameter choice means that the entropy computation is equivalent to projecting the points in each voxel onto the $xy$-plane and computing the point count distribution over a $3\times3$ grid (see \cref{fig:ve_computation}). Densely concentrated regions, likely to represent vertically oriented tree stems, are assigned low entropy values, while regions spread out in the $xy$-plane receive high entropy values, regardless of their vertical distribution. This allows both canopy points filling the entire voxel and terrain points forming a continuous horizontal surface to be rejected. Points are retained for further processing only if their voxels have $\ensuremath{H} < \theta_{\ensuremath{H}}$, hereafter referred to as low-\ensuremath{H} voxels.

As shown in \cref{fig:ve_computation}, low-\ensuremath{H} voxels can contain crown edges and other compact non-stem objects. The opposite is also true -- stems surrounded by branches or understorey vegetation may occupy high-\ensuremath{H} voxels and be filtered out, leaving gaps in the stems. Retained crown edge points, discontinuous stems, and other issues caused by the coarse scale of Voxel-Entropy-based filtering are addressed in the post-processing stages of the detection pipeline, explained in \cref{sec:vestemsdet_postp1,sec:vestemsdet_merge,sec:vestemsdet_postp2}.

\subsubsection{Efficient connected component segmentation}
\label{sec:vestemsdet_clust}

Following \citet{compare-zhang_novel_2019}, initial stem candidate clusters are obtained via connected component segmentation on a finely voxelized point cloud (see \cref{sec:zhangncr}). While \citet{compare-zhang_novel_2019} do not specify the algorithm used, this study used \texttt{Union Find} \citep{tarjan_efficiency_1975} -- an efficient algorithm for connected component segmentation in graphs. \texttt{Union Find} has nearly linear amortized time complexity\footnote{\texttt{Union Find}'s time complexity is $\mathcal{O}(n\cdot\alpha(n))$, where $\alpha$ is the inverse Ackermann function, $\alpha(n) < 5$ for any practical $n$} and the segmentation result is constructed one graph edge at a time, meaning that the full graph does not need to be stored in memory.

The voxelized point cloud (voxel resolution $d_{\mathrm{CC}} = \ensuremath{0.05\,\mathrm{m}}$) defines the graph representation, with voxels acting as graph nodes and graph edges obtained by checking 26-connectivity, i.e. whether two voxels share a boundary face, edge or vertex. Because the graph is undirected, only $13$ directions need to be checked for every node to ensure all 26-connected pairs of voxels are successfully recorded without checking any pair twice.

\subsubsection{Stem segment post-processing: initial cluster filtering}
\label{sec:vestemsdet_postp1}

Small segments unlikely to belong to stems are filtered out in two steps: \begin{enumerate}[label=(\roman*)]
    \item Segments with short $z$-extents $\Delta z < \theta_{\Delta z,0}$ are removed. In this study $\theta_{\Delta z,0} = \ensuremath{1.5\,\mathrm{m}}$;
    \item Non-elongated segments are removed using \cref{eq:wh_std};
\end{enumerate}

\noindent The remaining potential stem segments are processed to reduce the number of branch points: each cluster's points are grouped into bins of $d_{\mathrm{limbing}}$ width in the $xy$-plane ($d_{\mathrm{limbing}}=0.03\,\mathrm{m}$, following \citealt{compare-zhang_novel_2019}), and points belonging to bins that do not satisfy

\begin{equation}
    \label{eq:limbing_count}
    \left| g_{j}^{i}\right| \geq k_{\mathrm{limbing}} \max_{g_{j}^{i}\in G_i}\left| g_{j}^{i}\right|
\end{equation}
\noindent are removed, where $G_i$ is the set of all bins of the $i$-th cluster, $g_{j}^{i}$ denotes the $j$-th bin of the $i$-th cluster, $|\cdot|$ denotes the number of elements, and $k_{\mathrm{limbing}}$ is the minimum fraction of the maximum point count among the bins required for a bin to be retained. Limbing may separate groups of stems that were initially connected through regions of sparse points. Therefore, the connected component segmentation step (see \cref{sec:vestemsdet_clust}) is repeated using the same parameters. Cluster rejection and limbing are then performed once more before proceeding to the merging step.

The elongation-based filtering step is adapted directly from \citet{compare-zhang_novel_2019}, while the stem limbing procedure follows the same general approach but uses a different point count thresholding method. The second clustering is also retained, but for a different reason: \citet{compare-zhang_novel_2019} repeat connected component segmentation with a larger voxel size to address over-segmentation, whereas it is repeated here with identical parameters to address under-segmentation.

\subsubsection{Stem segment post-processing: cluster merging}
\label{sec:vestemsdet_merge}

Due to the coarse spatial scale of the \ensuremath{H}-based filtering (see \cref{sec:vestemsdet_filtering}), retained tree stems may have large gaps in the middle. Even with an ideal filtering result, due to the nature of LiDAR data, sparsely scanned or completely occluded stem regions may break the connectivity of the stem, preventing connected component segmentation from identifying it as a single component and resulting in over-segmentation.

In detection tasks, the final output is the locations of individual tree stems, making the individual stem segmentation result intermediate data. This means that duplicate detections caused by over-segmentation could be addressed with non-maximum suppression \citep{voxelentropy_sstd25}. However, the detection algorithm proposed in this study uses $z$-extents $\Delta z$ of individual segments as statistical weights in a dynamic filtering criterion (explained in \cref{sec:vestemsdet_postp2}). Therefore, cluster merging is necessary to strengthen the signal of potential tree stems in the subsequent filtering step. The outline of the cluster merging algorithm is as follows:

\begin{enumerate}[label=(\roman*)]
    \item \textbf{Estimate each cluster's size:} To avoid computationally expensive circle fitting, the pseudo-radius is estimated from the central proportion $q_{\hat{r}}$ of the $x$- and $y$-coordinate distributions. To avoid sorting each cluster's points, the quantiles defining this central proportion are approximated using histograms, with the bin size $d_{\hat{r}}$ setting the upper bound for position error (see \cref{alg:pseudorad}). In this study, $q_{\hat{r}} = \ensuremath{0.95}$ and $d_{\hat{r}} = \ensuremath{0.1\,\mathrm{m}}$;
    
    \item \textbf{Remove thin clusters:} Clusters with $\hat{r}_i \leq \theta_{\hat{r}}$ are removed. In this study, $\theta_{\hat{r}} = \ensuremath{0.05\,\mathrm{m}}$, equal to the minimum spatial resolution for pseudo-radius evaluation $d_{\hat{r}}/2$;
    
    \item \textbf{Merge clusters based on horizontal proximity:} For each cluster in descending order of $\Delta z_i$, other clusters with centroids within a certain distance of the current cluster's centroid are merged into it (see \cref{alg:cluster_merging}). Two merging radii, $R_{\mathrm{big}}$ and $R_{\mathrm{small}}$, are used. For clusters without $z$-axis overlap, the larger radius $R_{\mathrm{big}}$ accounts for the increasing horizontal separation between segments of inclined stems as their vertical separation increases. For clusters with $z$-axis overlap, the more conservative $R_{\mathrm{small}}$ helps avoid merging separate trees in close proximity. The maximum search distance is limited by $R_{\mathrm{merge}}=\ensuremath{1.5\,\mathrm{m}}$. The two radii are computed as follows:

    \begin{align}
        \label{eq:merge_rbig}
        R_{\mathrm{big}} &= \min\left(k_R\hat{r},R_{\mathrm{merge}}\right)\\
        \label{eq:merge_rsmall}
        R_{\mathrm{small}} &= \min\left(k_r \hat{r}, R_{\mathrm{merge}}\right)
    \end{align}

    \noindent where $k_R$ and $k_r$ are free parameters set to $k_R = \ensuremath{1.5}$ and $k_r = \ensuremath{1.1}$ in this study. To prevent crown segments from being merged with stem segments, which typically differ in width, an additional rule is applied when clusters do not overlap along the $z$-axis: merging is permitted only if the ratio of their pseudo-radii satisfies

    \begin{equation}
        \label{eq:pseudor_ratio}
        \frac{\hat{r}_{\mathrm{top}}}{\hat{r}_{\mathrm{bottom}}} \leq \theta_{\mathrm{top}}
    \end{equation}

    \noindent where $\hat{r}_{\mathrm{top}}$ and $\hat{r}_{\mathrm{bottom}}$ denote the pseudo-radii of the top and bottom clusters, respectively, and the pseudo-radius ratio threshold is $\theta_{\mathrm{top}}=\ensuremath{2.0}$ in this study.
\end{enumerate}

\begin{algorithm}[!ht]
\caption{Pseudo-radius estimation}
\label{alg:pseudorad}
\begin{algorithmic}[1]
    \Require Cluster $c_i$, quantile $q_{\hat{r}}$, bin size $d_{\hat{r}}$
    \Ensure Pseudo-radius $\hat{r}_i$

    \State Construct $x$ and $y$ coordinate histograms $\mathcal{H}_x$ and $\mathcal{H}_y$ of $c_i$ using bin size $d_{\hat{r}}$

    \State $n_{\mathrm{thresh}} \gets \left\lceil \frac{1-q_{\hat{r}}}{2}|c_i| \right\rceil$

    \ForAll{histograms $\mathcal{H} \in \{\mathcal{H}_x,\mathcal{H}_y\}$}
        \State $n \gets 0$
        \ForAll{bins $b$ in ascending order}
            \State $n \gets n + \mathcal{H}[b]$
            \If{$n \geq n_{\mathrm{thresh}}$}
                \State $b_{\min} \gets$ lower edge of bin $b$
                \State \textbf{break}
            \EndIf
        \EndFor

        \State $n \gets 0$
        \ForAll{bins $b$ in descending order}
            \State $n \gets n + \mathcal{H}[b]$
            \If{$n \geq n_{\mathrm{thresh}}$}
                \State $b_{\max} \gets$ upper edge of bin $b$
                \State \textbf{break}
            \EndIf
        \EndFor
    \EndFor

    \State $w_x \gets b_{\max,x} - b_{\min,x}$
    \State $w_y \gets b_{\max,y} - b_{\min,y}$
    \State $\hat{r}_i \gets \frac{1}{2}\max(w_x,w_y)$
\end{algorithmic}
\end{algorithm}

\begin{algorithm}[!ht]
\caption{Cluster merging}
\label{alg:cluster_merging}
\begin{algorithmic}[1]
    \Require Clusters $\mathcal{C}$, merging parameters $k_R$, $k_r$,
    $R_{\mathrm{merge}}$, $\theta_{\hat{r}}$, $\theta_{\mathrm{top}}$ and pseudo-radius parameters
    $q_{\hat{r}}$ and $d_{\hat{r}}$
    \Ensure Merged clusters $\mathcal{C}'$

    \ForAll{$c_i \in \mathcal{C}$}
        \State Determine pseudo-radius $\hat{r}_i$ using \cref{alg:pseudorad}
        \State Compute $xy$-plane centroid $\bar{\mathbf{c}}_i$ of $c_i$
        \State Compute $z$-extent $\Delta z_i$
        \If{$\hat{r}_i \leq \theta_{\hat{r}}$}
            \State Reject $c_i$
        \EndIf
    \EndFor

    \State Sort $\mathcal{C}$ by $\Delta z_i$ in decreasing order

    \ForAll{$c_i \in \mathcal{C}$}
        \If{$c_i$ is rejected or already reassigned}
            \State Skip to next iteration
        \EndIf

        \State Compute $R_{\mathrm{big}}$ according to \cref{eq:merge_rbig}
        \State Compute $R_{\mathrm{small}}$ according to \cref{eq:merge_rsmall}
        \State $\mathcal{N}_i \gets \Call{RadiusSearch}{\bar{\mathbf{c}}_i, R_{\mathrm{big}}}$

        \ForAll{$c_j \in \mathcal{N}_i$}
            \If{$c_j$ is rejected or already reassigned}
                \State Skip to next iteration
            \EndIf

            \If{$c_i$ and $c_j$ overlap along the $z$-axis}
                \If{$\|\bar{\mathbf{c}}_i-\bar{\mathbf{c}}_j\|_2 > R_{\mathrm{small}}$}
                    \State Skip to next iteration
                \EndIf
            \Else
                \If{Pseudo-radii too different (\cref{eq:pseudor_ratio})}
                    \State Skip to next iteration
                \EndIf
            \EndIf

            \State Reassign $c_j$ to $c_i$
        \EndFor

        \State Mark $c_i$ as reassigned
    \EndFor

    \State $\mathcal{C}' \gets$ Merge clusters with the same assigned label
    \State \Return $\mathcal{C}'$
\end{algorithmic}
\end{algorithm}

\subsubsection{Stem segment post-processing: final cluster filtering}
\label{sec:vestemsdet_postp2}

After cluster merging, the stem candidate set is expected to consist primarily of individual stems and crown fragments. Under favourable conditions, the bottoms of stem clusters should be closer to the ground than those of crown fragments. In \texttt{TreeTool} \citep{compare-montoya_treetool_2021}, floating non-stem clusters are rejected using a static threshold on the cluster bottom $z$-coordinate $b_i$. However, due to dense understorey vegetation and other factors, detected stem segments may also have relatively high bottom coordinates. Inspired by \citet{lit-sun_individual_2025}, a dynamic threshold dependent on the set of stem candidate clusters is used instead. However, unlike \citet{lit-sun_individual_2025}, where the threshold depends on the 75th percentile and inter-quartile range of all $b_i$ values, this study uses a weighted mean and standard deviation. Since crown fragments may far outnumber actual stem detections, the vertical extent of each cluster, $\Delta z_i$, is used as a weight to reduce the influence of crown fragments. Post-merge clusters with $\Delta z_i<\theta_{\Delta z,1}$ are removed, with $\theta_{\Delta z,1} = \ensuremath{2\,\mathrm{m}}$ in this study. Then, using the remaining clusters, the bottom $z$-coordinate threshold $\theta_b$ is computed as follows: 

\begin{align}
    \label{eq:weighted_mean}
    \mu_{\mathrm{w}} &= \frac{\sum_i\Delta z_i \cdot b_i}{\sum_{i} \Delta z_i} \\
    \label{eq:weighted_std}
    \sigma_{\mathrm{w}} &= \sqrt{\frac{\sum_i\Delta z_i \cdot \left(b_i - \mu_{\mathrm{w}}\right)^2}{\sum_{i} \Delta z_i}} \\
    \label{eq:h_thr}
    \theta_{b} &= \mu_{\mathrm{w}} + k_{\sigma}\sigma_{\mathrm{w}}
\end{align}

\noindent where $k_{\sigma}$ is a free parameter controlling the strictness of the $b$ filter, set to $k_{\sigma}=1.0$ in this study. The final set of detected stem segments consists of all clusters satisfying $b_i < \theta_{b}$.

In the preceding steps of the detection pipeline, detailed in \cref{sec:vestemsdet_filtering,sec:vestemsdet_clust,sec:vestemsdet_postp1,sec:vestemsdet_merge}, there is no requirement for the point cloud to be normalized, i.e. the ground level to be at $0\,\mathrm{m}$. The final $b$ filter, however, requires the height of each cluster relative to the ground surface to be known or at least approximated. For raw point clouds, where the ground points are present and in their original shape, a coarse Digital Terrain Model (DTM) is efficiently constructed using only the Voxel Entropy grid (see \cref{sec:method_dtm}). The point cloud itself remains unmodified; the DTM is used solely to estimate the height of each cluster above the local ground surface.

\subsubsection{Stem location}

The predicted location is obtained by averaging the $x$- and $y$-coordinates of points within the lowest $1.5\,\mathrm{m}$ of each final cluster.

\subsection{Voxel Entropy in established precision forestry workflows}
\label{sec:method_integrate}

This section describes three Voxel-Entropy-based components that can be easily integrated into existing workflows: efficient coarse pre-filtering of crown regions (\cref{sec:apply_prefilter}), automatic suggestion of a $z$-axis crop region for individual stem detection (\cref{sec:apply_hband}), and a one-shot coarse DTM without ground classification (\cref{sec:method_dtm}). In this study, the above-mentioned components interfaced with \texttt{TreeTool} \citep{compare-montoya_treetool_2021}, \texttt{3DFin} \citep{compare-laino_3dfin_2024}, and \texttt{VEstems-det} with non-normalized inputs, respectively.

\subsubsection{Pre-filtering for neighbourhood-based features}
\label{sec:apply_prefilter}

Crown points make up the majority of a leaf-on forest point cloud \citep{more_leaves}. As a consequence, most radius queries for pointwise geometric features are performed on crown points, and the high point densities in crown regions make these queries more expensive than those around stem points. An efficient way to pre-emptively filter out large parts of crown regions could significantly speed up individual stem detection algorithms based on neighbourhood features, such as \texttt{TreeTool} \citep{compare-montoya_treetool_2021}.

As demonstrated in the previous study \citep{voxelentropy_sstd25}, filtering out points with Voxel Entropy $\ensuremath{H} \geq 0.8$ can remove up to half of foliage points, while keeping significant parts of the stems intact. Moreover, since filtering is performed in $1\,\mathrm{m}^{3}$ cubes, points sufficiently far from the boundaries of retained voxels retain their original neighbourhoods when computing local features with spatial scales substantially smaller than the voxel side length. For example, using local curvature (\cref{eq:ncr}) search radii of $5\,\mathrm{cm}$ in \citet{compare-zhang_novel_2019} and $10\,\mathrm{cm}$ in \cite{compare-montoya_treetool_2021}, approximately $73\,\%$ and $51\,\%$ of a single retained voxel's volume, respectively, is unaffected by boundary truncation, and points within this region retain the same local curvature values as in the original, unfiltered point cloud. The percentages given above are lower bounds, since voxels originally surrounded by empty space remain unaffected in their entirety. Moreover, the influence of truncated regions on geometric feature values near the boundaries of retained voxels may have either a positive or a negative effect on filtering accuracy, depending on the geometry of the removed regions.

In this study, \ensuremath{H}-based pre-filtering (see \cref{sec:vestemsdet_filtering}) was benchmarked against \texttt{TreeTool}. Although \citet{voxelentropy_sstd25} used $\theta_{\ensuremath{H}}=0.8$, this threshold was selected based on retained wood and leaf point volumes rather than downstream detection performance. This study addresses this gap by evaluating alternative filtering thresholds.

\subsubsection{Determining a favourable height band for stem detection}
\label{sec:apply_hband}

\begin{figure}[!ht]
    \centering
    \includegraphics[width=\linewidth]{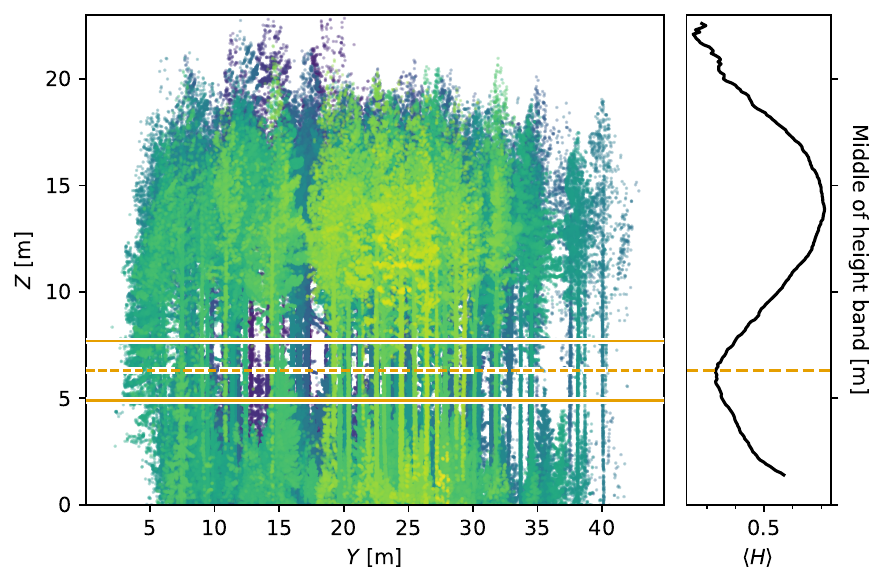}
    \caption{Automatic suggestion of the $z$-axis crop region for individual stem detection based on the first minimum of the mean Voxel Entropy (\ensuremath{H}) curve. The left panel shows a side view of the forest point cloud, coloured by depth (lighter points are closer), with dense understorey vegetation. The right panel shows mean \ensuremath{H} against height band centre. The dashed orange line marks the height of the first local minimum, and the solid orange lines indicate the suggested height band's upper and lower bounds.}
    \label{fig:auto_hband}
\end{figure}

Methods that operate on a cropped height band, such as \texttt{3DFin} \citep{compare-laino_3dfin_2024}, rely on the user providing $z$-axis bounds of a region without excessive understorey vegetation or foliage. Typically, when the default height band does not lead to satisfactory results, the parameter is picked via manual visual inspection. However, the notion of a height band without excessive understorey vegetation and foliage aligns well with low Voxel Entropy (\ensuremath{H}) -- it may be possible to determine a height band conducive to individual tree stem detection automatically. Starting from the ground, the mean \ensuremath{H} in a sliding height band is expected to decrease as the stems become exposed, start increasing when entering the canopy, and decrease to zero as the final tree tops leave the window. Therefore, the height band where tree stems are maximally exposed is likely to lie close to the first minimum point of the mean \ensuremath{H} curve. \Cref{fig:auto_hband} shows the mean \ensuremath{H} graph and the resulting suggested height band for \textit{Plot\_3} from the \textit{ForestSemantic} dataset \citep{dataset-liang_forestsemantic_2025}. \textit{Plot\_3} features well-exposed stems extending above a relatively tall layer of dense understorey vegetation, potentially making stem detection difficult with \texttt{3DFin}'s default height band of $[0.7\,\mathrm{m},3.5\,\mathrm{m}]$. Automatic height band selection is efficient with linear time complexity and can be easily integrated into compatible algorithms as the first processing step.

\subsubsection{Coarse DTM without ground classification}
\label{sec:method_dtm}

A Digital Terrain Model (DTM) is a raster representation of ground elevation, typically constructed by classifying the point cloud into ground and off-ground points and then rasterizing the ground points. Commonly used algorithms, such as the Cloth Simulation Filter \citep{csf} and Simple Morphological Filter \citep{pingel_smrf_2013}, traverse the point cloud from the bottom up and iteratively build a model of the terrain shape. However, ground classification algorithms are sensitive to floating noise points below the terrain (\textit{low points}), which may require additional pre-processing \citep{elm}.

This study presents a one-shot method for constructing an approximate coarse DTM using only Voxel Entropy (\ensuremath{H}):

\begin{enumerate}[label=(\roman*)]
    \item High-\ensuremath{H} voxels, i.e. those satisfying $\ensuremath{H} \geq \theta_{\ensuremath{H}}$, are grouped into columns with matching $x$- and $y$-axis indices. The voxel with the lowest $z$-axis index is then selected from each column.
    \item An initial DTM is constructed with raster cell dimensions matching the voxel side length $d_{\ensuremath{H}}$, using the median $z$ coordinate of each selected voxel as its height value.
    \item When reusing the voxel grid from the initial filtering step of \texttt{VEstems-det} with $d_{\ensuremath{H}}=1.0\,\mathrm{m}$ for constructing the initial DTM in the preceding steps, off-ground points, such as points from tree crowns, may be accidentally included, due to the occasional gaps in terrain coverage caused by occlusions. A coarse final DTM, $d_{\mathrm{DTM}}=3.0\,\mathrm{m}$ in this study, is made using the initial raster's points. Every cell of the final raster keeps only the minimum height of the initial DTM's cells within it, mostly eliminating the above-mentioned off-ground points.  
\end{enumerate}

\begin{figure}[!ht]
    \centering
    \includegraphics[width=\linewidth]{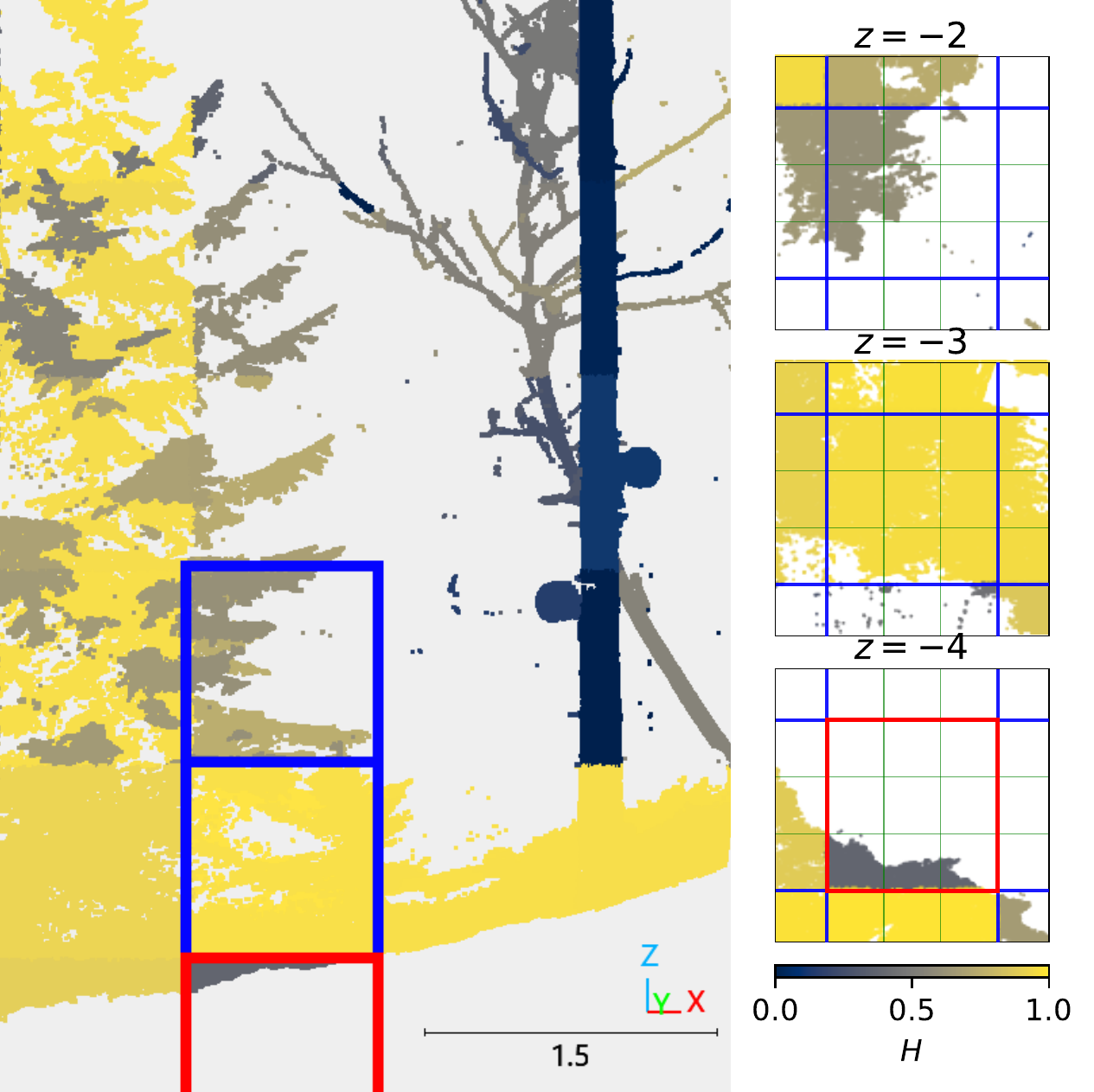}
    \caption{Terrain points in a low-entropy voxel (red square). Right: top-down views of $xy$-plane slices at different $z$-axis levels, with the main voxel (blue) and subvoxel (green) grids, as in \cref{fig:ve_computation}. Without ground normalization, sloped terrain may extend into mostly empty edge voxels.}
    \label{fig:dtm_low_h}
\end{figure}

In sloped terrain, truncated ground segments may occupy mostly empty voxels, producing low-\ensuremath{H} voxels of terrain points, see the red highlight in \cref{fig:dtm_low_h}. This means that even when no off-ground voxels are mistakenly used for the DTM construction, the terrain depth in each cell may be underestimated by up to $d_{\ensuremath{H}}$.

Although developed as an efficient fallback when the input to \texttt{VEstems-det} is a non-normalized point cloud (see \cref{sec:vestemsdet_postp2}), the \ensuremath{H}-based DTM construction method can also be used independently. Since DTM accuracy evaluation is beyond the scope of this article, further investigation into its accuracy and wider applicability is left to a follow-up study.

\section{Results}
\label{sec:4res}

All algorithms were benchmarked on a computing cluster, with 32 CPU cores allocated per task on Intel\textregistered Xeon\textregistered E5-2698 v4 processors. A voxel resolution of $2\,\mathrm{cm}$ was used for \texttt{3DFin} and \texttt{TreeTool}, with all other parameters set to their default values.

For TLS and PLS plots, the stand-alone Voxel-Entropy-based detection algorithm \texttt{VEstems-det} was used with the parameters given in \cref{tab:vestems_pred_params} only varying the filtering threshold $\theta_{\ensuremath{H}}$ in \cref{sec:res_vestems} to determine the recommended value.

Since \texttt{3DFin} and \texttt{TreeTool} were designed for high-density TLS data, the main evaluation and comparisons were conducted on the four available TLS datasets, comprising 11 plots in total (see \cref{tab:datasets}). Performance on other LiDAR modalities is reported separately in \cref{sec:res_pls_uls}. Unless stated otherwise, all evaluations used the subset of ground-truth trees with $h\geq10\,\mathrm{m}$. Plot-wise detection results for the extended set of marked trees with $h\geq2\,\mathrm{m}$, including young trees and understorey vegetation, are provided in \cref{appendix:all_pred_2m}.

In all detection evaluation result tables, precision, recall, and F1-scores are rounded to two decimal places, whereas F1-ranks are based on unrounded F1-scores, so seemingly equal values may have different ranks.

\subsection{3DFin with automatic height band suggestion}
\label{sec:res_3dfin}

\Cref{tab:hband_avg_rank} presents F1-score rank statistics for \texttt{3DFin} using predefined crop height bands of $2.8\,\mathrm{m}$ width, shifted in $1\,\mathrm{m}$ intervals between $0.7\,\mathrm{m}$ and $10.5\,\mathrm{m}$, and the \ensuremath{H}-based automatic height band (see \cref{fig:auto_hband}), constrained to the same height range. Since most plots lack dense, tall understorey vegetation, the automatic method ties with $[0.7,3.5]$ and $[1.7,4.5]$ in median F1 rank. However, the automatic method achieved the best average rank and a standard deviation half that of either leading static setting, reflecting its more consistent performance across plots with varying understorey conditions. Overall, its performance is usually comparable to the best height band from the sweep (see \cref{tab:3dfin_pred_all} for plot-wise results for every height band). The automatic approach, hereafter referred to as \texttt{3DFin-VE}, was used in all subsequent comparisons.
\begin{table}[!ht]
\caption{3DFin individual tree ($h \geq 10\,\mathrm{m}$) detection F1-score rank statistics of automatic and fixed height bands across all 11 TLS plots.}
\label{tab:hband_avg_rank}
\centering
\begin{tabular}{@{}lrrr@{}}
\toprule
Height band [m] &
\makecell{Mean\\rank} &
\makecell{Std. dev.\\of rank} &
\makecell{Median\\rank} \\
\midrule

{}Automatic  & 3.32 & 1.30 & 3.00 \\
{}[0.7, 3.5]  & 4.14 & 2.58 & 3.00 \\
{}[1.7, 4.5]  & 3.55 & 2.53 & 3.00 \\
{}[2.7, 5.5]  & 4.50 & 1.19 & 4.00 \\
{}[3.7, 6.5]  & 5.05 & 1.36 & 5.00 \\
{}[4.7, 7.5]  & 5.05 & 1.59 & 5.00 \\
{}[5.7, 8.5]  & 5.68 & 1.48 & 5.50 \\
{}[6.7, 9.5]  & 6.91 & 1.36 & 8.00 \\
{}[7.7, 10.5]  & 6.82 & 3.13 & 9.00 \\
\bottomrule
\end{tabular}
\end{table}

\subsection{TreeTool with pre-filtering}
\label{sec:res_treetool}

\Cref{tab:vefilter_avg_rank} presents F1-score rank statistics for baseline \texttt{TreeTool} and \ensuremath{H}-based pre-filtering from \citet{voxelentropy_sstd25}. Plot-wise performance for every \texttt{TreeTool} configuration is given in \cref{tab:treetool_pred_all}. The baseline \texttt{TreeTool} tends to have lower precision than the pre-filtered variants, as pre-filtering removes substantial portions of the point cloud, reducing the opportunities for false positive detections. However, recall for pre-filtered variants with $\theta_{\ensuremath{H}}\geq0.7$ generally matches or exceeds that of the baseline. The pre-filtering configuration with $\theta_{\ensuremath{H}}=0.7$, which achieved the best mean F1-score rank and reduced total processing time by an average of $60\,\%$ in the TLS plots, is hereafter referred to as \texttt{TreeTool-VE0.7}. Both this configuration and the baseline \texttt{TreeTool} were selected for subsequent comparisons.
\begin{table}[!ht]
\caption{TreeTool individual tree ($h \geq 10\,\mathrm{m}$) detection F1-score rank statistics of baseline and a range of Voxel Entropy filtering thresholds across all 11 TLS plots.}
\label{tab:vefilter_avg_rank}
\centering
\begin{threeparttable}
\begin{tabular}{@{}lrrrr@{}}
\toprule
\makecell[l]{$\theta_{\ensuremath{H}}$\tnote{a}} &
\makecell{Mean\\rank} &
\makecell{Std. dev.\\of rank} &
\makecell{Median\\rank} &
\makecell{Mean runtime\\reduction [\%]\tnote{b}} \\
\midrule

--  & 3.91 & 1.18 & 4.00 & -- \\
0.5  & 4.55 & 1.71 & 6.00 & 75.3 \\
0.6  & 2.82 & 1.74 & 2.00 & 69.1 \\
0.7  & 2.64 & 1.67 & 1.50 & 59.8 \\
0.8  & 3.45 & 1.36 & 3.00 & 45.4 \\
0.9  & 3.64 & 1.65 & 5.00 & 20.1 \\
\bottomrule
\end{tabular}
\begin{tablenotes}
\footnotesize
\item[a] Voxel Entropy threshold.
\item[b] $(1 - t_{\mathrm{filtered}}/t_{\mathrm{baseline}})\cdot 100\,\%$.
\end{tablenotes}
\end{threeparttable}
\end{table}

\subsection{VEstems-det -- stand-alone algorithm}
\label{sec:res_vestems}

\texttt{VEstems-det} was run with a range of thresholds $\theta_{\ensuremath{H}}$ on the 11 TLS plots. \Cref{tab:vestemsdet_avg_rank} suggests that based on the F1-score rank, the best performance is likely to be achieved with $\theta_{\ensuremath{H}} = 0.7$, which was used for all subsequent comparisons. Detection performance evaluation for every combination of forest plot and $\theta_{\ensuremath{H}}$ from \cref{tab:vestemsdet_avg_rank} is provided in \cref{tab:vestems_pred_all}.

\begin{table}[!ht]
\caption{VEstems-det individual tree ($h \geq 10\,\mathrm{m}$) detection F1-score rank statistics with different Voxel Entropy thresholds across all 11 TLS plots.}
\label{tab:vestemsdet_avg_rank}
\centering
\begin{tabular}{@{}lrrr@{}}
\toprule
\makecell[l]{$\theta_{\ensuremath{H}}$} &
\makecell{Mean\\rank} &
\makecell{Std. dev.\\of rank} &
\makecell{Median\\rank} \\
\midrule

0.3  & 5.82 & 0.57 & 6.00 \\
0.4  & 4.73 & 0.86 & 5.00 \\
0.5  & 3.68 & 1.13 & 4.00 \\
0.6  & 2.55 & 0.75 & 3.00 \\
0.7  & 1.77 & 0.96 & 1.50 \\
0.8  & 2.45 & 1.25 & 2.00 \\
\bottomrule
\end{tabular}
\end{table}

\subsubsection{Performance on raw point clouds}

\Cref{tab:raw_all_tls_eval} shows plot-wise performance on TLS datasets with ground points available. Using raw point clouds introduces two potential challenges:
\begin{enumerate}[label=(\roman*)]
\item Ground points increase the entropy of stem bottom voxels, effectively shortening the detectable length by up to $d_{\ensuremath{H}}=1\,\mathrm{m}$;
\item Without ground normalization, the distribution of cluster bottom coordinates provides little useful information for rejecting false positives (see \cref{sec:vestemsdet_postp2}).
\end{enumerate}

\noindent To isolate the influence of these factors, the raw point clouds were translated in the $xy$-plane by the same amount as their normalized counterparts. This ensured that each pair of raw and normalized point clouds shared the same $xy$-plane voxel grid, while their $z$-axis voxel grids could differ.

The most extreme terrain slopes of $22^{\circ}$ and $32^{\circ}$ are featured in \textit{WB} from \textit{Wan21} \citep{dataset-wan_novel_2021} and \textit{ofental\_val} from \textit{Cherlet26} \citep{dataset-cherlet}, respectively. The stems in \textit{WB} are well-exposed and the understorey vegetation is mostly limited to grass and shrubbery up to $1\,\mathrm{m}$ in height; for both normalized and raw plots, \texttt{VEstems-det} yielded high F1-scores of $0.95$, showing the efficacy of the coarse DTM described in \cref{sec:method_dtm}. Performance remained comparable for \textit{Cst} where, just like in \textit{WB}, the normalized point cloud yielded higher recall, while detection on the raw point cloud had higher precision.
\textit{DL} deviated from this trend, with precision decreasing from $0.94$ to $0.74$. The presence of ground points raises the entropy of cluster bottom voxels, increasing their mean elevation and decreasing their $z$-extent. Together with possible error in elevation estimation, the cluster bottom elevation threshold (\cref{eq:h_thr}) increased from $9.8\,\mathrm{m}$ to $11.6\,\mathrm{m}$, allowing additional crown edge clusters to pass the filter.
Unlike \textit{WB}, where detection performance was maintained despite the steep terrain, \textit{ofental\_val} exhibited a substantial performance decline when processed using the raw point cloud. The plot features trees with low-reaching foliage and branch-covered stems, making detection challenging even after removing the ground and understorey vegetation. In \textit{Cherlet26}, ground and understorey vegetation are assigned to the same class, which was removed during pre-processing of the normalized point clouds. A larger decline in performance occurred in \textit{robsoncreek\_val}, where the F1-score decreased from 0.81 to 0.57. As in the other \textit{Cherlet26} plots, the ground class includes understorey vegetation, which in this case forms a dense, nearly continuous vegetation cover approximately $5\,\mathrm{m}$ high across the forest floor. This plot is included in the table for completeness.

Detection performance on \textit{ForestSemantic} \citep{dataset-liang_forestsemantic_2025} was comparable between raw and normalized point clouds, with normalization yielding marginally higher F1-scores (by 0.01 to 0.02 across all plots).
\begin{table*}[!ht]
\caption{\texttt{VEstems-det-0.7} TLS detection performance comparison using normalized and raw point clouds.}
\label{tab:raw_all_tls_eval}
\centering
\small
\begin{tabular}{@{}llrrrrrrrr@{}}
\toprule
Dataset & Plot & Ground & time [s] & TP & FP & FN & Prec & Rec & F1 \\
\midrule

ForestSemantic & Plot\_1 & normalized & 24.8 & 44 & 1 & 2 & \textbf{0.98} & \textbf{0.96} & \textbf{0.97}  \\
 &  & raw & 41.3 & 43 & 2 & 3 & 0.96 & 0.93 & 0.95  \\\cmidrule(lr){2-10}
 & Plot\_3 & normalized & 37.2 & 89 & 1 & 2 & 0.99 & \textbf{0.98} & \textbf{0.98}  \\
 &  & raw & 50.1 & 85 & 0 & 6 & \textbf{1.00} & 0.93 & 0.97  \\\cmidrule(lr){2-10}
 & Plot\_5 & normalized & 31.5 & 34 & 9 & 7 & \textbf{0.79} & \textbf{0.83} & \textbf{0.81}  \\
 &  & raw & 43.0 & 33 & 10 & 8 & 0.77 & 0.80 & 0.79  \\\midrule
Cherlet26 & litchfield\_val & normalized & 11.8 & 40 & 2 & 2 & \textbf{0.95} & \textbf{0.95} & \textbf{0.95}  \\
 &  & raw & 17.4 & 40 & 11 & 2 & 0.78 & \textbf{0.95} & 0.86  \\\cmidrule(lr){2-10}
 & ofental\_val & normalized & 23.0 & 40 & 12 & 29 & 0.77 & \textbf{0.58} & \textbf{0.66}  \\
 &  & raw & 25.7 & 32 & 6 & 37 & \textbf{0.84} & 0.46 & 0.60  \\\cmidrule(lr){2-10}
 & robsoncreek\_val & normalized & 10.9 & 58 & 15 & 12 & \textbf{0.79} & \textbf{0.83} & \textbf{0.81}  \\
 &  & raw & 15.2 & 48 & 51 & 22 & 0.48 & 0.69 & 0.57  \\\cmidrule(lr){2-10}
 & wytham\_val & normalized & 21.9 & 74 & 70 & 18 & 0.51 & \textbf{0.80} & 0.63  \\
 &  & raw & 28.4 & 73 & 54 & 19 & \textbf{0.57} & 0.79 & \textbf{0.67}  \\\midrule
Wan21 & Cst & normalized & 10.9 & 23 & 1 & 0 & 0.96 & \textbf{1.00} & \textbf{0.98}  \\
 &  & raw & 12.7 & 21 & 0 & 2 & \textbf{1.00} & 0.91 & 0.95  \\\cmidrule(lr){2-10}
 & DL & normalized & 23.0 & 15 & 1 & 0 & \textbf{0.94} & \textbf{1.00} & \textbf{0.97}  \\
 &  & raw & 27.1 & 14 & 5 & 1 & 0.74 & 0.93 & 0.82  \\\cmidrule(lr){2-10}
 & WB & normalized & 13.4 & 20 & 2 & 0 & 0.91 & \textbf{1.00} & \textbf{0.95}  \\
 &  & raw & 19.6 & 18 & 0 & 2 & \textbf{1.00} & 0.90 & 0.95  \\
\bottomrule
\end{tabular}
\end{table*}

\subsection{Comparisons between 3DFin, TreeTool and VEstems-det}
\label{sec:res_tls}

Plot-wise detection evaluation results for the algorithm configurations chosen in \cref{sec:res_3dfin,sec:res_treetool,sec:res_vestems} are given in \cref{tab:all_tls_eval}. In terms of F1-score, \texttt{3DFin-VE} is the top ranking (or tied) approach in 9 out of the 11 TLS plots. For \textit{Plot\_5} of \textit{ForestSemantic}, \texttt{3DFin-VE} failed to find any clusters due to the tall understorey vegetation being heavily intermeshed with the target trees, even at the minimum-\ensuremath{H} height band (see \cref{sec:apply_hband}). The \ensuremath{H} profile of \textit{Plot\_5} (panel c from \cref{fig:all_hbands}) is degenerate: the excessive understorey vegetation causes mean entropy to start at its maximum value and decrease almost monotonically throughout the search range. The first minimum is weakly defined, and its location is sensitive to minute shifts in coordinates: rounding the coordinates to $0.01\,\mathrm{m}$ precision shifted the suggested height band up by $2.5\,\mathrm{m}$.

Pre-filtering with $\theta_{\ensuremath{H}}=0.7$ improved or maintained \texttt{TreeTool} performance across all TLS datasets except \textit{ForestSemantic}, where the baseline achieved 0.02 higher recall values in \textit{Plot\_1} and \textit{Plot\_3}, and a 0.09 higher F1-score on \textit{Plot\_5}, with both higher precision and recall. Still, \texttt{TreeTool} variants rank higher than \texttt{3DFin-VE} or \texttt{VEstems-det-0.7} in only 3 plots: \textit{ofental\_val}, \textit{wytham\_val}, and \textit{Plot\_5}.

\begin{figure}
\centering
\includegraphics[width=\linewidth]{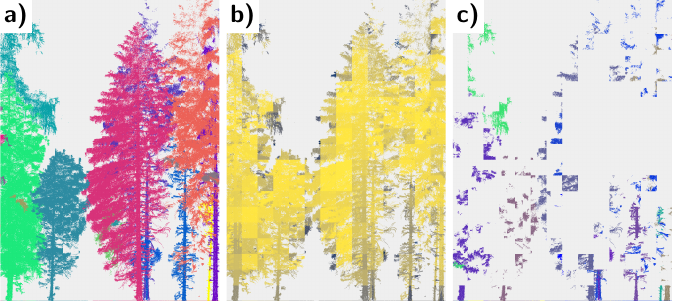}
\caption{Unfavourable conditions for \texttt{VEstems-det} due to low-reaching crowns and stems covered in dense branches. a) Original point cloud, individual trees drawn in random colours; b) Voxel Entropy (\ensuremath{H}) -- lighter colours mean higher entropy; c) Retained points with $\ensuremath{H} < 0.7$.}
\label{fig:unfavorable}
\end{figure}

\texttt{VEstems-det-0.7} ranks highest in \textit{ForestSemantic}. In \textit{Wan21}, it ranks second in every plot, trailing \texttt{3DFin-VE}, which achieved a perfect F1-score of 1.00 throughout the dataset; the largest difference is 0.05 in \textit{WB}. In \textit{LeWoS} and \textit{Cherlet26}, the gap in performance metrics is more pronounced: while \texttt{VEstems-det-0.7} largely maintained competitive recall, the complex understorey vegetation and large exposed branches cause a steep decrease in precision. False positives account for approximately $47\,\%$ of the predictions in \textit{LeWoS} and $49\,\%$ in \textit{wytham\_val}. The only plot with recall below $0.80$ is \textit{ofental\_val}, where recall fell to $0.58$. Many trees in this plot have low-reaching crowns, with branches extending from near the base to the top of their stems. Consequently, even voxels containing stem points near the base exhibit high \ensuremath{H}, leaving many segments retained by the \ensuremath{H} filter with $z$-extents shorter than the minimum required $\theta_{\Delta z,0}=1.5\,\mathrm{m}$, see \cref{fig:unfavorable}.

\begin{table*}[!ht]
\caption{Plot-wise TLS detection performance of selected algorithm configurations.}
\label{tab:all_tls_eval}
\centering
\small
\begin{threeparttable}
\begin{tabular}{@{}llrrrrrrrrr@{}}
\toprule
Dataset & Plot & Algorithm & time [s]\tnote{a} & TP & FP & FN & Prec & Rec & F1 & F1-rank \\
\midrule

ForestSemantic & Plot\_1 & 3DFin-VE & 139.7 & 44 & 1 & 2 & \textbf{0.98} & 0.96 & \textbf{0.97} & 1.5 \\
 &  & TreeTool & 74.7 & 45 & 10 & 1 & 0.82 & \textbf{0.98} & 0.89 & 3 \\
 &  & TreeTool-VE0.7 & 42.2 & 44 & 9 & 2 & 0.83 & 0.96 & 0.89 & 4 \\
 &  & VEstems-det-0.7 & 24.8 & 44 & 1 & 2 & \textbf{0.98} & 0.96 & \textbf{0.97} & 1.5 \\\cmidrule(lr){2-11}
 & Plot\_3 & 3DFin-VE & 219.3 & 86 & 0 & 5 & \textbf{1.00} & 0.95 & 0.97 & 2 \\
 &  & TreeTool & 109.5 & 88 & 5 & 3 & 0.95 & 0.97 & 0.96 & 3 \\
 &  & TreeTool-VE0.7 & 56.2 & 86 & 5 & 5 & 0.95 & 0.95 & 0.95 & 4 \\
 &  & VEstems-det-0.7 & 37.2 & 89 & 1 & 2 & 0.99 & \textbf{0.98} & \textbf{0.98} & 1 \\\cmidrule(lr){2-11}
 & Plot\_5 & 3DFin-VE & --- & 0 & 0 & 41 & 0.00 & 0.00 & 0.00 & 4 \\
 &  & TreeTool & 77.5 & 36 & 19 & 5 & 0.65 & \textbf{0.88} & 0.75 & 2 \\
 &  & TreeTool-VE0.7 & 47.3 & 32 & 24 & 9 & 0.57 & 0.78 & 0.66 & 3 \\
 &  & VEstems-det-0.7 & 31.5 & 34 & 9 & 7 & \textbf{0.79} & 0.83 & \textbf{0.81} & 1 \\\midrule
Cherlet26 & litchfield\_val & 3DFin-VE & 89.3 & 42 & 1 & 0 & \textbf{0.98} & \textbf{1.00} & \textbf{0.99} & 1 \\
 &  & TreeTool & 77.6 & 30 & 19 & 12 & 0.61 & 0.71 & 0.66 & 4 \\
 &  & TreeTool-VE0.7 & 34.0 & 32 & 14 & 10 & 0.70 & 0.76 & 0.73 & 3 \\
 &  & VEstems-det-0.7 & 11.8 & 40 & 2 & 2 & 0.95 & 0.95 & 0.95 & 2 \\\cmidrule(lr){2-11}
 & ofental\_val & 3DFin-VE & 231.0 & 68 & 1 & 1 & \textbf{0.99} & \textbf{0.99} & \textbf{0.99} & 1 \\
 &  & TreeTool & 261.6 & 61 & 20 & 8 & 0.75 & 0.88 & 0.81 & 3 \\
 &  & TreeTool-VE0.7 & 52.7 & 63 & 7 & 6 & 0.90 & 0.91 & 0.91 & 2 \\
 &  & VEstems-det-0.7 & 23.0 & 40 & 12 & 29 & 0.77 & 0.58 & 0.66 & 4 \\\cmidrule(lr){2-11}
 & robsoncreek\_val & 3DFin-VE & 86.6 & 65 & 8 & 5 & \textbf{0.89} & \textbf{0.93} & \textbf{0.91} & 1 \\
 &  & TreeTool & 76.1 & 40 & 23 & 30 & 0.63 & 0.57 & 0.60 & 4 \\
 &  & TreeTool-VE0.7 & 27.9 & 37 & 15 & 33 & 0.71 & 0.53 & 0.61 & 3 \\
 &  & VEstems-det-0.7 & 10.9 & 58 & 15 & 12 & 0.79 & 0.83 & 0.81 & 2 \\\cmidrule(lr){2-11}
 & wytham\_val & 3DFin-VE & 69.3 & 70 & 4 & 22 & \textbf{0.95} & 0.76 & \textbf{0.84} & 1 \\
 &  & TreeTool & 111.6 & 61 & 26 & 31 & 0.70 & 0.66 & 0.68 & 2.5 \\
 &  & TreeTool-VE0.7 & 46.0 & 61 & 26 & 31 & 0.70 & 0.66 & 0.68 & 2.5 \\
 &  & VEstems-det-0.7 & 21.9 & 74 & 70 & 18 & 0.51 & \textbf{0.80} & 0.63 & 4 \\\midrule
LeWoS & LeWoS & 3DFin-VE & 537.5 & 52 & 12 & 8 & \textbf{0.81} & \textbf{0.87} & \textbf{0.84} & 1 \\
 &  & TreeTool & 470.3 & 51 & 75 & 9 & 0.40 & 0.85 & 0.55 & 4 \\
 &  & TreeTool-VE0.7 & 167.7 & 51 & 61 & 9 & 0.46 & 0.85 & 0.59 & 3 \\
 &  & VEstems-det-0.7 & 91.0 & 52 & 46 & 8 & 0.53 & \textbf{0.87} & 0.66 & 2 \\\midrule
Wan21 & Cst & 3DFin-VE & 65.0 & 23 & 0 & 0 & \textbf{1.00} & \textbf{1.00} & \textbf{1.00} & 1 \\
 &  & TreeTool & 69.2 & 23 & 7 & 0 & 0.77 & \textbf{1.00} & 0.87 & 4 \\
 &  & TreeTool-VE0.7 & 21.5 & 23 & 1 & 0 & 0.96 & \textbf{1.00} & 0.98 & 2.5 \\
 &  & VEstems-det-0.7 & 10.9 & 23 & 1 & 0 & 0.96 & \textbf{1.00} & 0.98 & 2.5 \\\cmidrule(lr){2-11}
 & DL & 3DFin-VE & 117.3 & 15 & 0 & 0 & \textbf{1.00} & \textbf{1.00} & \textbf{1.00} & 1 \\
 &  & TreeTool & 101.0 & 15 & 11 & 0 & 0.58 & \textbf{1.00} & 0.73 & 4 \\
 &  & TreeTool-VE0.7 & 33.2 & 15 & 7 & 0 & 0.68 & \textbf{1.00} & 0.81 & 3 \\
 &  & VEstems-det-0.7 & 23.0 & 15 & 1 & 0 & 0.94 & \textbf{1.00} & 0.97 & 2 \\\cmidrule(lr){2-11}
 & WB & 3DFin-VE & 75.4 & 20 & 0 & 0 & \textbf{1.00} & \textbf{1.00} & \textbf{1.00} & 1 \\
 &  & TreeTool & 81.5 & 20 & 6 & 0 & 0.77 & \textbf{1.00} & 0.87 & 4 \\
 &  & TreeTool-VE0.7 & 26.1 & 20 & 4 & 0 & 0.83 & \textbf{1.00} & 0.91 & 3 \\
 &  & VEstems-det-0.7 & 13.4 & 20 & 2 & 0 & 0.91 & \textbf{1.00} & 0.95 & 2 \\
\bottomrule
\end{tabular}
\begin{tablenotes}
\item[a] --- means the run did not complete successfully.
\end{tablenotes}
\end{threeparttable}
\end{table*}

\subsection{Performance in other LiDAR modalities}
\label{sec:res_pls_uls}

To contextualize how \texttt{VEstems-det-0.7} generalizes across different LiDAR domains, comparisons against \texttt{3DFin-VE} and \texttt{TreeTool} variants were made using two PLS datasets, \textit{TreeLearn} \citep{dataset-treelearn} and \textit{LAUTx} \citep{dataset-tockner_lautx_2022}, and one ULS dataset, \textit{FOR-instance} \citep{dataset-puliti_for-instance_2023}.

\subsubsection{Personal Laser Scanning (PLS)}

\begin{figure}[!ht]
\centering
\includegraphics[width=0.75\linewidth]{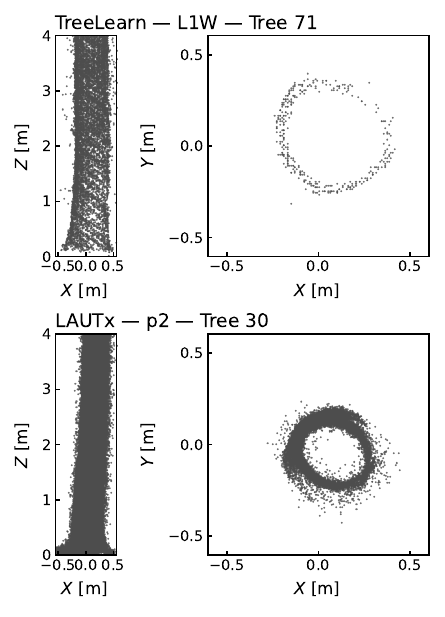}
\caption{Side views of individual tree stems and top-down views of their cross-sections 1.3\,m--1.5\,m above ground. Both datasets were acquired with \textit{ZEB Horizon}, but \textit{LAUTx} data are substantially denser and noisier.}
\label{fig:pls_noise}
\end{figure}

\begin{figure}[!ht]
\centering
\includegraphics[width=\linewidth]{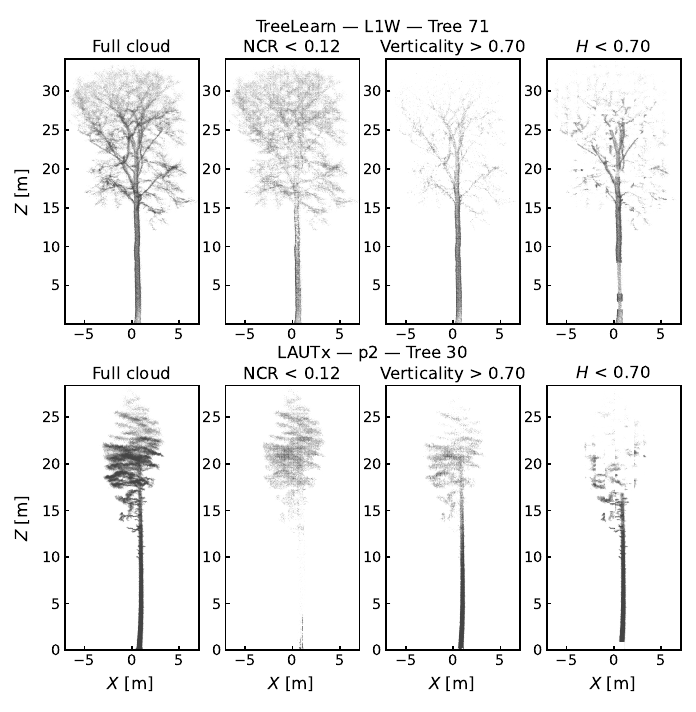}
\caption{Feature-based filtering on two individual trees from \textit{TreeLearn} and \textit{LAUTx}. From left to right: original isolated tree point cloud; local curvature filter from \texttt{TreeTool}; verticality filter from \texttt{3DFin}; Voxel-Entropy-based filter from \texttt{VEstems-det}.}
\label{fig:pls_filtering_res}
\end{figure}

Evaluation results for individual stem detection in PLS data are presented in \cref{tab:all_pls_eval}. \texttt{3DFin-VE} achieved consistently high precision, ranging from 0.96 to 1.00 across both PLS datasets. \texttt{TreeTool}'s precision was more variable, ranging from 0.76 to 1.00 for the baseline, and from 0.71 to 0.84 for the \ensuremath{H}-filtered variant. However, in the \textit{LAUTx} dataset, \texttt{TreeTool} failed to detect over $60\,\%$ of the trees on average. Although both PLS datasets were acquired using the same instrument (see \cref{tab:datasets}), the visual appearance of stems differs considerably between them. The \textit{LAUTx} data are denser but also contain substantially more noise, resulting in stem cross-sections that appear as thick rings (see \cref{fig:pls_noise}). Consequently, the local geometry of stem points in \textit{LAUTx} no longer resembles a smooth surface. This reduces the discriminative power of local curvature (\cref{eq:ncr}), causing most stems to be rejected during filtering (see \cref{fig:pls_filtering_res}).

\texttt{VEstems-det-0.7} achieved competitive recall in the PLS domain, detecting $96\,\%$ of the trees in \textit{TreeLearn} and $\sim 92\,\%$ on average in \textit{LAUTx}, compared to $88\,\%$ and $\sim 98\,\%$ for \texttt{3DFin-VE}, respectively. Precision was more variable, ranging from 0.68 to 0.88 across the \textit{LAUTx} plots, except for \textit{p12}, which achieved 0.98. This precision range was similar to that of \texttt{TreeTool-VE0.7}, suggesting that \ensuremath{H}-based filtering at $\theta_{\ensuremath{H}}=0.7$ exposes non-stem segments that the post-processing of both algorithms struggles to reject. In the leaf-off dataset \textit{TreeLearn}, many false positives were high, upright branches (see \cref{fig:pls_filtering_res}, top-right panel) that cannot be merged with the main stem cluster due to their distance in the $xy$-plane. Exposed branches were also the dominant source of false positives in most \textit{LAUTx} plots. The exception was \textit{p4}, where dense understorey vegetation produced false positives along the crown edges of understorey trees. The filter based on the distribution of cluster-bottom elevations (\cref{sec:vestemsdet_postp2}), designed to reject crown edges, was ineffective in this case.

\begin{table*}[!ht]
\caption{Plot-wise PLS detection performance of selected algorithm configurations.}
\label{tab:all_pls_eval}
\centering
\small
\begin{tabular}{@{}llrrrrrrrrr@{}}
\toprule
Dataset & Plot & Algorithm & time [s] & TP & FP & FN & Prec & Rec & F1 & F1-rank \\
\midrule

TreeLearn & L1W & 3DFin-VE & 266.1 & 175 & 3 & 25 & \textbf{0.98} & 0.88 & \textbf{0.93} & 1 \\
 &  & TreeTool & 202.8 & 178 & 37 & 22 & 0.83 & 0.89 & 0.86 & 2 \\
 &  & TreeTool-VE0.7 & 122.4 & 167 & 40 & 33 & 0.81 & 0.83 & 0.82 & 4 \\
 &  & VEstems-det-0.7 & 84.9 & 193 & 65 & 7 & 0.75 & \textbf{0.96} & 0.84 & 3 \\\midrule
LAUTx & p1 & 3DFin-VE & 264.0 & 77 & 0 & 2 & \textbf{1.00} & \textbf{0.97} & \textbf{0.99} & 1 \\
 &  & TreeTool & 146.9 & 14 & 1 & 65 & 0.93 & 0.18 & 0.30 & 4 \\
 &  & TreeTool-VE0.7 & 70.5 & 16 & 3 & 63 & 0.84 & 0.20 & 0.33 & 3 \\
 &  & VEstems-det-0.7 & 44.8 & 61 & 16 & 18 & 0.79 & 0.77 & 0.78 & 2 \\\cmidrule(lr){2-11}
 & p10 & 3DFin-VE & 180.4 & 47 & 0 & 0 & \textbf{1.00} & \textbf{1.00} & \textbf{1.00} & 1 \\
 &  & TreeTool & 107.2 & 10 & 0 & 37 & \textbf{1.00} & 0.21 & 0.35 & 4 \\
 &  & TreeTool-VE0.7 & 49.6 & 11 & 3 & 36 & 0.79 & 0.23 & 0.36 & 3 \\
 &  & VEstems-det-0.7 & 35.5 & 44 & 12 & 3 & 0.79 & 0.94 & 0.85 & 2 \\\cmidrule(lr){2-11}
 & p12 & 3DFin-VE & 199.8 & 53 & 2 & 1 & 0.96 & \textbf{0.98} & \textbf{0.97} & 1 \\
 &  & TreeTool & 130.5 & 22 & 7 & 32 & 0.76 & 0.41 & 0.53 & 4 \\
 &  & TreeTool-VE0.7 & 67.6 & 25 & 10 & 29 & 0.71 & 0.46 & 0.56 & 3 \\
 &  & VEstems-det-0.7 & 43.2 & 51 & 1 & 3 & \textbf{0.98} & 0.94 & 0.96 & 2 \\\cmidrule(lr){2-11}
 & p14 & 3DFin-VE & 149.7 & 64 & 2 & 1 & \textbf{0.97} & \textbf{0.98} & \textbf{0.98} & 1 \\
 &  & TreeTool & 74.6 & 27 & 6 & 38 & 0.82 & 0.42 & 0.55 & 3.5 \\
 &  & TreeTool-VE0.7 & 47.9 & 27 & 6 & 38 & 0.82 & 0.42 & 0.55 & 3.5 \\
 &  & VEstems-det-0.7 & 38.0 & 64 & 13 & 1 & 0.83 & \textbf{0.98} & 0.90 & 2 \\\cmidrule(lr){2-11}
 & p2 & 3DFin-VE & 141.5 & 57 & 2 & 1 & \textbf{0.97} & \textbf{0.98} & \textbf{0.97} & 1 \\
 &  & TreeTool & 100.7 & 33 & 4 & 25 & 0.89 & 0.57 & 0.69 & 3 \\
 &  & TreeTool-VE0.7 & 46.4 & 32 & 8 & 26 & 0.80 & 0.55 & 0.65 & 4 \\
 &  & VEstems-det-0.7 & 30.7 & 56 & 8 & 2 & 0.88 & 0.97 & 0.92 & 2 \\\cmidrule(lr){2-11}
 & p4 & 3DFin-VE & 276.9 & 52 & 1 & 1 & \textbf{0.98} & \textbf{0.98} & \textbf{0.98} & 1 \\
 &  & TreeTool & 239.7 & 27 & 2 & 26 & 0.93 & 0.51 & 0.66 & 3 \\
 &  & TreeTool-VE0.7 & 97.5 & 28 & 10 & 25 & 0.74 & 0.53 & 0.62 & 4 \\
 &  & VEstems-det-0.7 & 59.5 & 50 & 24 & 3 & 0.68 & 0.94 & 0.79 & 2 \\
\bottomrule
\end{tabular}
\end{table*}

\subsubsection{UAV-borne Laser Scanning (ULS)}

Airborne Laser Scanning (ALS) differs substantially from ground-based modalities such as TLS and PLS: point densities are lower, and tree stems may be partially or entirely occluded depending on acquisition height and canopy density. Among ALS platforms, UAV-borne Laser Scanning (ULS) produces the densest point clouds, increasing the likelihood of individual stem detection. This makes \textit{FOR-instance} a useful benchmark for assessing how methods designed for TLS data can generalize to the sparser airborne LiDAR modalities. Since \textit{RMIT} features eucalyptus trees mostly shorter than $10\,\mathrm{m}$ (see \cref{tab:datasets}), performance on \textit{FOR-instance} was evaluated using all annotated trees, regardless of height.

\texttt{3DFin-VE} and \texttt{TreeTool} variants failed to detect stems across a range of parameter settings. This is expected, as distances between adjacent stem points exceed $10\,\mathrm{cm}$, comparable to the typical neighbourhood sizes used for verticality (\cref{eq:verticality}) and local curvature (\cref{eq:ncr}) features in these algorithms. The default \texttt{VEstems-det-0.7} configuration (see \cref{tab:vestems_pred_params}) also performed poorly due to the insufficient connected component resolution ($d_{\mathrm{CC}}=\ensuremath{0.05\,\mathrm{m}}$). Using voxels elongated in the $z$-axis direction substantially increased the number of detected trees, as shown in \cref{tab:all_uls_eval}. \textit{CULS}, \textit{TU\_WIEN}, and \textit{RMIT} have point densities of approximately $2600, 1700$, and $500\,\mathrm{pts}\cdot\mathrm{m}^{-2}$, respectively. Recall was lower in the less densely sampled datasets, although differences in forest structure and acquisition conditions may also have contributed.

\begin{table*}[!ht]
\caption{\texttt{VEstems-det-0.7} performance on ULS data with different connected component $z$-axis voxel dimensions.}
\label{tab:all_uls_eval}
\centering
\small
\begin{tabular}{@{}llrrrrrrrr@{}}
\toprule
Dataset & Plot & $d_{\mathrm{CC},z}$ [m]& time [s] & TP & FP & FN & Prec & Rec & F1 \\
\midrule

FOR-instance & CULS & 1.0 & 1.1 & 15 & 0 & 5 & \textbf{1.00} & 0.75 & 0.86  \\
 &  & 4.0 & 0.8 & 20 & 0 & 0 & \textbf{1.00} & \textbf{1.00} & \textbf{1.00}  \\\cmidrule(lr){2-10}
 & RMIT & 1.0 & 0.2 & 1 & 0 & 63 & \textbf{1.00} & 0.02 & 0.03  \\
 &  & 4.0 & 0.2 & 24 & 18 & 40 & 0.57 & \textbf{0.38} & \textbf{0.45}  \\\cmidrule(lr){2-10}
 & TU\_WIEN & 1.0 & 0.7 & 3 & 3 & 32 & 0.50 & 0.09 & 0.15  \\
 &  & 4.0 & 0.7 & 21 & 16 & 14 & \textbf{0.57} & \textbf{0.60} & \textbf{0.58}  \\
\bottomrule
\end{tabular}
\end{table*}

\section{Discussion}
\label{sec:5disc}

\subsection{Voxel Entropy for pre-processing components}

The results obtained by pre-filtering \texttt{TreeTool} \citep{compare-montoya_treetool_2021} in this study, together with the earlier demonstration on the detection algorithm by \citet{compare-zhang_novel_2019} in \citet{voxelentropy_sstd25}, suggest that \ensuremath{H}-based pre-filtering can reduce the computational cost of neighbourhood-feature-based algorithms with little loss in detection performance. As discussed in \cref{sec:apply_prefilter}, this is likely because the neighbourhood search radii used by these methods are considerably smaller than the \ensuremath{H} voxel size ($d_{\ensuremath{H}}=1.0\,\mathrm{m}$). The same benefit cannot necessarily be expected for methods with wider receptive fields. For example, Stem Presence Indicator \citep{lit-feature-kuzelka_spi_2020} identifies stems based on the continuity of high point-count voxels, while 3D convolutional neural networks such as \texttt{TreeLearn} \citep{dataset-treelearn} aggregate spatial information over increasingly larger receptive fields in deeper encoder layers. Removing high-\ensuremath{H} regions could therefore also remove spatial context used by these methods, making the effect of pre-filtering on their detection performance potentially detrimental, particularly when applied to a pre-trained network.

\subsection{VEstems-det: strengths and limitations}

Voxel Entropy (\ensuremath{H}), instead of being a geometric feature like local curvature (\cref{eq:ncr}; \citealp{compare-common_pauly_ncroriginal_2002}) or verticality (\cref{eq:verticality}; \citealp{verticality}), is a \textit{statistical} feature, based on discretized point position probability distributions rather than point positions themselves. The coarse spatial scale used in this study ($d_{\ensuremath{H}}=1.0\,\mathrm{m}$) may help explain the method's performance on datasets with different point densities and noise levels. However, the comparisons do not isolate the effects of these factors, and controlled sensitivity experiments would be needed to quantify robustness. Performance also depends on forest structure. Exposed upright branches can resemble stems and generate false detections, while branches or understorey vegetation surrounding a stem can increase its Voxel Entropy and cause it to be removed during filtering. Results in \cref{sec:res_pls_uls} further suggest that \texttt{VEstems-det} generalizes across terrestrial, mobile (personal), and even low-altitude ($<100\,\mathrm{m}$) airborne laser scanning, if the stems are sampled with sufficient density. 

Despite showing potential for application across diverse LiDAR modalities, point densities, and noise conditions, \texttt{VEstems-det} is best suited to a more limited range of forest structures. The method is expected to perform best in stands where stems are well exposed for a stretch of at least $\theta_{\Delta z,0}=1.5\,\mathrm{m}$ each, while dense foliage obscures most branches. Sparse foliage can leave upright branches and other non-stem structures exposed, producing false positives, whereas stems obscured by their own branches or surrounding vegetation are more likely to be incorrectly rejected. Examples of favourable conditions include \textit{ForestSemantic} Plots 1 and 3 \citep{dataset-liang_forestsemantic_2025} and all plots in \textit{Wan21} \citep{dataset-wan_novel_2021}. Particularly unfavourable conditions are represented by \textit{ofental\_val} from \textit{Cherlet26} \citep{dataset-cherlet}, where low-reaching crowns and branches extending down to the stem bases leave few exposed stem sections (see \cref{fig:unfavorable}). While false positives from crown edges and upright branch clusters can potentially be removed through stricter post-filtering by the end user, high-\ensuremath{H} stem sections are difficult to retain without increasing the \ensuremath{H} threshold. Doing so can introduce further errors, such as merging neighbouring stems when the clearance between their crowns is insufficient.

\subsection{Future work}

A classifier-free method for constructing a coarse DTM (see \cref{sec:method_dtm}) was proposed to adapt the cluster bottom elevation filter in \texttt{VEstems-det} to raw point clouds. Detection performance remained similar for raw and normalized point clouds from \textit{ForestSemantic} \citep{dataset-liang_forestsemantic_2025} and \textit{Wan21} \citep{dataset-wan_novel_2021} plots \textit{Cst} and \textit{WB} (see \cref{tab:raw_all_tls_eval}). The accuracy of the derived terrain model remains to be evaluated. Future work will investigate both the accuracy of the resulting DTM and the use of high-\ensuremath{H} voxels identified during its construction as pre-filtered inputs for established ground classification algorithms, such as the Cloth Simulation Filter \citep{csf} and Simple Morphological Filter \citep{pingel_smrf_2013}.

The stem point clusters generated by \texttt{VEstems-det} are currently discarded after stem locations have been extracted, despite containing potentially useful structural information. In \textit{ForestSemantic} Plots 1 and 3 \citep{dataset-liang_forestsemantic_2025}, these clusters are relatively complete, extending from the bottom of the stem to the start of the crown. The computational efficiency of \texttt{VEstems-det} also leaves room for additional post-processing, such as reclaiming points excluded during filtering, without necessarily exceeding the runtime of competing algorithms. Future work could build on these intermediate clusters to develop \texttt{VEstems-det} into a full-fledged individual stem segmentation method, enabling applications in precision forestry such as tree-level DBH and wood volume estimation and species classification.

\section{Conclusions}
\label{sec:6conclusions}

This study investigated applications of Voxel Entropy (\ensuremath{H}) in individual tree stem detection. \ensuremath{H}-based pre-processing steps were proposed for \texttt{3DFin} \citep{compare-laino_3dfin_2024} and \texttt{TreeTool} \citep{compare-montoya_treetool_2021}, improving performance over the respective baselines on the benchmark datasets. In addition, a stand-alone individual stem detection algorithm, \texttt{VEstems-det}, was proposed, using \ensuremath{H} as its sole feature for filtering points before clustering. Its performance was compared with that of the baseline and \ensuremath{H}-enhanced algorithms.

\ensuremath{H}-based automatic suggestions for \texttt{3DFin}'s $z$-axis crop regions enable consistent and satisfactory detection performance across a variety of understorey vegetation conditions without requiring GUI interaction. The automatically selected height bands achieved the best mean F1-score rank of $3.32$ (standard deviation $1.30$), outperforming fixed height bands.

Across the 11 TLS plots, pre-filtering with a Voxel Entropy threshold of 0.7 reduced \texttt{TreeTool}'s runtime by $60\,\%$ on average, calculated as the mean of the per-plot percentage reductions. The mean F1-score increased by approximately 0.03, although the effect varied among plots. In \textit{ForestSemantic} \textit{Plot\_5}, for example, the F1-score decreased from 0.75 to 0.66. These results suggest that entropy-based pre-filtering can substantially reduce computational cost while maintaining broadly comparable detection performance across the evaluated TLS plots.

\texttt{VEstems-det} was on average $5.6$ times faster than \texttt{3DFin-VE}, $4.5$ times faster than \texttt{TreeTool}, and $1.8$ times faster than \texttt{TreeTool-VE0.7} across TLS and PLS plots. The practical time savings could be even greater when starting from raw point clouds, as the raw mode of \texttt{VEstems-det} increased computation time by only $35\,\%$ compared with normalized inputs. This excludes the time required for normalization, which can be substantial depending on the ground classification and normalization algorithms used.

In favourable conditions with well-exposed bare stems, \texttt{VEstems-det-0.7} achieved F1-scores of $0.95$--$0.98$ on TLS datasets \textit{ForestSemantic} \citep{dataset-liang_forestsemantic_2025} and \textit{Wan21} \citep{dataset-wan_novel_2021}, within $0.05$ of the strongest baseline, \texttt{3DFin-VE}. A mean F1-score of $0.87$ across the noisy PLS plots in \textit{LAUTx} \citep{dataset-tockner_lautx_2022} suggests generalization beyond TLS, particularly compared with \texttt{TreeTool}, whose mean F1-score dropped to $0.51$. Preliminary tests on selected ULS plots from \textit{FOR-instance} \citep{dataset-puliti_for-instance_2023} also indicate potential where point density is sufficient and taller voxels are used for connected component segmentation. Although a range of alternative parameter settings was tested, neither \texttt{TreeTool} nor \texttt{3DFin} could identify clusters in the ULS data.

The main limitations of the proposed individual stem detection algorithm concern stands with exposed branches or poorly exposed stems. In leaf-off \textit{TreeLearn} \citep{dataset-treelearn}, upright branches were mistaken for stems, reducing precision to $0.75$ compared with $0.98$ for \texttt{3DFin-VE}; additional post-processing is therefore needed under such conditions. In stands where low branches leave little of the stem exposed, a different detector is preferable, as illustrated by \textit{ofental\_val} from \textit{Cherlet26} \citep{dataset-cherlet}, where recall was $0.58$ compared with $0.99$ for \texttt{3DFin-VE}.
\section*{Data Availability Statement}
The code for this study will be made available at \url{https://github.com/kasparas-k/VEstems}.

\noindent All the data used in this study are publicly available at the following links:

\begin{itemize}
    \item \textit{Cherlet26}: \url{https://doi.org/10.5281/zenodo.16875688}
    \item \textit{ForestSemantic}: \url{https://doi.org/10.5281/zenodo.15193973}
    \item \textit{FOR-instance}: \url{https://doi.org/10.5281/zenodo.8287792}
    \item \textit{LAUTx}: \url{https://doi.org/10.5281/zenodo.16910335}
    \item \textit{LeWoS}: \url{https://doi.org/10.5061/dryad.np5hqbzp6}
    \item \textit{TreeLearn}: \url{https://doi.org/10.25625/VPMPID}
    \item \textit{Wan21} (modified for this study): 
    \url{https://doi.org/10.5281/zenodo.17565003}
\end{itemize}

\noindent The code for the baseline open-source approaches is available in their respective repositories:
\begin{itemize}
    \item \texttt{3DFin}: \url{https://github.com/3DFin/3DFin}
    \item \texttt{TreeTool}: \url{https://github.com/porteratzo/TreeTool}
\end{itemize}

\section*{Declaration of generative AI and AI-assisted technologies in the manuscript preparation process}

During the preparation of this work, the authors used ChatGPT to polish the language. After using this service, the authors reviewed and edited the content as needed and take full responsibility for the content of the published article.

\section*{Conflicts of Interest}

The authors declare no conflict of interest.

\section*{Acknowledgements}
The authors are thankful for the high-performance computing resources provided by the Information Technology Research Center of Vilnius University.

This research was funded under the Programme ``University Excellence Initiatives'' of the Ministry of Education, Science and Sports of the Republic of Lithuania (Measure No. 12-001-01-01-01 ``Improving the Research and Study Environment'').

\bibliography{sources.bib}

\clearpage
\appendix
\counterwithin{table}{section}
\counterwithin{figure}{section}
\onecolumn

\section{Plot-wise visualizations}

\begin{figure}[!ht]
    \centering
    \includegraphics[width=0.85\linewidth]{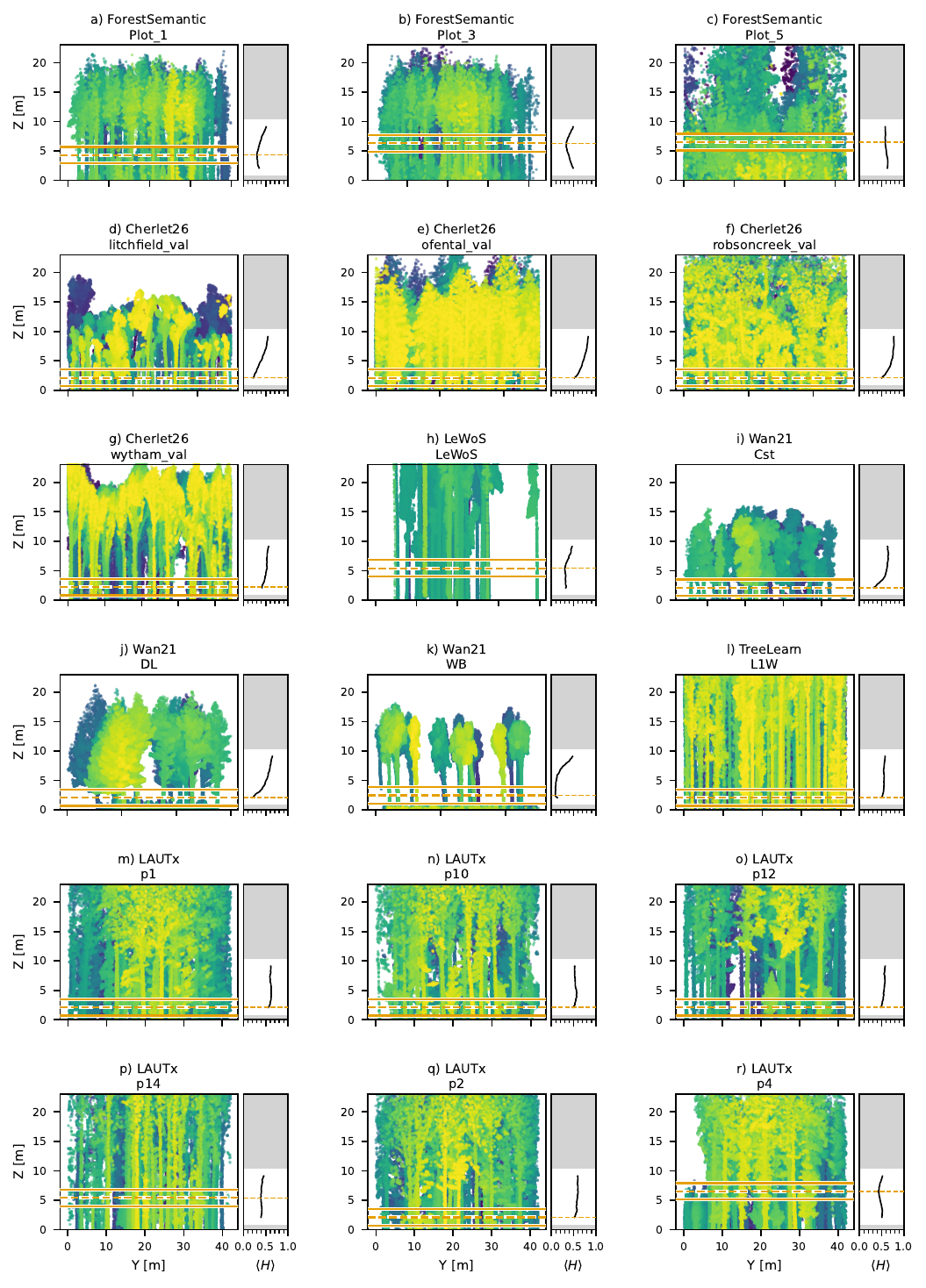}
    \caption{Automatically selected height bands for all TLS and PLS plots. Symbols and colours are defined in \cref{fig:auto_hband}.}
    \label{fig:all_hbands}
\end{figure}

\section{Full detection evaluation results}

\subsection{Excluded tree height \textless 10 m}
\label{appendix:all_pred_10m}

{\small
\begin{longtable}{@{}lllrrrrrrrr@{}}
\caption{3DFin height band-based evaluation for every individual plot with minimum tree height $10\,\mathrm{m}$.}
\label{tab:3dfin_pred_all} \\

\toprule
Dataset & Plot & Height band [m]$^{\mathrm{a}}$ & time [s]$^{\mathrm{b}}$ & TP & FP & FN & Prec & Rec & F1 & F1-rank \\
\midrule
\endfirsthead

\caption*{Table \thetable\ continued} \\
\toprule
Dataset & Plot & Height band$^{\mathrm{a}}$ & time [s]$^{\mathrm{b}}$ & TP & FP & FN & Prec & Rec & F1 & F1-rank \\
\midrule
\endhead

\midrule
\multicolumn{11}{l}{\footnotesize $^{\mathrm{a}}$ The prefix A denotes the automatically suggested height band for the respective plot.} \\
\multicolumn{11}{l}{\footnotesize $^{\mathrm{b}}$ --- means the run did not complete successfully.} \\
\bottomrule
\endfoot

\midrule
\multicolumn{11}{l}{\footnotesize $^{\mathrm{a}}$ The prefix A denotes the automatically suggested height band for the respective plot.} \\
\multicolumn{11}{l}{\footnotesize $^{\mathrm{b}}$ --- means the run did not complete successfully.} \\
\bottomrule
\endlastfoot

ForestSemantic & Plot\_1 & A[2.9, 5.7] & 139.7 &44 & 1 & 2 &0.98 & 0.96 & 0.97 & 5.0 \\
 &  & [0.7, 3.5] & 149.6 &44 & 5 & 2 &0.90 & 0.96 & 0.93 & 9.0 \\
 &  & [1.7, 4.5] & 142.6 &45 & 2 & 1 &0.96 & 0.98 & 0.97 & 1.0 \\
 &  & [2.7, 5.5] & 126.6 &44 & 1 & 2 &0.98 & 0.96 & 0.97 & 5.0 \\
 &  & [3.7, 6.5] & 128.3 &44 & 1 & 2 &0.98 & 0.96 & 0.97 & 5.0 \\
 &  & [4.7, 7.5] & 122.9 &44 & 1 & 2 &0.98 & 0.96 & 0.97 & 5.0 \\
 &  & [5.7, 8.5] & 128.9 &44 & 1 & 2 &0.98 & 0.96 & 0.97 & 5.0 \\
 &  & [6.7, 9.5] & 122.8 &44 & 1 & 2 &0.98 & 0.96 & 0.97 & 5.0 \\
 &  & [7.7, 10.5] & 120.5 &44 & 1 & 2 &0.98 & 0.96 & 0.97 & 5.0 \\
 & Plot\_3 & A[4.9, 7.7] & 219.3 &86 & 0 & 5 &1.00 & 0.95 & 0.97 & 3.5 \\
 &  & [0.7, 3.5] & 201.2 &56 & 0 & 35 &1.00 & 0.62 & 0.76 & 9.0 \\
 &  & [1.7, 4.5] & 218.0 &67 & 0 & 24 &1.00 & 0.74 & 0.85 & 8.0 \\
 &  & [2.7, 5.5] & 211.2 &75 & 0 & 16 &1.00 & 0.82 & 0.90 & 7.0 \\
 &  & [3.7, 6.5] & 218.3 &83 & 0 & 8 &1.00 & 0.91 & 0.95 & 6.0 \\
 &  & [4.7, 7.5] & 221.9 &86 & 0 & 5 &1.00 & 0.95 & 0.97 & 3.5 \\
 &  & [5.7, 8.5] & 202.1 &87 & 0 & 4 &1.00 & 0.96 & 0.98 & 2.0 \\
 &  & [6.7, 9.5] & 214.8 &86 & 1 & 5 &0.99 & 0.95 & 0.97 & 5.0 \\
 &  & [7.7, 10.5] & 229.0 &88 & 1 & 3 &0.99 & 0.97 & 0.98 & 1.0 \\
 & Plot\_5 & A[5.1, 7.9] & --- &0 & 0 & 41 &0.00 & 0.00 & 0.00 & 5.5 \\
 &  & [0.7, 3.5] & --- &0 & 0 & 41 &0.00 & 0.00 & 0.00 & 5.5 \\
 &  & [1.7, 4.5] & --- &0 & 0 & 41 &0.00 & 0.00 & 0.00 & 5.5 \\
 &  & [2.7, 5.5] & --- &0 & 0 & 41 &0.00 & 0.00 & 0.00 & 5.5 \\
 &  & [3.7, 6.5] & --- &0 & 0 & 41 &0.00 & 0.00 & 0.00 & 5.5 \\
 &  & [4.7, 7.5] & --- &0 & 0 & 41 &0.00 & 0.00 & 0.00 & 5.5 \\
 &  & [5.7, 8.5] & --- &0 & 0 & 41 &0.00 & 0.00 & 0.00 & 5.5 \\
 &  & [6.7, 9.5] & --- &0 & 0 & 41 &0.00 & 0.00 & 0.00 & 5.5 \\
 &  & [7.7, 10.5] & 105.9 &15 & 2 & 26 &0.88 & 0.37 & 0.52 & 1.0 \\\midrule
Cherlet26 & litchfield\_val & A[0.7, 3.5] & 89.3 &42 & 1 & 0 &0.98 & 1.00 & 0.99 & 2.5 \\
 &  & [0.7, 3.5] & 80.6 &42 & 1 & 0 &0.98 & 1.00 & 0.99 & 2.5 \\
 &  & [1.7, 4.5] & 81.4 &42 & 0 & 0 &1.00 & 1.00 & 1.00 & 1.0 \\
 &  & [2.7, 5.5] & 72.7 &40 & 2 & 2 &0.95 & 0.95 & 0.95 & 4.0 \\
 &  & [3.7, 6.5] & 64.8 &39 & 3 & 3 &0.93 & 0.93 & 0.93 & 5.0 \\
 &  & [4.7, 7.5] & 67.5 &36 & 8 & 6 &0.82 & 0.86 & 0.84 & 6.0 \\
 &  & [5.7, 8.5] & 52.8 &28 & 13 & 14 &0.68 & 0.67 & 0.67 & 7.0 \\
 &  & [6.7, 9.5] & 48.9 &17 & 8 & 25 &0.68 & 0.40 & 0.51 & 8.0 \\
 &  & [7.7, 10.5] & 48.2 &8 & 13 & 34 &0.38 & 0.19 & 0.25 & 9.0 \\
 & ofental\_val & A[0.7, 3.5] & 231.0 &68 & 1 & 1 &0.99 & 0.99 & 0.99 & 2.5 \\
 &  & [0.7, 3.5] & 237.3 &68 & 1 & 1 &0.99 & 0.99 & 0.99 & 2.5 \\
 &  & [1.7, 4.5] & 281.0 &67 & 3 & 2 &0.96 & 0.97 & 0.96 & 7.0 \\
 &  & [2.7, 5.5] & 229.5 &69 & 4 & 0 &0.95 & 1.00 & 0.97 & 5.0 \\
 &  & [3.7, 6.5] & 211.7 &69 & 2 & 0 &0.97 & 1.00 & 0.99 & 1.0 \\
 &  & [4.7, 7.5] & 248.4 &69 & 4 & 0 &0.95 & 1.00 & 0.97 & 5.0 \\
 &  & [5.7, 8.5] & 204.5 &69 & 4 & 0 &0.95 & 1.00 & 0.97 & 5.0 \\
 &  & [6.7, 9.5] & 234.2 &66 & 3 & 3 &0.96 & 0.96 & 0.96 & 8.0 \\
 &  & [7.7, 10.5] & 215.5 &64 & 4 & 5 &0.94 & 0.93 & 0.93 & 9.0 \\
 & robsoncreek\_val & A[0.7, 3.5] & 86.6 &65 & 8 & 5 &0.89 & 0.93 & 0.91 & 3.5 \\
 &  & [0.7, 3.5] & 78.1 &65 & 8 & 5 &0.89 & 0.93 & 0.91 & 3.5 \\
 &  & [1.7, 4.5] & 82.2 &66 & 7 & 4 &0.90 & 0.94 & 0.92 & 1.0 \\
 &  & [2.7, 5.5] & 76.7 &65 & 7 & 5 &0.90 & 0.93 & 0.92 & 2.0 \\
 &  & [3.7, 6.5] & 74.9 &60 & 5 & 10 &0.92 & 0.86 & 0.89 & 6.0 \\
 &  & [4.7, 7.5] & 76.0 &61 & 5 & 9 &0.92 & 0.87 & 0.90 & 5.0 \\
 &  & [5.7, 8.5] & 71.2 &55 & 9 & 15 &0.86 & 0.79 & 0.82 & 7.0 \\
 &  & [6.7, 9.5] & 61.5 &40 & 9 & 30 &0.82 & 0.57 & 0.67 & 8.0 \\
 &  & [7.7, 10.5] & 60.4 &32 & 8 & 38 &0.80 & 0.46 & 0.58 & 9.0 \\
 & wytham\_val & A[0.8, 3.6] & 69.3 &70 & 4 & 22 &0.95 & 0.76 & 0.84 & 3.0 \\
 &  & [0.7, 3.5] & 79.7 &77 & 4 & 15 &0.95 & 0.84 & 0.89 & 2.0 \\
 &  & [1.7, 4.5] & 77.1 &83 & 7 & 9 &0.92 & 0.90 & 0.91 & 1.0 \\
 &  & [2.7, 5.5] & 64.1 &61 & 8 & 31 &0.88 & 0.66 & 0.76 & 4.0 \\
 &  & [3.7, 6.5] & 66.6 &51 & 10 & 41 &0.84 & 0.55 & 0.67 & 5.0 \\
 &  & [4.7, 7.5] & 78.4 &48 & 16 & 44 &0.75 & 0.52 & 0.62 & 6.0 \\
 &  & [5.7, 8.5] & 73.0 &42 & 14 & 50 &0.75 & 0.46 & 0.57 & 7.0 \\
 &  & [6.7, 9.5] & 70.3 &35 & 20 & 57 &0.64 & 0.38 & 0.48 & 8.0 \\
 &  & [7.7, 10.5] & 67.7 &22 & 33 & 70 &0.40 & 0.24 & 0.30 & 9.0 \\\midrule
LeWoS & LeWoS & A[4.0, 6.8] & 537.5 &52 & 12 & 8 &0.81 & 0.87 & 0.84 & 3.0 \\
 &  & [0.7, 3.5] & 482.2 &55 & 15 & 5 &0.79 & 0.92 & 0.85 & 2.0 \\
 &  & [1.7, 4.5] & 514.7 &53 & 14 & 7 &0.79 & 0.88 & 0.83 & 5.0 \\
 &  & [2.7, 5.5] & 506.5 &51 & 11 & 9 &0.82 & 0.85 & 0.84 & 4.0 \\
 &  & [3.7, 6.5] & 530.7 &51 & 13 & 9 &0.80 & 0.85 & 0.82 & 6.0 \\
 &  & [4.7, 7.5] & 506.5 &54 & 10 & 6 &0.84 & 0.90 & 0.87 & 1.0 \\
 &  & [5.7, 8.5] & 484.7 &48 & 18 & 12 &0.73 & 0.80 & 0.76 & 7.0 \\
 &  & [6.7, 9.5] & 509.4 &44 & 18 & 16 &0.71 & 0.73 & 0.72 & 8.0 \\
 &  & [7.7, 10.5] & 497.6 &41 & 17 & 19 &0.71 & 0.68 & 0.69 & 9.0 \\\midrule
Wan21 & Cst & A[0.7, 3.5] & 65.0 &23 & 0 & 0 &1.00 & 1.00 & 1.00 & 1.5 \\
 &  & [0.7, 3.5] & 57.0 &23 & 0 & 0 &1.00 & 1.00 & 1.00 & 1.5 \\
 &  & [1.7, 4.5] & 50.4 &23 & 1 & 0 &0.96 & 1.00 & 0.98 & 3.0 \\
 &  & [2.7, 5.5] & 54.2 &20 & 1 & 3 &0.95 & 0.87 & 0.91 & 4.0 \\
 &  & [3.7, 6.5] & 58.0 &15 & 2 & 8 &0.88 & 0.65 & 0.75 & 5.0 \\
 &  & [4.7, 7.5] & 53.5 &13 & 5 & 10 &0.72 & 0.57 & 0.63 & 6.0 \\
 &  & [5.7, 8.5] & 47.7 &9 & 6 & 14 &0.60 & 0.39 & 0.47 & 7.0 \\
 &  & [6.7, 9.5] & 42.6 &7 & 5 & 16 &0.58 & 0.30 & 0.40 & 8.0 \\
 &  & [7.7, 10.5] & 38.3 &5 & 3 & 18 &0.62 & 0.22 & 0.32 & 9.0 \\
 & DL & A[0.7, 3.5] & 117.3 &15 & 0 & 0 &1.00 & 1.00 & 1.00 & 5.0 \\
 &  & [0.7, 3.5] & 110.7 &15 & 0 & 0 &1.00 & 1.00 & 1.00 & 5.0 \\
 &  & [1.7, 4.5] & 110.2 &15 & 0 & 0 &1.00 & 1.00 & 1.00 & 5.0 \\
 &  & [2.7, 5.5] & 117.1 &15 & 0 & 0 &1.00 & 1.00 & 1.00 & 5.0 \\
 &  & [3.7, 6.5] & 106.4 &15 & 0 & 0 &1.00 & 1.00 & 1.00 & 5.0 \\
 &  & [4.7, 7.5] & 115.0 &15 & 0 & 0 &1.00 & 1.00 & 1.00 & 5.0 \\
 &  & [5.7, 8.5] & 110.0 &15 & 0 & 0 &1.00 & 1.00 & 1.00 & 5.0 \\
 &  & [6.7, 9.5] & 109.0 &15 & 0 & 0 &1.00 & 1.00 & 1.00 & 5.0 \\
 &  & [7.7, 10.5] & 119.1 &15 & 0 & 0 &1.00 & 1.00 & 1.00 & 5.0 \\
 & WB & A[1.1, 3.9] & 75.4 &20 & 0 & 0 &1.00 & 1.00 & 1.00 & 1.5 \\
 &  & [0.7, 3.5] & 66.3 &19 & 0 & 1 &1.00 & 0.95 & 0.97 & 3.0 \\
 &  & [1.7, 4.5] & 67.9 &20 & 0 & 0 &1.00 & 1.00 & 1.00 & 1.5 \\
 &  & [2.7, 5.5] & 70.1 &19 & 1 & 1 &0.95 & 0.95 & 0.95 & 4.0 \\
 &  & [3.7, 6.5] & 60.8 &19 & 3 & 1 &0.86 & 0.95 & 0.90 & 6.0 \\
 &  & [4.7, 7.5] & 57.1 &18 & 3 & 2 &0.86 & 0.90 & 0.88 & 7.5 \\
 &  & [5.7, 8.5] & 62.9 &18 & 1 & 2 &0.95 & 0.90 & 0.92 & 5.0 \\
 &  & [6.7, 9.5] & 66.5 &18 & 3 & 2 &0.86 & 0.90 & 0.88 & 7.5 \\
 &  & [7.7, 10.5] & 76.8 &14 & 8 & 6 &0.64 & 0.70 & 0.67 & 9.0 \\
\bottomrule
\end{longtable}
}

{\small
\begin{longtable}{@{}llrrrrrrrrrr@{}}
\caption{TreeTool evaluation for baseline and Voxel Entropy-filtered plots with minimum tree height $10\,\mathrm{m}$.}
\label{tab:treetool_pred_all} \\

\toprule
Dataset & Plot & $\theta_{\ensuremath{H}}^{\mathrm{a}}$ & n$_{\mathrm{points}}$ [M] & time [s] & TP & FP & FN & Prec & Rec & F1 & F1-rank \\
\midrule
\endfirsthead

\caption*{Table \thetable\ continued} \\
\toprule
Dataset & Plot & $\theta_{\ensuremath{H}}^{\mathrm{a}}$ & n$_{\mathrm{points}}$ [M] & time [s] & TP & FP & FN & Prec & Rec & F1 & F1-rank \\
\midrule
\endhead

\midrule
\multicolumn{12}{l}{\footnotesize $^{\mathrm{a}}$ Voxel Entropy threshold for pre-filtering.}\\
\bottomrule
\endfoot

\midrule
\multicolumn{12}{l}{\footnotesize $^{\mathrm{a}}$ Voxel Entropy threshold for pre-filtering.} \\
\bottomrule
\endlastfoot

ForestSemantic & Plot\_1 & -- & 45.8 & 74.7 & 45 & 10 & 1 &0.82 & 0.98 & 0.89 & 3.0 \\
 &  & 0.5 & 14.7 & 28.8 & 38 & 20 & 8 &0.66 & 0.83 & 0.73 & 6.0 \\
 &  & 0.6 & 18.2 & 33.7 & 40 & 20 & 6 &0.67 & 0.87 & 0.75 & 5.0 \\
 &  & 0.7 & 22.7 & 42.2 & 44 & 9 & 2 &0.83 & 0.96 & 0.89 & 4.0 \\
 &  & 0.8 & 28.7 & 51.4 & 45 & 8 & 1 &0.85 & 0.98 & 0.91 & 1.5 \\
 &  & 0.9 & 37.4 & 69.6 & 45 & 8 & 1 &0.85 & 0.98 & 0.91 & 1.5 \\
 & Plot\_3 & -- & 77.1 & 109.5 & 88 & 5 & 3 &0.95 & 0.97 & 0.96 & 3.0 \\
 &  & 0.5 & 19.1 & 37.9 & 79 & 3 & 12 &0.96 & 0.87 & 0.91 & 6.0 \\
 &  & 0.6 & 25.9 & 45.3 & 83 & 4 & 8 &0.95 & 0.91 & 0.93 & 5.0 \\
 &  & 0.7 & 34.3 & 56.2 & 86 & 5 & 5 &0.95 & 0.95 & 0.95 & 4.0 \\
 &  & 0.8 & 44.8 & 72.3 & 89 & 6 & 2 &0.94 & 0.98 & 0.96 & 2.0 \\
 &  & 0.9 & 61.4 & 99.1 & 89 & 5 & 2 &0.95 & 0.98 & 0.96 & 1.0 \\
 & Plot\_5 & -- & 75.2 & 77.5 & 36 & 19 & 5 &0.65 & 0.88 & 0.75 & 2.0 \\
 &  & 0.5 & 12.9 & 27.7 & 28 & 10 & 13 &0.74 & 0.68 & 0.71 & 4.0 \\
 &  & 0.6 & 20.2 & 36.0 & 33 & 13 & 8 &0.72 & 0.80 & 0.76 & 1.0 \\
 &  & 0.7 & 31.6 & 47.3 & 32 & 24 & 9 &0.57 & 0.78 & 0.66 & 6.0 \\
 &  & 0.8 & 44.4 & 61.6 & 36 & 24 & 5 &0.60 & 0.88 & 0.71 & 3.0 \\
 &  & 0.9 & 62.9 & 83.4 & 35 & 24 & 6 &0.59 & 0.85 & 0.70 & 5.0 \\\midrule
Cherlet26 & litchfield\_val & -- & 18.9 & 77.6 & 30 & 19 & 12 &0.61 & 0.71 & 0.66 & 3.5 \\
 &  & 0.5 & 3.9 & 21.6 & 30 & 19 & 12 &0.61 & 0.71 & 0.66 & 3.5 \\
 &  & 0.6 & 5.4 & 27.1 & 30 & 17 & 12 &0.64 & 0.71 & 0.67 & 2.0 \\
 &  & 0.7 & 7.7 & 34.0 & 32 & 14 & 10 &0.70 & 0.76 & 0.73 & 1.0 \\
 &  & 0.8 & 10.9 & 46.8 & 30 & 21 & 12 &0.59 & 0.71 & 0.65 & 5.5 \\
 &  & 0.9 & 15.3 & 64.1 & 30 & 21 & 12 &0.59 & 0.71 & 0.65 & 5.5 \\
 & ofental\_val & -- & 61.5 & 261.6 & 61 & 20 & 8 &0.75 & 0.88 & 0.81 & 4.0 \\
 &  & 0.5 & 4.4 & 32.8 & 42 & 6 & 27 &0.88 & 0.61 & 0.72 & 6.0 \\
 &  & 0.6 & 6.8 & 38.1 & 53 & 10 & 16 &0.84 & 0.77 & 0.80 & 5.0 \\
 &  & 0.7 & 10.8 & 52.7 & 63 & 7 & 6 &0.90 & 0.91 & 0.91 & 1.0 \\
 &  & 0.8 & 18.6 & 83.0 & 61 & 18 & 8 &0.77 & 0.88 & 0.82 & 2.0 \\
 &  & 0.9 & 34.0 & 145.5 & 62 & 21 & 7 &0.75 & 0.90 & 0.82 & 3.0 \\
 & robsoncreek\_val & -- & 21.6 & 76.1 & 40 & 23 & 30 &0.63 & 0.57 & 0.60 & 3.0 \\
 &  & 0.5 & 3.0 & 18.2 & 32 & 11 & 38 &0.74 & 0.46 & 0.57 & 6.0 \\
 &  & 0.6 & 4.4 & 20.3 & 37 & 15 & 33 &0.71 & 0.53 & 0.61 & 1.5 \\
 &  & 0.7 & 6.6 & 27.9 & 37 & 15 & 33 &0.71 & 0.53 & 0.61 & 1.5 \\
 &  & 0.8 & 10.2 & 39.8 & 37 & 17 & 33 &0.69 & 0.53 & 0.60 & 4.0 \\
 &  & 0.9 & 15.4 & 57.5 & 37 & 18 & 33 &0.67 & 0.53 & 0.59 & 5.0 \\
 & wytham\_val & -- & 24.8 & 111.6 & 61 & 26 & 31 &0.70 & 0.66 & 0.68 & 4.5 \\
 &  & 0.5 & 3.7 & 23.3 & 53 & 21 & 39 &0.72 & 0.58 & 0.64 & 6.0 \\
 &  & 0.6 & 5.8 & 32.9 & 58 & 15 & 34 &0.79 & 0.63 & 0.70 & 1.0 \\
 &  & 0.7 & 9.2 & 46.0 & 61 & 26 & 31 &0.70 & 0.66 & 0.68 & 4.5 \\
 &  & 0.8 & 13.7 & 66.4 & 63 & 26 & 29 &0.71 & 0.68 & 0.70 & 3.0 \\
 &  & 0.9 & 19.9 & 93.1 & 64 & 27 & 28 &0.70 & 0.70 & 0.70 & 2.0 \\\midrule
LeWoS & LeWoS & -- & 183.9 & 470.3 & 51 & 75 & 9 &0.40 & 0.85 & 0.55 & 4.0 \\
 &  & 0.5 & 30.0 & 93.3 & 12 & 86 & 48 &0.12 & 0.20 & 0.15 & 6.0 \\
 &  & 0.6 & 43.7 & 126.8 & 14 & 88 & 46 &0.14 & 0.23 & 0.17 & 5.0 \\
 &  & 0.7 & 59.5 & 167.7 & 51 & 61 & 9 &0.46 & 0.85 & 0.59 & 1.0 \\
 &  & 0.8 & 82.0 & 223.1 & 51 & 68 & 9 &0.43 & 0.85 & 0.57 & 3.0 \\
 &  & 0.9 & 118.3 & 326.5 & 52 & 67 & 8 &0.44 & 0.87 & 0.58 & 2.0 \\\midrule
Wan21 & Cst & -- & 24.2 & 69.2 & 23 & 7 & 0 &0.77 & 1.00 & 0.87 & 6.0 \\
 &  & 0.5 & 3.2 & 13.1 & 22 & 3 & 1 &0.88 & 0.96 & 0.92 & 3.0 \\
 &  & 0.6 & 5.0 & 17.3 & 23 & 1 & 0 &0.96 & 1.00 & 0.98 & 1.5 \\
 &  & 0.7 & 7.2 & 21.5 & 23 & 1 & 0 &0.96 & 1.00 & 0.98 & 1.5 \\
 &  & 0.8 & 11.1 & 31.1 & 23 & 5 & 0 &0.82 & 1.00 & 0.90 & 4.0 \\
 &  & 0.9 & 17.2 & 52.1 & 23 & 6 & 0 &0.79 & 1.00 & 0.88 & 5.0 \\
 & DL & -- & 56.9 & 101.0 & 15 & 11 & 0 &0.58 & 1.00 & 0.73 & 6.0 \\
 &  & 0.5 & 10.6 & 20.9 & 14 & 4 & 1 &0.78 & 0.93 & 0.85 & 2.0 \\
 &  & 0.6 & 14.8 & 25.5 & 15 & 3 & 0 &0.83 & 1.00 & 0.91 & 1.0 \\
 &  & 0.7 & 21.1 & 33.2 & 15 & 7 & 0 &0.68 & 1.00 & 0.81 & 3.0 \\
 &  & 0.8 & 28.6 & 46.1 & 15 & 8 & 0 &0.65 & 1.00 & 0.79 & 4.0 \\
 &  & 0.9 & 41.1 & 73.4 & 15 & 10 & 0 &0.60 & 1.00 & 0.75 & 5.0 \\
 & WB & -- & 29.7 & 81.5 & 20 & 6 & 0 &0.77 & 1.00 & 0.87 & 4.0 \\
 &  & 0.5 & 6.2 & 14.8 & 20 & 4 & 0 &0.83 & 1.00 & 0.91 & 1.5 \\
 &  & 0.6 & 8.3 & 19.9 & 20 & 5 & 0 &0.80 & 1.00 & 0.89 & 3.0 \\
 &  & 0.7 & 11.0 & 26.1 & 20 & 4 & 0 &0.83 & 1.00 & 0.91 & 1.5 \\
 &  & 0.8 & 15.6 & 36.6 & 19 & 11 & 1 &0.63 & 0.95 & 0.76 & 6.0 \\
 &  & 0.9 & 22.0 & 59.8 & 19 & 9 & 1 &0.68 & 0.95 & 0.79 & 5.0 \\
\bottomrule
\end{longtable}
}

{\small
\begin{longtable}{@{}llrrrrrrrrr@{}}
\caption{VEstems-det evaluation for different Voxel Entropy thresholds with minimum tree height $10\,\mathrm{m}$.}
\label{tab:vestems_pred_all} \\

\toprule
Dataset & Plot & $\theta_{\ensuremath{H}}^{\mathrm{a}}$ & time [s] & TP & FP & FN & Prec & Rec & F1 & F1-rank \\
\midrule
\endfirsthead

\caption*{Table \thetable\ continued} \\
\toprule
Dataset & Plot & $\theta_{\ensuremath{H}}^{\mathrm{a}}$ & time [s] & TP & FP & FN & Prec & Rec & F1 & F1-rank \\
\midrule
\endhead

\midrule
\multicolumn{11}{l}{\footnotesize $^{\mathrm{a}}$ Voxel Entropy threshold for pre-filtering.} \\
\bottomrule
\endfoot

\midrule
\multicolumn{11}{l}{\footnotesize $^{\mathrm{a}}$ Voxel Entropy threshold for pre-filtering.} \\
\bottomrule
\endlastfoot

ForestSemantic & Plot\_1 & 0.3 & 14.3 & 29 & 0 & 17 &1.00 & 0.63 & 0.77 & 6.0 \\
 &  & 0.4 & 16.8 & 37 & 0 & 9 &1.00 & 0.80 & 0.89 & 5.0 \\
 &  & 0.5 & 18.5 & 41 & 0 & 5 &1.00 & 0.89 & 0.94 & 3.0 \\
 &  & 0.6 & 21.6 & 43 & 0 & 3 &1.00 & 0.93 & 0.97 & 2.0 \\
 &  & 0.7 & 24.8 & 44 & 1 & 2 &0.98 & 0.96 & 0.97 & 1.0 \\
 &  & 0.8 & 29.4 & 45 & 5 & 1 &0.90 & 0.98 & 0.94 & 4.0 \\
 & Plot\_3 & 0.3 & 21.2 & 50 & 0 & 41 &1.00 & 0.55 & 0.71 & 6.0 \\
 &  & 0.4 & 23.9 & 62 & 0 & 29 &1.00 & 0.68 & 0.81 & 5.0 \\
 &  & 0.5 & 26.4 & 68 & 0 & 23 &1.00 & 0.75 & 0.86 & 4.0 \\
 &  & 0.6 & 30.7 & 76 & 0 & 15 &1.00 & 0.84 & 0.91 & 3.0 \\
 &  & 0.7 & 37.2 & 89 & 1 & 2 &0.99 & 0.98 & 0.98 & 2.0 \\
 &  & 0.8 & 44.1 & 90 & 2 & 1 &0.98 & 0.99 & 0.98 & 1.0 \\
 & Plot\_5 & 0.3 & 16.9 & 12 & 0 & 29 &1.00 & 0.29 & 0.45 & 6.0 \\
 &  & 0.4 & 19.1 & 16 & 0 & 25 &1.00 & 0.39 & 0.56 & 5.0 \\
 &  & 0.5 & 21.1 & 24 & 2 & 17 &0.92 & 0.59 & 0.72 & 4.0 \\
 &  & 0.6 & 25.5 & 32 & 1 & 9 &0.97 & 0.78 & 0.86 & 1.0 \\
 &  & 0.7 & 31.5 & 34 & 9 & 7 &0.79 & 0.83 & 0.81 & 2.0 \\
 &  & 0.8 & 36.9 & 32 & 7 & 9 &0.82 & 0.78 & 0.80 & 3.0 \\\midrule
Cherlet26 & litchfield\_val & 0.3 & 4.9 & 25 & 0 & 17 &1.00 & 0.60 & 0.75 & 6.0 \\
 &  & 0.4 & 6.0 & 36 & 0 & 6 &1.00 & 0.86 & 0.92 & 5.0 \\
 &  & 0.5 & 7.1 & 38 & 0 & 4 &1.00 & 0.90 & 0.95 & 3.5 \\
 &  & 0.6 & 8.8 & 38 & 0 & 4 &1.00 & 0.90 & 0.95 & 3.5 \\
 &  & 0.7 & 11.8 & 40 & 2 & 2 &0.95 & 0.95 & 0.95 & 1.0 \\
 &  & 0.8 & 15.8 & 39 & 1 & 3 &0.97 & 0.93 & 0.95 & 2.0 \\
 & ofental\_val & 0.3 & 12.7 & 9 & 0 & 60 &1.00 & 0.13 & 0.23 & 6.0 \\
 &  & 0.4 & 13.8 & 21 & 0 & 48 &1.00 & 0.30 & 0.47 & 5.0 \\
 &  & 0.5 & 16.3 & 28 & 1 & 41 &0.97 & 0.41 & 0.57 & 4.0 \\
 &  & 0.6 & 18.6 & 36 & 6 & 33 &0.86 & 0.52 & 0.65 & 2.0 \\
 &  & 0.7 & 23.0 & 40 & 12 & 29 &0.77 & 0.58 & 0.66 & 1.0 \\
 &  & 0.8 & 30.1 & 34 & 14 & 35 &0.71 & 0.49 & 0.58 & 3.0 \\
 & robsoncreek\_val & 0.3 & 4.7 & 23 & 0 & 47 &1.00 & 0.33 & 0.49 & 6.0 \\
 &  & 0.4 & 5.3 & 33 & 5 & 37 &0.87 & 0.47 & 0.61 & 5.0 \\
 &  & 0.5 & 6.4 & 43 & 10 & 27 &0.81 & 0.61 & 0.70 & 4.0 \\
 &  & 0.6 & 8.0 & 52 & 8 & 18 &0.87 & 0.74 & 0.80 & 3.0 \\
 &  & 0.7 & 10.9 & 58 & 15 & 12 &0.79 & 0.83 & 0.81 & 2.0 \\
 &  & 0.8 & 15.6 & 61 & 14 & 9 &0.81 & 0.87 & 0.84 & 1.0 \\
 & wytham\_val & 0.3 & 6.2 & 40 & 14 & 52 &0.74 & 0.43 & 0.55 & 6.0 \\
 &  & 0.4 & 8.1 & 54 & 22 & 38 &0.71 & 0.59 & 0.64 & 2.0 \\
 &  & 0.5 & 10.9 & 66 & 47 & 26 &0.58 & 0.72 & 0.64 & 1.0 \\
 &  & 0.6 & 15.0 & 73 & 63 & 19 &0.54 & 0.79 & 0.64 & 3.0 \\
 &  & 0.7 & 21.9 & 74 & 70 & 18 &0.51 & 0.80 & 0.63 & 4.5 \\
 &  & 0.8 & 31.5 & 74 & 70 & 18 &0.51 & 0.80 & 0.63 & 4.5 \\\midrule
LeWoS & LeWoS & 0.3 & 47.4 & 40 & 31 & 20 &0.56 & 0.67 & 0.61 & 4.0 \\
 &  & 0.4 & 53.9 & 45 & 45 & 15 &0.50 & 0.75 & 0.60 & 5.0 \\
 &  & 0.5 & 61.8 & 47 & 50 & 13 &0.48 & 0.78 & 0.60 & 6.0 \\
 &  & 0.6 & 75.1 & 51 & 51 & 9 &0.50 & 0.85 & 0.63 & 3.0 \\
 &  & 0.7 & 91.0 & 52 & 46 & 8 &0.53 & 0.87 & 0.66 & 2.0 \\
 &  & 0.8 & 117.1 & 54 & 26 & 6 &0.68 & 0.90 & 0.77 & 1.0 \\\midrule
Wan21 & Cst & 0.3 & 5.3 & 9 & 0 & 14 &1.00 & 0.39 & 0.56 & 6.0 \\
 &  & 0.4 & 5.9 & 13 & 0 & 10 &1.00 & 0.57 & 0.72 & 5.0 \\
 &  & 0.5 & 6.8 & 16 & 0 & 7 &1.00 & 0.70 & 0.82 & 4.0 \\
 &  & 0.6 & 8.4 & 20 & 0 & 3 &1.00 & 0.87 & 0.93 & 3.0 \\
 &  & 0.7 & 10.9 & 23 & 1 & 0 &0.96 & 1.00 & 0.98 & 1.0 \\
 &  & 0.8 & 15.3 & 23 & 2 & 0 &0.92 & 1.00 & 0.96 & 2.0 \\
 & DL & 0.3 & 14.2 & 8 & 0 & 7 &1.00 & 0.53 & 0.70 & 6.0 \\
 &  & 0.4 & 14.9 & 10 & 0 & 5 &1.00 & 0.67 & 0.80 & 5.0 \\
 &  & 0.5 & 17.3 & 13 & 0 & 2 &1.00 & 0.87 & 0.93 & 3.0 \\
 &  & 0.6 & 19.3 & 15 & 1 & 0 &0.94 & 1.00 & 0.97 & 1.5 \\
 &  & 0.7 & 23.0 & 15 & 1 & 0 &0.94 & 1.00 & 0.97 & 1.5 \\
 &  & 0.8 & 26.7 & 14 & 4 & 1 &0.78 & 0.93 & 0.85 & 4.0 \\
 & WB & 0.3 & 7.3 & 13 & 1 & 7 &0.93 & 0.65 & 0.76 & 6.0 \\
 &  & 0.4 & 8.1 & 14 & 1 & 6 &0.93 & 0.70 & 0.80 & 5.0 \\
 &  & 0.5 & 9.2 & 16 & 1 & 4 &0.94 & 0.80 & 0.86 & 4.0 \\
 &  & 0.6 & 11.4 & 19 & 1 & 1 &0.95 & 0.95 & 0.95 & 3.0 \\
 &  & 0.7 & 13.4 & 20 & 2 & 0 &0.91 & 1.00 & 0.95 & 1.5 \\
 &  & 0.8 & 18.0 & 20 & 2 & 0 &0.91 & 1.00 & 0.95 & 1.5 \\
\bottomrule
\end{longtable}
}

\subsection{Excluded tree height \textless 2 m}
\label{appendix:all_pred_2m}

{\small
\begin{longtable}{@{}lllrrrrrrrr@{}}
\caption{3DFin height band-based evaluation for every individual plot with minimum tree height $2\,\mathrm{m}$.}
\label{tab:3dfin_pred_all_2m} \\

\toprule
Dataset & Plot & Height band [m]$^{\mathrm{a}}$ & time [s]$^{\mathrm{b}}$ & TP & FP & FN & Prec & Rec & F1 & F1-rank \\
\midrule
\endfirsthead

\caption*{Table \thetable\ continued} \\
\toprule
Dataset & Plot & Height band$^{\mathrm{a}}$ & time [s]$^{\mathrm{b}}$ & TP & FP & FN & Prec & Rec & F1 & F1-rank \\
\midrule
\endhead

\midrule
\multicolumn{11}{l}{\footnotesize $^{\mathrm{a}}$ The prefix A denotes the automatically suggested height band for the respective plot.} \\
\multicolumn{11}{l}{\footnotesize $^{\mathrm{b}}$ --- means the run did not complete successfully.} \\
\bottomrule
\endfoot

\midrule
\multicolumn{11}{l}{\footnotesize $^{\mathrm{a}}$ The prefix A denotes the automatically suggested height band for the respective plot.} \\
\multicolumn{11}{l}{\footnotesize $^{\mathrm{b}}$ --- means the run did not complete successfully.} \\
\bottomrule
\endlastfoot

ForestSemantic & Plot\_1 & A[2.9, 5.7] & 139.7 &46 & 1 & 5 &0.98 & 0.90 & 0.94 & 3.5 \\
 &  & [0.7, 3.5] & 149.6 &47 & 5 & 4 &0.90 & 0.92 & 0.91 & 9.0 \\
 &  & [1.7, 4.5] & 142.6 &48 & 2 & 3 &0.96 & 0.94 & 0.95 & 1.0 \\
 &  & [2.7, 5.5] & 126.6 &46 & 1 & 5 &0.98 & 0.90 & 0.94 & 3.5 \\
 &  & [3.7, 6.5] & 128.3 &47 & 1 & 4 &0.98 & 0.92 & 0.95 & 2.0 \\
 &  & [4.7, 7.5] & 122.9 &45 & 1 & 6 &0.98 & 0.88 & 0.93 & 5.0 \\
 &  & [5.7, 8.5] & 128.9 &44 & 1 & 7 &0.98 & 0.86 & 0.92 & 7.0 \\
 &  & [6.7, 9.5] & 122.8 &44 & 1 & 7 &0.98 & 0.86 & 0.92 & 7.0 \\
 &  & [7.7, 10.5] & 120.5 &44 & 1 & 7 &0.98 & 0.86 & 0.92 & 7.0 \\
 & Plot\_3 & A[4.9, 7.7] & 219.3 &86 & 0 & 51 &1.00 & 0.63 & 0.77 & 5.5 \\
 &  & [0.7, 3.5] & 201.2 &59 & 0 & 78 &1.00 & 0.43 & 0.60 & 9.0 \\
 &  & [1.7, 4.5] & 218.0 &70 & 0 & 67 &1.00 & 0.51 & 0.68 & 8.0 \\
 &  & [2.7, 5.5] & 211.2 &76 & 0 & 61 &1.00 & 0.55 & 0.71 & 7.0 \\
 &  & [3.7, 6.5] & 218.3 &86 & 0 & 51 &1.00 & 0.63 & 0.77 & 5.5 \\
 &  & [4.7, 7.5] & 221.9 &87 & 0 & 50 &1.00 & 0.64 & 0.78 & 2.5 \\
 &  & [5.7, 8.5] & 202.1 &87 & 0 & 50 &1.00 & 0.64 & 0.78 & 2.5 \\
 &  & [6.7, 9.5] & 214.8 &87 & 1 & 50 &0.99 & 0.64 & 0.77 & 4.0 \\
 &  & [7.7, 10.5] & 229.0 &88 & 1 & 49 &0.99 & 0.64 & 0.78 & 1.0 \\
 & Plot\_5 & A[5.1, 7.9] & --- &0 & 0 & 116 &0.00 & 0.00 & 0.00 & 5.5 \\
 &  & [0.7, 3.5] & --- &0 & 0 & 116 &0.00 & 0.00 & 0.00 & 5.5 \\
 &  & [1.7, 4.5] & --- &0 & 0 & 116 &0.00 & 0.00 & 0.00 & 5.5 \\
 &  & [2.7, 5.5] & --- &0 & 0 & 116 &0.00 & 0.00 & 0.00 & 5.5 \\
 &  & [3.7, 6.5] & --- &0 & 0 & 116 &0.00 & 0.00 & 0.00 & 5.5 \\
 &  & [4.7, 7.5] & --- &0 & 0 & 116 &0.00 & 0.00 & 0.00 & 5.5 \\
 &  & [5.7, 8.5] & --- &0 & 0 & 116 &0.00 & 0.00 & 0.00 & 5.5 \\
 &  & [6.7, 9.5] & --- &0 & 0 & 116 &0.00 & 0.00 & 0.00 & 5.5 \\
 &  & [7.7, 10.5] & 105.9 &17 & 1 & 99 &0.94 & 0.15 & 0.25 & 1.0 \\\midrule
Cherlet26 & litchfield\_val & A[0.7, 3.5] & 89.3 &123 & 1 & 2 &0.99 & 0.98 & 0.99 & 1.5 \\
 &  & [0.7, 3.5] & 80.6 &123 & 1 & 2 &0.99 & 0.98 & 0.99 & 1.5 \\
 &  & [1.7, 4.5] & 81.4 &122 & 0 & 3 &1.00 & 0.98 & 0.99 & 3.0 \\
 &  & [2.7, 5.5] & 72.7 &105 & 2 & 20 &0.98 & 0.84 & 0.91 & 4.0 \\
 &  & [3.7, 6.5] & 64.8 &80 & 3 & 45 &0.96 & 0.64 & 0.77 & 5.0 \\
 &  & [4.7, 7.5] & 67.5 &65 & 8 & 60 &0.89 & 0.52 & 0.66 & 6.0 \\
 &  & [5.7, 8.5] & 52.8 &37 & 13 & 88 &0.74 & 0.30 & 0.42 & 7.0 \\
 &  & [6.7, 9.5] & 48.9 &19 & 8 & 106 &0.70 & 0.15 & 0.25 & 8.0 \\
 &  & [7.7, 10.5] & 48.2 &9 & 13 & 116 &0.41 & 0.07 & 0.12 & 9.0 \\
 & ofental\_val & A[0.7, 3.5] & 231.0 &89 & 1 & 3 &0.99 & 0.97 & 0.98 & 1.5 \\
 &  & [0.7, 3.5] & 237.3 &89 & 1 & 3 &0.99 & 0.97 & 0.98 & 1.5 \\
 &  & [1.7, 4.5] & 281.0 &87 & 3 & 5 &0.97 & 0.95 & 0.96 & 4.0 \\
 &  & [2.7, 5.5] & 229.5 &88 & 4 & 4 &0.96 & 0.96 & 0.96 & 3.0 \\
 &  & [3.7, 6.5] & 211.7 &84 & 2 & 8 &0.98 & 0.91 & 0.94 & 5.0 \\
 &  & [4.7, 7.5] & 248.4 &81 & 4 & 11 &0.95 & 0.88 & 0.92 & 6.0 \\
 &  & [5.7, 8.5] & 204.5 &76 & 4 & 16 &0.95 & 0.83 & 0.88 & 7.0 \\
 &  & [6.7, 9.5] & 234.2 &70 & 3 & 22 &0.96 & 0.76 & 0.85 & 8.0 \\
 &  & [7.7, 10.5] & 215.5 &65 & 4 & 27 &0.94 & 0.71 & 0.81 & 9.0 \\
 & robsoncreek\_val & A[0.7, 3.5] & 86.6 &107 & 8 & 44 &0.93 & 0.71 & 0.80 & 1.5 \\
 &  & [0.7, 3.5] & 78.1 &107 & 8 & 44 &0.93 & 0.71 & 0.80 & 1.5 \\
 &  & [1.7, 4.5] & 82.2 &99 & 7 & 52 &0.93 & 0.66 & 0.77 & 3.0 \\
 &  & [2.7, 5.5] & 76.7 &85 & 7 & 66 &0.92 & 0.56 & 0.70 & 4.0 \\
 &  & [3.7, 6.5] & 74.9 &75 & 5 & 76 &0.94 & 0.50 & 0.65 & 5.0 \\
 &  & [4.7, 7.5] & 76.0 &70 & 5 & 81 &0.93 & 0.46 & 0.62 & 6.0 \\
 &  & [5.7, 8.5] & 71.2 &60 & 9 & 91 &0.87 & 0.40 & 0.55 & 7.0 \\
 &  & [6.7, 9.5] & 61.5 &42 & 8 & 109 &0.84 & 0.28 & 0.42 & 8.0 \\
 &  & [7.7, 10.5] & 60.4 &32 & 8 & 119 &0.80 & 0.21 & 0.34 & 9.0 \\
 & wytham\_val & A[0.8, 3.6] & 69.3 &72 & 4 & 53 &0.95 & 0.58 & 0.72 & 3.0 \\
 &  & [0.7, 3.5] & 79.7 &80 & 4 & 45 &0.95 & 0.64 & 0.77 & 2.0 \\
 &  & [1.7, 4.5] & 77.1 &90 & 7 & 35 &0.93 & 0.72 & 0.81 & 1.0 \\
 &  & [2.7, 5.5] & 64.1 &63 & 8 & 62 &0.89 & 0.50 & 0.64 & 4.0 \\
 &  & [3.7, 6.5] & 66.6 &51 & 10 & 74 &0.84 & 0.41 & 0.55 & 5.0 \\
 &  & [4.7, 7.5] & 78.4 &48 & 16 & 77 &0.75 & 0.38 & 0.51 & 6.0 \\
 &  & [5.7, 8.5] & 73.0 &43 & 14 & 82 &0.75 & 0.34 & 0.47 & 7.0 \\
 &  & [6.7, 9.5] & 70.3 &35 & 20 & 90 &0.64 & 0.28 & 0.39 & 8.0 \\
 &  & [7.7, 10.5] & 67.7 &22 & 33 & 103 &0.40 & 0.18 & 0.24 & 9.0 \\\midrule
LeWoS & LeWoS & A[4.0, 6.8] & 537.5 &53 & 12 & 8 &0.82 & 0.87 & 0.84 & 3.0 \\
 &  & [0.7, 3.5] & 482.2 &56 & 15 & 5 &0.79 & 0.92 & 0.85 & 2.0 \\
 &  & [1.7, 4.5] & 514.7 &54 & 14 & 7 &0.79 & 0.89 & 0.84 & 5.0 \\
 &  & [2.7, 5.5] & 506.5 &52 & 11 & 9 &0.83 & 0.85 & 0.84 & 4.0 \\
 &  & [3.7, 6.5] & 530.7 &52 & 13 & 9 &0.80 & 0.85 & 0.83 & 6.0 \\
 &  & [4.7, 7.5] & 506.5 &54 & 10 & 7 &0.84 & 0.89 & 0.86 & 1.0 \\
 &  & [5.7, 8.5] & 484.7 &48 & 18 & 13 &0.73 & 0.79 & 0.76 & 7.0 \\
 &  & [6.7, 9.5] & 509.4 &44 & 18 & 17 &0.71 & 0.72 & 0.72 & 8.0 \\
 &  & [7.7, 10.5] & 497.6 &41 & 17 & 20 &0.71 & 0.67 & 0.69 & 9.0 \\\midrule
Wan21 & Cst & A[0.7, 3.5] & 65.0 &36 & 0 & 2 &1.00 & 0.95 & 0.97 & 1.5 \\
 &  & [0.7, 3.5] & 57.0 &36 & 0 & 2 &1.00 & 0.95 & 0.97 & 1.5 \\
 &  & [1.7, 4.5] & 50.4 &35 & 1 & 3 &0.97 & 0.92 & 0.95 & 3.0 \\
 &  & [2.7, 5.5] & 54.2 &28 & 1 & 10 &0.97 & 0.74 & 0.84 & 4.0 \\
 &  & [3.7, 6.5] & 58.0 &20 & 2 & 18 &0.91 & 0.53 & 0.67 & 5.0 \\
 &  & [4.7, 7.5] & 53.5 &15 & 5 & 23 &0.75 & 0.39 & 0.52 & 6.0 \\
 &  & [5.7, 8.5] & 47.7 &10 & 6 & 28 &0.62 & 0.26 & 0.37 & 7.0 \\
 &  & [6.7, 9.5] & 42.6 &7 & 5 & 31 &0.58 & 0.18 & 0.28 & 8.0 \\
 &  & [7.7, 10.5] & 38.3 &6 & 3 & 32 &0.67 & 0.16 & 0.26 & 9.0 \\
 & DL & A[0.7, 3.5] & 117.3 &15 & 0 & 0 &1.00 & 1.00 & 1.00 & 5.0 \\
 &  & [0.7, 3.5] & 110.7 &15 & 0 & 0 &1.00 & 1.00 & 1.00 & 5.0 \\
 &  & [1.7, 4.5] & 110.2 &15 & 0 & 0 &1.00 & 1.00 & 1.00 & 5.0 \\
 &  & [2.7, 5.5] & 117.1 &15 & 0 & 0 &1.00 & 1.00 & 1.00 & 5.0 \\
 &  & [3.7, 6.5] & 106.4 &15 & 0 & 0 &1.00 & 1.00 & 1.00 & 5.0 \\
 &  & [4.7, 7.5] & 115.0 &15 & 0 & 0 &1.00 & 1.00 & 1.00 & 5.0 \\
 &  & [5.7, 8.5] & 110.0 &15 & 0 & 0 &1.00 & 1.00 & 1.00 & 5.0 \\
 &  & [6.7, 9.5] & 109.0 &15 & 0 & 0 &1.00 & 1.00 & 1.00 & 5.0 \\
 &  & [7.7, 10.5] & 119.1 &15 & 0 & 0 &1.00 & 1.00 & 1.00 & 5.0 \\
 & WB & A[1.1, 3.9] & 75.4 &20 & 0 & 1 &1.00 & 0.95 & 0.98 & 1.5 \\
 &  & [0.7, 3.5] & 66.3 &19 & 0 & 2 &1.00 & 0.90 & 0.95 & 3.0 \\
 &  & [1.7, 4.5] & 67.9 &20 & 0 & 1 &1.00 & 0.95 & 0.98 & 1.5 \\
 &  & [2.7, 5.5] & 70.1 &19 & 1 & 2 &0.95 & 0.90 & 0.93 & 4.5 \\
 &  & [3.7, 6.5] & 60.8 &19 & 3 & 2 &0.86 & 0.90 & 0.88 & 6.5 \\
 &  & [4.7, 7.5] & 57.1 &18 & 3 & 3 &0.86 & 0.86 & 0.86 & 8.0 \\
 &  & [5.7, 8.5] & 62.9 &19 & 1 & 2 &0.95 & 0.90 & 0.93 & 4.5 \\
 &  & [6.7, 9.5] & 66.5 &19 & 3 & 2 &0.86 & 0.90 & 0.88 & 6.5 \\
 &  & [7.7, 10.5] & 76.8 &15 & 8 & 6 &0.65 & 0.71 & 0.68 & 9.0 \\
\bottomrule
\end{longtable}
}

{\small
\begin{longtable}{@{}llrrrrrrrrrr@{}}
\caption{TreeTool evaluation for baseline and Voxel Entropy-filtered plots with minimum tree height $2\,\mathrm{m}$.}
\label{tab:treetool_pred_all_2m} \\

\toprule
Dataset & Plot & $\theta_{\ensuremath{H}}^{\mathrm{a}}$ & n$_{\mathrm{points}}$ [M] & time [s] & TP & FP & FN & Prec & Rec & F1 & F1-rank \\
\midrule
\endfirsthead

\caption*{Table \thetable\ continued} \\
\toprule
Dataset & Plot & $\theta_{\ensuremath{H}}^{\mathrm{a}}$ & n$_{\mathrm{points}}$ [M] & time [s] & TP & FP & FN & Prec & Rec & F1 & F1-rank \\
\midrule
\endhead

\midrule
\multicolumn{12}{l}{\footnotesize $^{\mathrm{a}}$ Voxel Entropy threshold for pre-filtering.} \\
\bottomrule
\endfoot

\midrule
\multicolumn{12}{l}{\footnotesize $^{\mathrm{a}}$ Voxel Entropy threshold for pre-filtering.} \\
\bottomrule
\endlastfoot

ForestSemantic & Plot\_1 & -- & 45.8 & 74.7 & 46 & 10 & 5 &0.82 & 0.90 & 0.86 & 3.0 \\
 &  & 0.5 & 14.7 & 28.8 & 39 & 20 & 12 &0.66 & 0.76 & 0.71 & 6.0 \\
 &  & 0.6 & 18.2 & 33.7 & 41 & 20 & 10 &0.67 & 0.80 & 0.73 & 5.0 \\
 &  & 0.7 & 22.7 & 42.2 & 45 & 9 & 6 &0.83 & 0.88 & 0.86 & 4.0 \\
 &  & 0.8 & 28.7 & 51.4 & 46 & 8 & 5 &0.85 & 0.90 & 0.88 & 1.5 \\
 &  & 0.9 & 37.4 & 69.6 & 46 & 8 & 5 &0.85 & 0.90 & 0.88 & 1.5 \\
 & Plot\_3 & -- & 77.1 & 109.5 & 91 & 5 & 46 &0.95 & 0.66 & 0.78 & 1.0 \\
 &  & 0.5 & 19.1 & 37.9 & 81 & 3 & 56 &0.96 & 0.59 & 0.73 & 6.0 \\
 &  & 0.6 & 25.9 & 45.3 & 84 & 4 & 53 &0.95 & 0.61 & 0.75 & 5.0 \\
 &  & 0.7 & 34.3 & 56.2 & 88 & 5 & 49 &0.95 & 0.64 & 0.77 & 4.0 \\
 &  & 0.8 & 44.8 & 72.3 & 91 & 6 & 46 &0.94 & 0.66 & 0.78 & 2.0 \\
 &  & 0.9 & 61.4 & 99.1 & 90 & 5 & 47 &0.95 & 0.66 & 0.78 & 3.0 \\
 & Plot\_5 & -- & 75.2 & 77.5 & 63 & 19 & 53 &0.77 & 0.54 & 0.64 & 1.0 \\
 &  & 0.5 & 12.9 & 27.7 & 38 & 10 & 78 &0.79 & 0.33 & 0.46 & 6.0 \\
 &  & 0.6 & 20.2 & 36.0 & 49 & 13 & 67 &0.79 & 0.42 & 0.55 & 5.0 \\
 &  & 0.7 & 31.6 & 47.3 & 55 & 24 & 61 &0.70 & 0.47 & 0.56 & 4.0 \\
 &  & 0.8 & 44.4 & 61.6 & 61 & 24 & 55 &0.72 & 0.53 & 0.61 & 3.0 \\
 &  & 0.9 & 62.9 & 83.4 & 62 & 24 & 54 &0.72 & 0.53 & 0.61 & 2.0 \\\midrule
Cherlet26 & litchfield\_val & -- & 18.9 & 77.6 & 71 & 19 & 54 &0.79 & 0.57 & 0.66 & 2.0 \\
 &  & 0.5 & 3.9 & 21.6 & 63 & 19 & 62 &0.77 & 0.50 & 0.61 & 6.0 \\
 &  & 0.6 & 5.4 & 27.1 & 67 & 17 & 58 &0.80 & 0.54 & 0.64 & 3.0 \\
 &  & 0.7 & 7.7 & 34.0 & 71 & 14 & 54 &0.84 & 0.57 & 0.68 & 1.0 \\
 &  & 0.8 & 10.9 & 46.8 & 67 & 21 & 58 &0.76 & 0.54 & 0.63 & 5.0 \\
 &  & 0.9 & 15.3 & 64.1 & 68 & 21 & 57 &0.76 & 0.54 & 0.64 & 4.0 \\
 & ofental\_val & -- & 61.5 & 261.6 & 68 & 20 & 24 &0.77 & 0.74 & 0.76 & 2.0 \\
 &  & 0.5 & 4.4 & 32.8 & 46 & 6 & 46 &0.88 & 0.50 & 0.64 & 6.0 \\
 &  & 0.6 & 6.8 & 38.1 & 54 & 10 & 38 &0.84 & 0.59 & 0.69 & 5.0 \\
 &  & 0.7 & 10.8 & 52.7 & 68 & 7 & 24 &0.91 & 0.74 & 0.81 & 1.0 \\
 &  & 0.8 & 18.6 & 83.0 & 64 & 18 & 28 &0.78 & 0.70 & 0.74 & 4.0 \\
 &  & 0.9 & 34.0 & 145.5 & 66 & 21 & 26 &0.76 & 0.72 & 0.74 & 3.0 \\
 & robsoncreek\_val & -- & 21.6 & 76.1 & 69 & 23 & 82 &0.75 & 0.46 & 0.57 & 4.0 \\
 &  & 0.5 & 3.0 & 18.2 & 53 & 11 & 98 &0.83 & 0.35 & 0.49 & 6.0 \\
 &  & 0.6 & 4.4 & 20.3 & 57 & 14 & 94 &0.80 & 0.38 & 0.51 & 5.0 \\
 &  & 0.7 & 6.6 & 27.9 & 70 & 14 & 81 &0.83 & 0.46 & 0.60 & 2.0 \\
 &  & 0.8 & 10.2 & 39.8 & 68 & 17 & 83 &0.80 & 0.45 & 0.58 & 3.0 \\
 &  & 0.9 & 15.4 & 57.5 & 72 & 17 & 79 &0.81 & 0.48 & 0.60 & 1.0 \\
 & wytham\_val & -- & 24.8 & 111.6 & 61 & 26 & 64 &0.70 & 0.49 & 0.58 & 5.0 \\
 &  & 0.5 & 3.7 & 23.3 & 53 & 21 & 72 &0.72 & 0.42 & 0.53 & 6.0 \\
 &  & 0.6 & 5.8 & 32.9 & 58 & 15 & 67 &0.79 & 0.46 & 0.59 & 3.0 \\
 &  & 0.7 & 9.2 & 46.0 & 62 & 26 & 63 &0.70 & 0.50 & 0.58 & 4.0 \\
 &  & 0.8 & 13.7 & 66.4 & 64 & 26 & 61 &0.71 & 0.51 & 0.60 & 1.0 \\
 &  & 0.9 & 19.9 & 93.1 & 64 & 27 & 61 &0.70 & 0.51 & 0.59 & 2.0 \\\midrule
LeWoS & LeWoS & -- & 183.9 & 470.3 & 52 & 75 & 9 &0.41 & 0.85 & 0.55 & 4.0 \\
 &  & 0.5 & 30.0 & 93.3 & 12 & 86 & 49 &0.12 & 0.20 & 0.15 & 6.0 \\
 &  & 0.6 & 43.7 & 126.8 & 14 & 88 & 47 &0.14 & 0.23 & 0.17 & 5.0 \\
 &  & 0.7 & 59.5 & 167.7 & 51 & 61 & 10 &0.46 & 0.84 & 0.59 & 1.0 \\
 &  & 0.8 & 82.0 & 223.1 & 51 & 68 & 10 &0.43 & 0.84 & 0.57 & 3.0 \\
 &  & 0.9 & 118.3 & 326.5 & 53 & 67 & 8 &0.44 & 0.87 & 0.59 & 2.0 \\\midrule
Wan21 & Cst & -- & 24.2 & 69.2 & 36 & 7 & 2 &0.84 & 0.95 & 0.89 & 6.0 \\
 &  & 0.5 & 3.2 & 13.1 & 36 & 3 & 2 &0.92 & 0.95 & 0.94 & 3.0 \\
 &  & 0.6 & 5.0 & 17.3 & 37 & 1 & 1 &0.97 & 0.97 & 0.97 & 1.0 \\
 &  & 0.7 & 7.2 & 21.5 & 36 & 1 & 2 &0.97 & 0.95 & 0.96 & 2.0 \\
 &  & 0.8 & 11.1 & 31.1 & 36 & 5 & 2 &0.88 & 0.95 & 0.91 & 5.0 \\
 &  & 0.9 & 17.2 & 52.1 & 37 & 6 & 1 &0.86 & 0.97 & 0.91 & 4.0 \\
 & DL & -- & 56.9 & 101.0 & 15 & 11 & 0 &0.58 & 1.00 & 0.73 & 6.0 \\
 &  & 0.5 & 10.6 & 20.9 & 14 & 4 & 1 &0.78 & 0.93 & 0.85 & 2.0 \\
 &  & 0.6 & 14.8 & 25.5 & 15 & 3 & 0 &0.83 & 1.00 & 0.91 & 1.0 \\
 &  & 0.7 & 21.1 & 33.2 & 15 & 7 & 0 &0.68 & 1.00 & 0.81 & 3.0 \\
 &  & 0.8 & 28.6 & 46.1 & 15 & 8 & 0 &0.65 & 1.00 & 0.79 & 4.0 \\
 &  & 0.9 & 41.1 & 73.4 & 15 & 10 & 0 &0.60 & 1.00 & 0.75 & 5.0 \\
 & WB & -- & 29.7 & 81.5 & 20 & 6 & 1 &0.77 & 0.95 & 0.85 & 4.0 \\
 &  & 0.5 & 6.2 & 14.8 & 20 & 4 & 1 &0.83 & 0.95 & 0.89 & 3.0 \\
 &  & 0.6 & 8.3 & 19.9 & 21 & 5 & 0 &0.81 & 1.00 & 0.89 & 2.0 \\
 &  & 0.7 & 11.0 & 26.1 & 21 & 4 & 0 &0.84 & 1.00 & 0.91 & 1.0 \\
 &  & 0.8 & 15.6 & 36.6 & 19 & 11 & 2 &0.63 & 0.90 & 0.75 & 6.0 \\
 &  & 0.9 & 22.0 & 59.8 & 20 & 9 & 1 &0.69 & 0.95 & 0.80 & 5.0 \\
\bottomrule
\end{longtable}
}

{\small
\begin{longtable}{@{}llrrrrrrrrr@{}}
\caption{VEstems-det evaluation for different Voxel Entropy thresholds with minimum tree height $2\,\mathrm{m}$.}
\label{tab:vestems_pred_all_2m} \\

\toprule
Dataset & Plot & $\theta_{\ensuremath{H}}^{\mathrm{a}}$ & time [s] & TP & FP & FN & Prec & Rec & F1 & F1-rank \\
\midrule
\endfirsthead

\caption*{Table \thetable\ continued} \\
\toprule
Dataset & Plot & $\theta_{\ensuremath{H}}^{\mathrm{a}}$ & time [s] & TP & FP & FN & Prec & Rec & F1 & F1-rank \\
\midrule
\endhead

\midrule
\multicolumn{11}{l}{\footnotesize $^{\mathrm{a}}$ Voxel Entropy threshold for pre-filtering.} \\
\bottomrule
\endfoot

\midrule
\multicolumn{11}{l}{\footnotesize $^{\mathrm{a}}$ Voxel Entropy threshold for pre-filtering.} \\
\bottomrule
\endlastfoot

ForestSemantic & Plot\_1 & 0.3 & 14.3 & 29 & 0 & 22 &1.00 & 0.57 & 0.72 & 6.0 \\
 &  & 0.4 & 16.8 & 37 & 0 & 14 &1.00 & 0.73 & 0.84 & 5.0 \\
 &  & 0.5 & 18.5 & 41 & 0 & 10 &1.00 & 0.80 & 0.89 & 4.0 \\
 &  & 0.6 & 21.6 & 43 & 0 & 8 &1.00 & 0.84 & 0.91 & 2.0 \\
 &  & 0.7 & 24.8 & 44 & 1 & 7 &0.98 & 0.86 & 0.92 & 1.0 \\
 &  & 0.8 & 29.4 & 47 & 5 & 4 &0.90 & 0.92 & 0.91 & 3.0 \\
 & Plot\_3 & 0.3 & 21.2 & 51 & 0 & 86 &1.00 & 0.37 & 0.54 & 6.0 \\
 &  & 0.4 & 23.9 & 63 & 0 & 74 &1.00 & 0.46 & 0.63 & 5.0 \\
 &  & 0.5 & 26.4 & 71 & 0 & 66 &1.00 & 0.52 & 0.68 & 4.0 \\
 &  & 0.6 & 30.7 & 79 & 0 & 58 &1.00 & 0.58 & 0.73 & 3.0 \\
 &  & 0.7 & 37.2 & 97 & 1 & 40 &0.99 & 0.71 & 0.83 & 2.0 \\
 &  & 0.8 & 44.1 & 109 & 2 & 28 &0.98 & 0.80 & 0.88 & 1.0 \\
 & Plot\_5 & 0.3 & 16.9 & 14 & 0 & 102 &1.00 & 0.12 & 0.22 & 6.0 \\
 &  & 0.4 & 19.1 & 18 & 0 & 98 &1.00 & 0.16 & 0.27 & 5.0 \\
 &  & 0.5 & 21.1 & 30 & 2 & 86 &0.94 & 0.26 & 0.41 & 4.0 \\
 &  & 0.6 & 25.5 & 44 & 1 & 72 &0.98 & 0.38 & 0.55 & 3.0 \\
 &  & 0.7 & 31.5 & 54 & 9 & 62 &0.86 & 0.47 & 0.60 & 2.0 \\
 &  & 0.8 & 36.9 & 55 & 7 & 61 &0.89 & 0.47 & 0.62 & 1.0 \\\midrule
Cherlet26 & litchfield\_val & 0.3 & 4.9 & 77 & 0 & 48 &1.00 & 0.62 & 0.76 & 6.0 \\
 &  & 0.4 & 6.0 & 102 & 0 & 23 &1.00 & 0.82 & 0.90 & 5.0 \\
 &  & 0.5 & 7.1 & 109 & 0 & 16 &1.00 & 0.87 & 0.93 & 4.0 \\
 &  & 0.6 & 8.8 & 116 & 0 & 9 &1.00 & 0.93 & 0.96 & 3.0 \\
 &  & 0.7 & 11.8 & 118 & 2 & 7 &0.98 & 0.94 & 0.96 & 1.0 \\
 &  & 0.8 & 15.8 & 117 & 1 & 8 &0.99 & 0.94 & 0.96 & 2.0 \\
 & ofental\_val & 0.3 & 12.7 & 11 & 0 & 81 &1.00 & 0.12 & 0.21 & 6.0 \\
 &  & 0.4 & 13.8 & 24 & 0 & 68 &1.00 & 0.26 & 0.41 & 5.0 \\
 &  & 0.5 & 16.3 & 31 & 1 & 61 &0.97 & 0.34 & 0.50 & 4.0 \\
 &  & 0.6 & 18.6 & 42 & 6 & 50 &0.88 & 0.46 & 0.60 & 2.0 \\
 &  & 0.7 & 23.0 & 47 & 12 & 45 &0.80 & 0.51 & 0.62 & 1.0 \\
 &  & 0.8 & 30.1 & 41 & 14 & 51 &0.75 & 0.45 & 0.56 & 3.0 \\
 & robsoncreek\_val & 0.3 & 4.7 & 36 & 0 & 115 &1.00 & 0.24 & 0.39 & 6.0 \\
 &  & 0.4 & 5.3 & 56 & 5 & 95 &0.92 & 0.37 & 0.53 & 5.0 \\
 &  & 0.5 & 6.4 & 72 & 10 & 79 &0.88 & 0.48 & 0.62 & 4.0 \\
 &  & 0.6 & 8.0 & 89 & 8 & 62 &0.92 & 0.59 & 0.72 & 3.0 \\
 &  & 0.7 & 10.9 & 100 & 15 & 51 &0.87 & 0.66 & 0.75 & 2.0 \\
 &  & 0.8 & 15.6 & 108 & 14 & 43 &0.89 & 0.72 & 0.79 & 1.0 \\
 & wytham\_val & 0.3 & 6.2 & 45 & 14 & 80 &0.76 & 0.36 & 0.49 & 6.0 \\
 &  & 0.4 & 8.1 & 64 & 22 & 61 &0.74 & 0.51 & 0.61 & 5.0 \\
 &  & 0.5 & 10.9 & 80 & 47 & 45 &0.63 & 0.64 & 0.63 & 4.0 \\
 &  & 0.6 & 15.0 & 89 & 63 & 36 &0.59 & 0.71 & 0.64 & 1.0 \\
 &  & 0.7 & 21.9 & 91 & 70 & 34 &0.57 & 0.73 & 0.64 & 2.5 \\
 &  & 0.8 & 31.5 & 91 & 70 & 34 &0.57 & 0.73 & 0.64 & 2.5 \\\midrule
LeWoS & LeWoS & 0.3 & 47.4 & 41 & 31 & 20 &0.57 & 0.67 & 0.62 & 4.0 \\
 &  & 0.4 & 53.9 & 45 & 45 & 16 &0.50 & 0.74 & 0.60 & 5.0 \\
 &  & 0.5 & 61.8 & 47 & 50 & 14 &0.48 & 0.77 & 0.59 & 6.0 \\
 &  & 0.6 & 75.1 & 51 & 51 & 10 &0.50 & 0.84 & 0.63 & 3.0 \\
 &  & 0.7 & 91.0 & 52 & 46 & 9 &0.53 & 0.85 & 0.65 & 2.0 \\
 &  & 0.8 & 117.1 & 54 & 26 & 7 &0.68 & 0.89 & 0.77 & 1.0 \\\midrule
Wan21 & Cst & 0.3 & 5.3 & 10 & 0 & 28 &1.00 & 0.26 & 0.42 & 6.0 \\
 &  & 0.4 & 5.9 & 17 & 0 & 21 &1.00 & 0.45 & 0.62 & 5.0 \\
 &  & 0.5 & 6.8 & 23 & 0 & 15 &1.00 & 0.61 & 0.75 & 4.0 \\
 &  & 0.6 & 8.4 & 30 & 0 & 8 &1.00 & 0.79 & 0.88 & 3.0 \\
 &  & 0.7 & 10.9 & 35 & 1 & 3 &0.97 & 0.92 & 0.95 & 1.0 \\
 &  & 0.8 & 15.3 & 32 & 2 & 6 &0.94 & 0.84 & 0.89 & 2.0 \\
 & DL & 0.3 & 14.2 & 8 & 0 & 7 &1.00 & 0.53 & 0.70 & 6.0 \\
 &  & 0.4 & 14.9 & 10 & 0 & 5 &1.00 & 0.67 & 0.80 & 5.0 \\
 &  & 0.5 & 17.3 & 13 & 0 & 2 &1.00 & 0.87 & 0.93 & 3.0 \\
 &  & 0.6 & 19.3 & 15 & 1 & 0 &0.94 & 1.00 & 0.97 & 1.5 \\
 &  & 0.7 & 23.0 & 15 & 1 & 0 &0.94 & 1.00 & 0.97 & 1.5 \\
 &  & 0.8 & 26.7 & 14 & 4 & 1 &0.78 & 0.93 & 0.85 & 4.0 \\
 & WB & 0.3 & 7.3 & 13 & 1 & 8 &0.93 & 0.62 & 0.74 & 6.0 \\
 &  & 0.4 & 8.1 & 14 & 1 & 7 &0.93 & 0.67 & 0.78 & 5.0 \\
 &  & 0.5 & 9.2 & 16 & 1 & 5 &0.94 & 0.76 & 0.84 & 4.0 \\
 &  & 0.6 & 11.4 & 20 & 1 & 1 &0.95 & 0.95 & 0.95 & 3.0 \\
 &  & 0.7 & 13.4 & 21 & 2 & 0 &0.91 & 1.00 & 0.95 & 1.5 \\
 &  & 0.8 & 18.0 & 21 & 2 & 0 &0.91 & 1.00 & 0.95 & 1.5 \\
\bottomrule
\end{longtable}
}

\begin{table*}[!ht]
\caption{Plot-wise detection performance of selected algorithm configurations with minimum tree height 2\,m.}
\label{tab:all_tls_eval_2m}
\centering
\small
\begin{threeparttable}
\begin{tabular}{@{}llrrrrrrrrr@{}}
\toprule
Dataset & Plot & Algorithm & time [s]\tnote{a} & TP & FP & FN & Prec & Rec & F1 & F1-rank \\
\midrule

ForestSemantic & Plot\_1 & 3DFin-VE & 139.7 & 46 & 1 & 5 & \textbf{0.98} & \textbf{0.90} & \textbf{0.94} & 1 \\
 &  & TreeTool & 74.7 & 46 & 10 & 5 & 0.82 & \textbf{0.90} & 0.86 & 3 \\
 &  & TreeTool-VE0.7 & 42.2 & 45 & 9 & 6 & 0.83 & 0.88 & 0.86 & 4 \\
 &  & VEstems-det-0.7 & 24.8 & 44 & 1 & 7 & 0.98 & 0.86 & 0.92 & 2 \\\cmidrule(lr){2-11}
 & Plot\_3 & 3DFin-VE & 219.3 & 86 & 0 & 51 & \textbf{1.00} & 0.63 & 0.77 & 3 \\
 &  & TreeTool & 109.5 & 91 & 5 & 46 & 0.95 & 0.66 & 0.78 & 2 \\
 &  & TreeTool-VE0.7 & 56.2 & 88 & 5 & 49 & 0.95 & 0.64 & 0.77 & 4 \\
 &  & VEstems-det-0.7 & 37.2 & 97 & 1 & 40 & 0.99 & \textbf{0.71} & \textbf{0.83} & 1 \\\cmidrule(lr){2-11}
 & Plot\_5 & 3DFin-VE & --- & 0 & 0 & 116 & 0.00 & 0.00 & 0.00 & 4 \\
 &  & TreeTool & 77.5 & 63 & 19 & 53 & 0.77 & \textbf{0.54} & \textbf{0.64} & 1 \\
 &  & TreeTool-VE0.7 & 47.3 & 55 & 24 & 61 & 0.70 & 0.47 & 0.56 & 3 \\
 &  & VEstems-det-0.7 & 31.5 & 54 & 9 & 62 & \textbf{0.86} & 0.47 & 0.60 & 2 \\\midrule
Cherlet26 & litchfield\_val & 3DFin-VE & 89.3 & 123 & 1 & 2 & \textbf{0.99} & \textbf{0.98} & \textbf{0.99} & 1 \\
 &  & TreeTool & 77.6 & 71 & 19 & 54 & 0.79 & 0.57 & 0.66 & 4 \\
 &  & TreeTool-VE0.7 & 34.0 & 71 & 14 & 54 & 0.84 & 0.57 & 0.68 & 3 \\
 &  & VEstems-det-0.7 & 11.8 & 118 & 2 & 7 & 0.98 & 0.94 & 0.96 & 2 \\\cmidrule(lr){2-11}
 & ofental\_val & 3DFin-VE & 231.0 & 89 & 1 & 3 & \textbf{0.99} & \textbf{0.97} & \textbf{0.98} & 1 \\
 &  & TreeTool & 261.6 & 68 & 20 & 24 & 0.77 & 0.74 & 0.76 & 3 \\
 &  & TreeTool-VE0.7 & 52.7 & 68 & 7 & 24 & 0.91 & 0.74 & 0.81 & 2 \\
 &  & VEstems-det-0.7 & 23.0 & 47 & 12 & 45 & 0.80 & 0.51 & 0.62 & 4 \\\cmidrule(lr){2-11}
 & robsoncreek\_val & 3DFin-VE & 86.6 & 107 & 8 & 44 & \textbf{0.93} & \textbf{0.71} & \textbf{0.80} & 1 \\
 &  & TreeTool & 76.1 & 69 & 23 & 82 & 0.75 & 0.46 & 0.57 & 4 \\
 &  & TreeTool-VE0.7 & 27.9 & 70 & 14 & 81 & 0.83 & 0.46 & 0.60 & 3 \\
 &  & VEstems-det-0.7 & 10.9 & 100 & 15 & 51 & 0.87 & 0.66 & 0.75 & 2 \\\cmidrule(lr){2-11}
 & wytham\_val & 3DFin-VE & 69.3 & 72 & 4 & 53 & \textbf{0.95} & 0.58 & \textbf{0.72} & 1 \\
 &  & TreeTool & 111.6 & 61 & 26 & 64 & 0.70 & 0.49 & 0.58 & 4 \\
 &  & TreeTool-VE0.7 & 46.0 & 62 & 26 & 63 & 0.70 & 0.50 & 0.58 & 3 \\
 &  & VEstems-det-0.7 & 21.9 & 91 & 70 & 34 & 0.57 & \textbf{0.73} & 0.64 & 2 \\\midrule
LeWoS & LeWoS & 3DFin-VE & 537.5 & 53 & 12 & 8 & \textbf{0.82} & \textbf{0.87} & \textbf{0.84} & 1 \\
 &  & TreeTool & 470.3 & 52 & 75 & 9 & 0.41 & 0.85 & 0.55 & 4 \\
 &  & TreeTool-VE0.7 & 167.7 & 51 & 61 & 10 & 0.46 & 0.84 & 0.59 & 3 \\
 &  & VEstems-det-0.7 & 91.0 & 52 & 46 & 9 & 0.53 & 0.85 & 0.65 & 2 \\\midrule
Wan21 & Cst & 3DFin-VE & 65.0 & 36 & 0 & 2 & \textbf{1.00} & \textbf{0.95} & \textbf{0.97} & 1 \\
 &  & TreeTool & 69.2 & 36 & 7 & 2 & 0.84 & \textbf{0.95} & 0.89 & 4 \\
 &  & TreeTool-VE0.7 & 21.5 & 36 & 1 & 2 & 0.97 & \textbf{0.95} & 0.96 & 2 \\
 &  & VEstems-det-0.7 & 10.9 & 35 & 1 & 3 & 0.97 & 0.92 & 0.95 & 3 \\\cmidrule(lr){2-11}
 & DL & 3DFin-VE & 117.3 & 15 & 0 & 0 & \textbf{1.00} & \textbf{1.00} & \textbf{1.00} & 1 \\
 &  & TreeTool & 101.0 & 15 & 11 & 0 & 0.58 & \textbf{1.00} & 0.73 & 4 \\
 &  & TreeTool-VE0.7 & 33.2 & 15 & 7 & 0 & 0.68 & \textbf{1.00} & 0.81 & 3 \\
 &  & VEstems-det-0.7 & 23.0 & 15 & 1 & 0 & 0.94 & \textbf{1.00} & 0.97 & 2 \\\cmidrule(lr){2-11}
 & WB & 3DFin-VE & 75.4 & 20 & 0 & 1 & \textbf{1.00} & 0.95 & \textbf{0.98} & 1 \\
 &  & TreeTool & 81.5 & 20 & 6 & 1 & 0.77 & 0.95 & 0.85 & 4 \\
 &  & TreeTool-VE0.7 & 26.1 & 21 & 4 & 0 & 0.84 & \textbf{1.00} & 0.91 & 3 \\
 &  & VEstems-det-0.7 & 13.4 & 21 & 2 & 0 & 0.91 & \textbf{1.00} & 0.95 & 2 \\
\bottomrule
\end{tabular}
\begin{tablenotes}
\item[a] --- means the run did not complete successfully.
\end{tablenotes}
\end{threeparttable}
\end{table*}

\end{document}